%% file: acl_latex.tex
\documentclass[11pt]{article}
\usepackage{iftex}
\ifPDFTeX
  \pdfoutput=1
\fi

\usepackage[preprint]{acl}

\usepackage{times}
\usepackage[T1]{fontenc}
\ifPDFTeX
  \usepackage[utf8]{inputenc}
\fi
\usepackage{inconsolata}
\usepackage{latexsym}
\usepackage{bm}
\usepackage{microtype}

\usepackage{graphicx}
\usepackage{booktabs}
\usepackage{caption}
\usepackage{subcaption}
\usepackage{multirow}
\usepackage{makecell}
\usepackage{tabularx}
\usepackage{tcolorbox}
\usepackage{colortbl}
\usepackage{pifont}
\usepackage{amsthm,amsmath,amssymb}
\usepackage{algorithm}
\usepackage{algorithmic}
\usepackage{enumitem}

\DeclareMathOperator*{\argmax}{arg\,max}

\definecolor{bpOurs}{RGB}{0,114,178}
\definecolor{bpPrior}{RGB}{213,94,0}
\definecolor{bpData}{RGB}{0,158,115}
\definecolor{bpAccent}{RGB}{230,159,0}
\definecolor{bpGray}{RGB}{110,110,110}

\newtheorem{theorem}{Theorem}
\newtheorem{proposition}{Proposition}

\AtBeginDocument{%
  \setlength{\abovedisplayskip}{4.5pt plus 1.5pt minus 1.5pt}%
  \setlength{\belowdisplayskip}{4.5pt plus 1.5pt minus 1.5pt}%
  \setlength{\abovedisplayshortskip}{2pt plus 1pt minus 1pt}%
  \setlength{\belowdisplayshortskip}{3pt plus 1pt minus 1pt}%
}

\title{When Confidence Short-Circuits Exploration: Breaking the Homogenization Trap with Tree Search in Adaptive LLM Test-Time Scaling}

\author{
  \textbf{Jiahao Yuan}\thanks{Project Lead.},
  \textbf{Ziyang Wang},
  \textbf{Chunhang Zheng},
  \textbf{Jinyang Wu},
  \textbf{Siyu Yan},  \\
  \textbf{Xinglin Wang},
  \textbf{Zhiqing Cui},
  \textbf{Hanqing Wang},
  \textbf{Yue Wang},
  \textbf{Kai Ma}
  \\[6pt]
  \href{mailto:jhyuan.cs@gmail.com}{\texttt{jhyuan.cs@gmail.com}}
    \\
   \textbf{Project Page}: \href{https://noesisthink-ai-lab.github.io/CoRe-Search/}{\texttt{noesisthink-ai-lab.github.io/CoRe-Search/}}
}

\begin{document}
\maketitle

\input{sec/0_abs}
\input{sec/1_intro}
\input{sec/2_related_work}
\input{sec/3_theory}
\input{sec/4_method}
\input{sec/5_experiments}

\input{sec/6_conclusion}
\clearpage
\input{sec/x_limitation}

\bibliography{custom}
\input{sec/x_appendix}

\end{document}

%% file: sec/0_abs.tex
\begin{abstract}
Adaptive test-time scaling allocates extra compute only under large language model (LLM) uncertainty, assuming confidence signals correctness and resampling uncovers alternatives. Mode-seeking post-training breaks both premises: Reverse-KL alignment concentrates mass on canonical trajectories with vanishing penalty for erased modes, so wrong dominant strategies match deterministic steps in low entropy and consensus. Formalizing this failure across allocation, proposal generation, and pruning as the \emph{homogenization trap}, we prove that single-policy output gates cannot separate deterministic steps from confident collapse, whereas floored forward divergence against an uncollapsed reference LLM restores separability. We present \textbf{CoRe-Search}, a training-free framework over unified reasoning trees that triggers expansion via a parallel reference prefill or black-box probe, forks a brief opening pivot alongside an intact policy anchor, and shields new branches across a protected horizon. Across planning, math, code, and open-ended benchmarks on white-box checkpoints and black-box APIs, CoRe-Search improves accuracy over single-policy gates and uniform expansion while cutting token and API-call budgets over unselective forking and exhaustive long-horizon search. Small priors further unlock collapsed stronger models, whereas frontier prefixes yield bounded gains for weaker solvers. 
\end{abstract}

%% file: sec/1_intro.tex
\begin{figure}[t]
\centering
\includegraphics[width=0.75\linewidth]{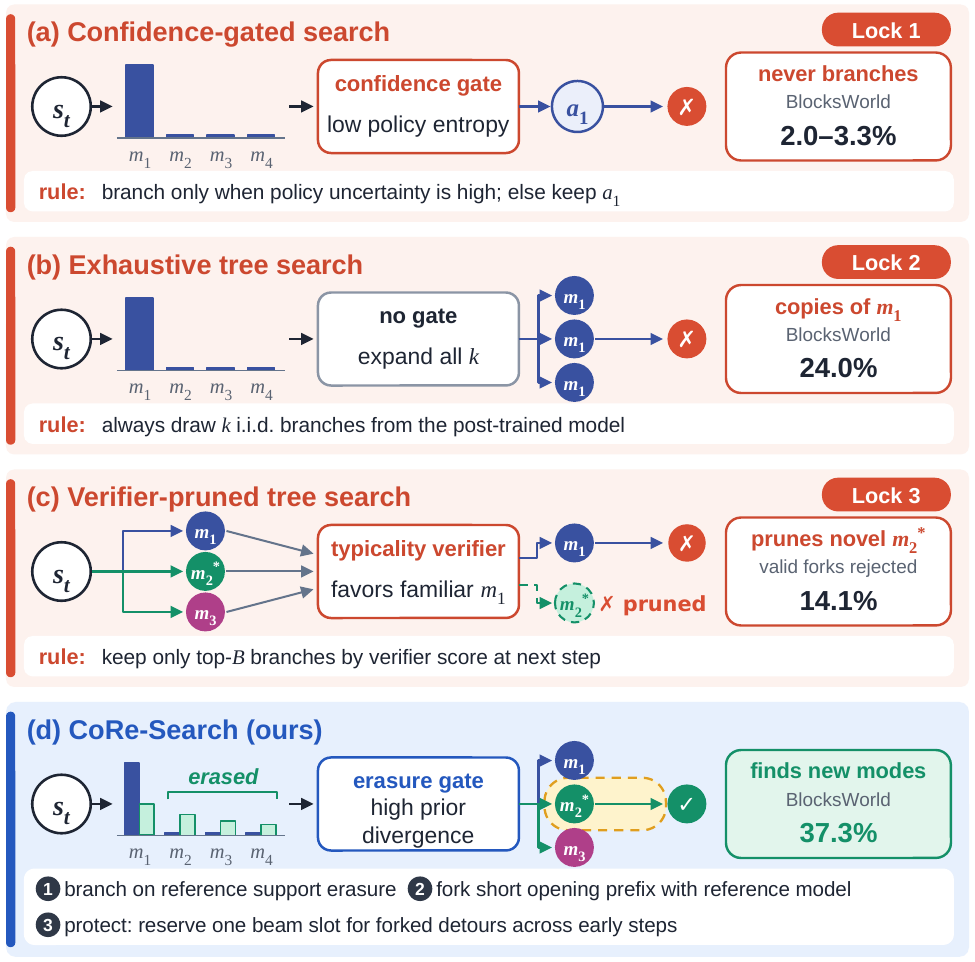}
\caption{\textbf{Mode collapse traps single-policy search.} When post-training collapses onto wrong modes, (a) single-policy gates skip branching \cite{fu2025deepconf,huang2026uaa}, (b) resampling repeats errors \cite{wang2025fetch}, and (c) typicality-biased verifiers prune detours \cite{zhang2025lessons}; (d) CoRe-Search flags erased reference support, forks opening pivots, and shields early branches.}
\label{fig:intro}
\end{figure}

\section{Introduction}
\label{sec:intro}

Scaling test-time compute via parallel sampling \cite{wang2023selfconsistency,snell2025scaling} and tree search \cite{yao2023tot,hao2023rap,zhang2024restmcts} improves large language model (LLM) reasoning across mathematics, programming, and planning. To avoid wasting rollouts on routine steps, adaptive test-time scaling (TTS) halts parallel sampling once vote consensus or token confidence stabilizes \cite{aggarwal2023adaptive,li2024esc,razghandi2025cer,fu2025deepconf} and branches only at uncertain tree states \cite{inoue2025abmcts,huang2026uaa,li2026cit}. Both paradigms rest on two premises: low dispersion under the active policy signals reliability, and resampling that policy uncovers alternative strategies.

Mode-seeking post-training breaks both assumptions. Supervised fine-tuning and reinforcement learning with verifiable rewards (RLVR) optimize Reverse-KL objectives that concentrate mass on canonical trajectories with vanishing penalty for erased modes \cite{kirk2024understanding,yue2025does}. Alignment raises single-pass math accuracy yet sharply erodes strategic diversity, so the base model overtakes RLVR at larger budgets (Figure~\ref{fig:rq1_theory}a). Because collapsed errors match deterministic steps in near-zero entropy and consensus, confidence gates halt search on over half of erroneous traces (\S\ref{sec:exp_rq1}).

We formalize this three-stage failure across allocation, proposal generation, and pruning as the \textbf{homogenization trap} (Figure~\ref{fig:intro}). When an upper block obstructs a target in BlocksWorld, \emph{blinded allocation} assigns near-unity mass to an invalid direct move so uncertainty gates skip branching, while forced expansion triggers \emph{echo-chamber resampling} into surface variants of that dead-end \cite{wang2025fetch}. Even if an unstacking detour surfaces, \emph{verifier typicality bias} leads process reward models (PRMs) \cite{lightman2024lets,zhang2025lessons} and heuristics to prune its unfamiliar opening early.

Escaping this trap requires decoupling exploitation from exploration: sharp post-trained policies excel at multi-step execution, whereas uncollapsed references retain erased reasoning modes. We introduce \textbf{CoRe-Search} (\emph{\textbf{Co}llapse-\textbf{Re}sistant Search}), a training-free framework that flags support erasure via decision-token forward divergence from a single decoding-free reference prefill or black-box probe, anchors the primary rollout while mixing reference logits only across a brief opening pivot, and shields an early-horizon beam slot against premature pruning. Unlike single-policy confidence or dispersion gates \cite{fu2025deepconf,huang2026uaa}, judge-triggered resampling \cite{li2026cit}, or MCTS divergence rescoring \cite{gao2024scmcts}, CoRe-Search detects collapse without execution feedback \cite{chitale2026ttel} and restores erased modes without full-sequence contrastive degradation \cite{li2023contrastive}. Across planning, math, code, and closed APIs, CoRe-Search escapes dead-ends where exhaustive, multi-temperature, and rescoring searches stall, cutting token and call budgets over unselective forking and long-horizon uniform trees; compact priors and local probes likewise unlock stronger models with fewer API calls. Our contributions are:

\begin{itemize}[leftmargin=12pt, topsep=1pt]
\setlength{\itemsep}{0.5pt}\setlength{\parskip}{0pt}
\item We formalize the homogenization trap on unified LLM reasoning trees, proving single-policy non-identifiability, floored forward-KL separation, and a cost--accuracy phase transition (\S\ref{sec:theory}).
\item We introduce CoRe-Search, coupling a prefill/probe erasure gate, opening-pivot forking, and a protected horizon (\S\ref{sec:method}).
\item Across planning, math, code, and open-ended tasks, we audit all three locks and show when gating versus forking drives gains (\S\ref{sec:exp}).
\end{itemize}

%% file: sec/2_related_work.tex
\section{Related Work}
\label{sec:related}

\paragraph{Adaptive Parallel Test-Time Scaling.}
Self-Consistency \cite{wang2023selfconsistency} and Best-of-N \cite{lightman2024lets,snell2025scaling} expend a uniform rollout budget on every query. Adaptive-Consistency \cite{aggarwal2023adaptive} and ESC \cite{li2024esc} halt sampling once partial votes concentrate, while CER \cite{razghandi2025cer}, DeepConf \cite{fu2025deepconf}, and dynamic budget allocators \cite{wang2025every} gate traces using token confidence or sliding-window entropy. Moving beyond raw policy confidence, AERA \cite{wang2026aera} trains a supervised prefix classifier to predict answer recoverability. CoRe-Search needs no controller training, surfacing erased modes at inference via one reference prefill.

\paragraph{Selective Branching in Tree Search.}
Tree of Thoughts \cite{yao2023tot}, RAP \cite{hao2023rap}, LATS \cite{zhou2024lats}, and ReST-MCTS* \cite{zhang2024restmcts} expand fixed width at every state. To prune this cost, AB-MCTS \cite{inoue2025abmcts} uses Thompson sampling, UAA \cite{huang2026uaa} allocates budgets via sibling semantic dispersion across white-box and black-box LLMs, TTEL \cite{chitale2026ttel} branches from localized error steps in a training-free prefix-sharing tree using external execution or verifier failure feedback, and Chain-in-Tree \cite{li2026cit} gates via sample consensus or a $4\times$-larger prompt judge while still resampling the collapsed policy; FETCH \cite{wang2025fetch} merges duplicates only \emph{after} expansion. Under post-training collapse, single-policy confidence and dispersion gates stay blind, and resampling cannot recover erased strategies without failure feedback (Table~\ref{tab:comparison}).

\begin{table}[t]
\centering
\small
\renewcommand{\arraystretch}{0.94}
\resizebox{0.95\columnwidth}{!}{%
\begin{tabular}{lcccccc}
\toprule
\textbf{Method} & \textbf{Search} & \textbf{Collapse} & \textbf{Mode} & \textbf{Verifier} & \textbf{Train-} & \textbf{Black-} \\
& \textbf{Scope} & \textbf{Gate} & \textbf{Escape} & \textbf{Shield} & \textbf{Free} & \textbf{Box} \\
\midrule
Adaptive-SC / ESC \cite{li2024esc} & Parallel & $\times$ & $\times$ & N/A & $\checkmark$ & $\checkmark$ \\
DeepConf \cite{fu2025deepconf} & Parallel & $\times$ & $\times$ & N/A & $\checkmark$ & $\times$ \\
AERA \cite{wang2026aera} & Parallel & $\triangle$ & $\times$ & N/A & $\times$ & $\checkmark$ \\
TTEL \cite{chitale2026ttel} & Tree & $\triangle$ & $\triangle$ & $\times$ & $\checkmark$ & $\times$ \\
AB-MCTS \cite{inoue2025abmcts} & Tree & $\times$ & $\times$ & $\triangle$ & $\checkmark$ & $\checkmark$ \\
FETCH \cite{wang2025fetch} & Tree & $\times$ & $\triangle$ & $\triangle$ & $\checkmark$ & $\checkmark$ \\
SC-MCTS* \cite{gao2024scmcts} & Tree & $\times$ & $\times$ & $\times$ & $\checkmark$ & $\times$ \\
UAA \cite{huang2026uaa} & Tree & $\times$ & $\times$ & $\times$ & $\checkmark$ & $\checkmark$ \\
CiT \cite{li2026cit} & Tree & $\triangle^\ddagger$ & $\times$ & $\times$ & $\checkmark$ & $\checkmark$ \\
\midrule
\rowcolor[RGB]{232,243,252}
\textbf{\textcolor{bpOurs}{CoRe-Search (Ours)}} & \textbf{Unified} & $\checkmark$ & $\checkmark$ & $\checkmark$ & $\checkmark$ & $\checkmark$ \\
\bottomrule
\end{tabular}}
\caption{\textbf{Comparison of adaptive test-time scaling methods.} $\triangle$: partial support (AERA: trained controller; TTEL: execution feedback; FETCH: post-expansion merging). $^\ddagger$CiT uses a $4\times$ larger judge.}\label{tab:comparison}
\end{table}

\paragraph{Homogenization and Multi-Model Decoding.}
Mode-seeking SFT and Reverse-KL RLVR improve single-pass accuracy but reduce trajectory diversity \cite{shao2024deepseekmath,guo2025deepseek,zeng2025simplerl,kirk2024understanding,yue2025does}. Unlike training-time DMPO \cite{li2026dmpo}, full-sequence Contrastive Decoding \cite{li2023contrastive}, and divergence-based SC-MCTS* rescoring \cite{gao2024scmcts}, CoRe-Search operates training-free at inference time, using forward divergence to \emph{trigger} expansion, localized pivot mixing with an intact policy anchor, and protected exploration against PRM typicality bias \cite{zhang2025lessons}.

%% file: sec/3_theory.tex
\section{Diagnosing the Homogenization Trap}
\label{sec:theory}

\begin{figure*}[t]
  \centering
  \includegraphics[width=0.94\linewidth]{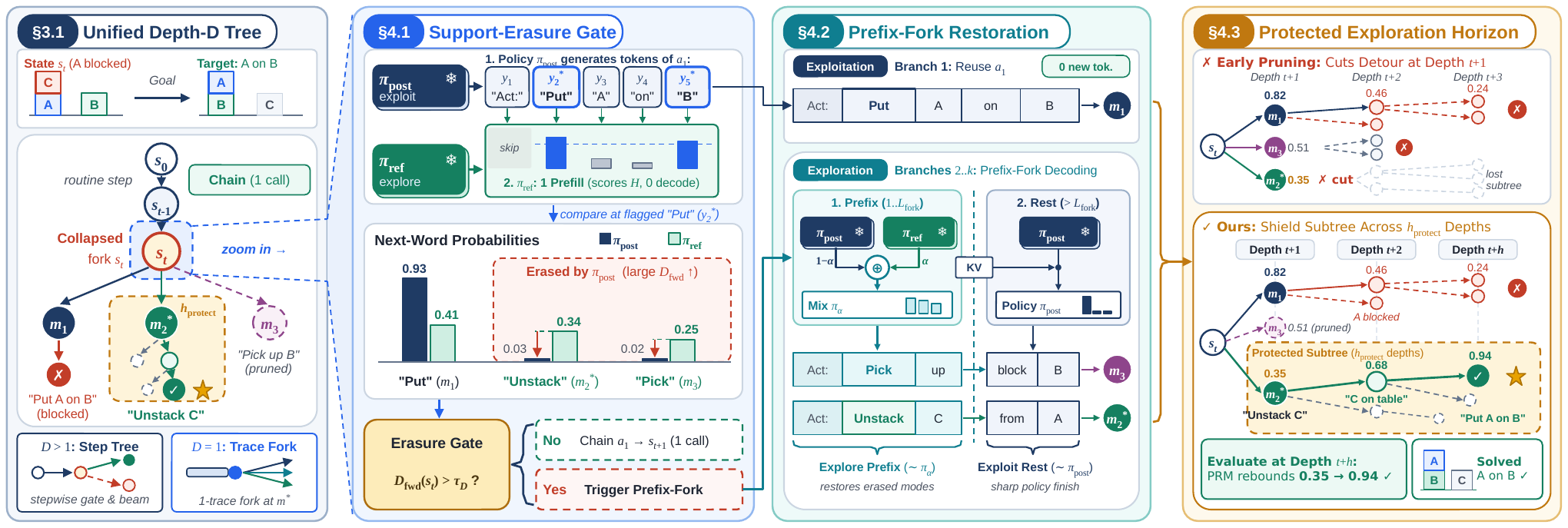}
  \caption{\textbf{Overview of CoRe-Search (\S\ref{sec:method}).} Deterministic states ($\mathcal{S}_{\mathrm{det}}$) chain in one call, while collapsed forks ($\mathcal{S}_{\mathrm{col}}$) trigger one parallel reference prefill (\S\ref{sec:op1}), asymmetric opening-pivot mixing (\S\ref{sec:op2}), and a protected exploration horizon (\S\ref{sec:op3}).}
  \label{fig:overview}
\end{figure*}

\subsection{Unified Depth-$D$ Tree \& Support Erasure}
\label{sec:taxonomy}

We view adaptive TTS as deciding, at each node of a depth-$D$ reasoning tree, whether to keep following the LLM or to branch. A state $s_t$ is the prompt plus the partial solution, and a step is a plan action or reasoning paragraph ($D{>}1$) or a full solution ($D{=}1$, where $k{=}N$ samples share $s_0$). We group the possible continuations at $s_t$ into $M \ge 2$ semantic modes $\mathcal{M}(s_t) = \{m_1, \dots, m_M\}$, i.e., distinct strategies such as \texttt{unstack C from A} vs.\ \texttt{pick up B} in BlocksWorld, or factoring vs.\ casework in algebra. At each state, the post-trained LLM drafts a primary candidate $a_1 \sim p_t$, and a gate either \textsc{Exploit}s (continues from $a_1$) or \textsc{Explore}s (adds $k-1$ siblings; Figure~\ref{fig:overview}).

Let $p_t$ be the mode distribution of the post-trained LLM (e.g., an SFT or RLVR checkpoint) and $q_t$ that of an uncollapsed reference LLM (e.g., its base checkpoint), with dominant mode $m_1 = \argmax_m p_t(m)$. KL-regularized post-training yields $p_t(m) \propto q_t(m)\exp(r(s_t,m)/\beta)$, and since the Reverse-KL penalty $D_{\mathrm{KL}}(p_t \,\|\, q_t)$ barely charges for driving $p_t(m) \to 0$, the LLM can drop valid strategies while looking fully confident. Low entropy $H(p_t) \le \tau_H$ thus conflates \emph{deterministic steps} $\mathcal{S}_{\mathrm{det}}$, where the base model also agrees on $m_1$, with \emph{confident mode collapse} $\mathcal{S}_{\mathrm{col}}$, where it still puts mass elsewhere. Raw $D_{\mathrm{KL}}(q_t \,\|\, p_t)$ explodes on harmless near-zero tails, so we define \textbf{Support-Erasure Mass} ($\eta \in (0,1)$) and \textbf{$\varepsilon_{\min}$-Floored Forward-KL} via $p_t^{(\varepsilon_{\min})}(m) := \max(p_t(m), \varepsilon_{\min}) / Z_t$ ($\varepsilon_{\min} \in (0, \delta/M]$):

{\small
\begin{equation}
\begin{aligned}
M_{\mathrm{erased}}(s_t;\eta) &:= \sum_{m=1}^{M} q_t(m)\,\mathbb{I}\!\big[p_t(m) < \eta q_t(m)\big], \\
D_{\mathrm{fwd}}^{(\varepsilon_{\min})}(s_t) &:= D_{\mathrm{KL}}\!\Big(q_t \,\Big\|\, p_t^{(\varepsilon_{\min})}\Big).
\end{aligned}
\label{eq:fkl_erasure}
\end{equation}}
A high score means the reference's strategies were erased, not that $a_1$ is wrong: genuine skill gains also move $p_t$ away from $q_t$. CoRe-Search therefore always keeps $a_1$ as Branch~1.

\paragraph{Measuring the three locks.}
We audit each stage of the trap on error-onset cases $\mathcal{E}_{\mathrm{onset}}$: states where $a_1$ makes no progress toward the goal ($D{>}1$, by shortest-path distance) or problems whose $a_1$ fails verification or quality checks ($D{=}1$). Let $\mathcal{E}_{\mathrm{exp}} \subseteq \mathcal{E}_{\mathrm{onset}}$ be the cases the gate expands and $\mathcal{E}_{\mathrm{rec}} \subseteq \mathcal{E}_{\mathrm{exp}}$ those some new branch recovers.
(1)~\textbf{Lock~1 (Blinded Allocation)}: the \emph{false-confidence suppression rate} $\mathrm{FCSR} = |\mathcal{E}_{\mathrm{onset}} \setminus \mathcal{E}_{\mathrm{exp}}| / |\mathcal{E}_{\mathrm{onset}}|$ counts errors the gate never expands.
(2)~\textbf{Lock~2 (Echo-Chamber Resampling)}: the \emph{branch escape rate} $\mathrm{BER} = |\mathcal{E}_{\mathrm{rec}}| / |\mathcal{E}_{\mathrm{exp}}|$ and the effective number of strategies $N_{\mathrm{eff}}(s_t) = \exp(-\sum_{C \in \mathcal{C}(A_t)} \frac{|C|}{k}\log\frac{|C|}{k}) \in [1, k]$ over semantic clusters $\mathcal{C}$ of the $k$ samples test whether new branches truly differ.
(3)~\textbf{Lock~3 (Verifier Typicality Bias)}: the \emph{verifier retention rate} $\mathrm{VRR}$ is the fraction of $\mathcal{E}_{\mathrm{rec}}$ (or oracle-valid pools $\mathrm{Acc}/\mathrm{Ora}$ on math/code) surviving selection.

\subsection{Theoretical Guarantees}
\label{sec:theorems}

We now ask what a gate can detect once the LLM is \emph{sharpened}, $p_t(m_1) \ge 1-\delta$ with $\delta \in (0, 1/2)$. Let $h_2(u) = -u\log u - (1-u)\log(1-u)$; proofs are in Appendix~\ref{app:proofs}.

\begin{theorem}[Non-Identifiability \& Floored Forward-KL Separation]
\label{thm:blinded_gating}
\textbf{(1)} \emph{Distribution-only single-policy gates are blind.} For any sharpened $p^*$, a deterministic state $s_{\mathrm{det}}$ ($q_t(m_1) \ge 1-\epsilon_0$, $m_1$ optimal) and a collapsed state $s_{\mathrm{col}}$ ($q_t(m_1) \le 1-\Delta$, $m_1$ a dead end) can both induce $p_t = p^*$. Hence every training-free output-distribution or sample-consistency gate $g(p_t, a^{(1:k)})$ (not inspecting $s_t$ via trained features or external judges) fires equally often on both ($\mathrm{AUROC} = 1/2$). In particular, the entropy gate never fires if $h_2(\delta) + \delta\log(M{-}1) \le \tau_H$ ($\mathrm{FCSR} = 1$), and the consensus gate $\hat{r}_{\mathrm{SC}} < R$ ($R < 1-\delta$) stays silent w.p.\ $\ge 1 - e^{-2k(1-\delta-R)^2}$.
\par\noindent\textbf{(2)} \emph{Pointwise ratios reverse rank; floored Forward-KL does not.} Let $s_{\mathrm{sharp}}$ be valid with benign sharpening ($q_t(m_1) = 1-\Delta_1 \le 1-\delta$, tail $p_t(m) \ge c_{\mathrm{tail}} > \varepsilon_{\min}$ for $m \neq m_1$), and let $s_{\mathrm{col}}$ be a targeted collapse whose trap $m_1$ has \emph{larger} prior mass ($q_t(m_1) = 1-\Delta_2 > 1-\Delta_1$) while a competitor subset $\mathcal{M}_{\mathrm{eras}} \subset \mathcal{M}\setminus\{m_1\}$ of prior mass $\Delta_{\mathrm{eras}} \in (0, \Delta_2]$ is erased to $p_t(m) \le \varepsilon_{\min}$; both have $p_t(m_1) = 1-\delta$. Then $\mathrm{PW}(s_t) := \log\frac{p_t(m_1)}{q_t(m_1)}$ gives $\mathrm{PW}(s_{\mathrm{sharp}}) > \mathrm{PW}(s_{\mathrm{col}})$, whereas $D_{\mathrm{fwd}}^{(\varepsilon_{\min})}(s_{\mathrm{col}}) > D_{\mathrm{fwd}}^{(\varepsilon_{\min})}(s_{\mathrm{sharp}})$ for small enough $\varepsilon_{\min}$. More generally, if $\delta_\varepsilon := \delta + (M{-}1)\varepsilon_{\min} \le \Delta$, then for any $s_{\mathrm{det}}, s_{\mathrm{col}}$ as in (1), even as $p_t(m) \to 0^+$,

{\small
\begin{equation}
\begin{aligned}
D_{\mathrm{fwd}}^{(\varepsilon_{\min})}(s_{\mathrm{col}}) &\ge \Delta\log\frac{1}{\delta_\varepsilon} - h_2(\Delta), \\
D_{\mathrm{fwd}}^{(\varepsilon_{\min})}(s_{\mathrm{det}}) &\le \log\frac{1 + M\varepsilon_{\min}}{1 - \delta} + \epsilon_0\log\frac{1}{\varepsilon_{\min}},
\end{aligned}
\label{eq:thm1_sep}
\end{equation}}
yielding strict separation whenever $\epsilon_0 < \big[\Delta\log(1/\delta_\varepsilon) - h_2(\Delta) - \log\frac{1+M\varepsilon_{\min}}{1-\delta}\big] / \log(1/\varepsilon_{\min})$ (and $\epsilon_0 < \Delta_{\mathrm{eras}}$ as $\varepsilon_{\min} \to 0^+$ when $s_{\mathrm{col}}$ erases mass $\Delta_{\mathrm{eras}}$ to $\le \varepsilon_{\min}$), while $M_{\mathrm{erased}}$ separates both states unconditionally for $\epsilon_0 < \Delta$.
\end{theorem}

\noindent Part~(1) scopes non-identifiability to training-free output/consensus gates (prompt critics $g(s_t, a_1)$ like CiT inspect $s_t$, though self-judging still inherits $\pi_{\mathrm{post}}$'s collapsed prior; \S\ref{sec:exp_regime2}). Part~(2) explains PW-LR's rank reversal ($0.296$--$0.448$ AUROC, Table~\ref{tab:rq1_auroc}b) and the $\varepsilon_{\min}$ trade-off in Eq.~\eqref{eq:thm1_sep}: $\varepsilon_{\min}{\to}0$ inflates deterministic tail noise $\epsilon_0\log(1/\varepsilon_{\min})$ (overlapping Eq.~\eqref{eq:thm1_sep}'s worst-case bounds once $\epsilon_0 \gtrsim 0.05$--$0.06$ at $\delta{\in}[0.01,0.08], \varepsilon_{\min}{=}10^{-4}$ unless competitors are erased to $\le\varepsilon_{\min}$), whereas large $\varepsilon_{\min}$ weakens rank-reversal resistance. Anchoring $a_1$ as Branch~1 keeps skill-gain triggers ($q_t(m_1){\ll}1$) accuracy-safe ($M{\approx}3$--$5$, base $N_{\mathrm{eff}}{\in}[2.26,3.88]$, Table~\ref{tab:rq1_auroc}a; $\varepsilon_{\min}{=}10^{-4}$).

\paragraph{Cost and accuracy.} Let a fraction $\gamma$ of states be collapsed. CoRe-Search fires on them with recall $1-\beta_{\mathrm{fn}}$ and on routine states with false-positive rate $\alpha_{\mathrm{fp}}$ ($\rho := \gamma(1-\beta_{\mathrm{fn}}) + (1-\gamma)\alpha_{\mathrm{fp}}$); a single-policy gate has recall $\xi$. When $a_1$ fails at a collapsed state, each of the $k-1$ siblings escapes w.p.\ $\delta$ under homogeneous resampling vs.\ $\delta_\alpha > \delta$ under restoration, and the verifier retains a recovered branch w.p.\ $\nu_{\mathrm{full}}$ vs.\ $\nu_{\mathrm{CoRe}} \in (0, 1]$ (capturing Lock~3 typicality bias $\nu_{\mathrm{fork}} < \nu_{\mathrm{full}}$ and protected-horizon recovery).

\begin{theorem}[Invocation Bound \& Accuracy Phase Transition]
\label{thm:pareto_phase}
\textbf{(1)} \emph{Policy invocations.} On a beam-$B$, width-$k$ tree with exhaustive policy calls $C_{\mathrm{full}}^{\mathrm{post}}(D) = \sum_{t=0}^{D-1} k\min(B, k^t)$, assuming layer-$t$ triggers are conditionally independent of frontier size $N_t$ (with mean $\le \rho$) and reusing $a_1$ as Branch~1, target-policy ($\pi_{\mathrm{post}}$) calls satisfy (excluding one parallel $\pi_{\mathrm{ref}}$ prefill or probe per visited node; Appendix~\ref{app:proofs})

{\small
\begin{equation}
\frac{\mathbb{E}[C_{\mathrm{CoRe}}^{\mathrm{post}}(D)]}{C_{\mathrm{full}}^{\mathrm{post}}(D)} \le \frac{1}{k} + \rho\Big(1 - \frac{1}{k}\Big).
\label{eq:thm2_cost}
\end{equation}}
\textbf{(2)} \emph{Unified three-lock phase transition.} In a stylized $B{=}1$ model with $D$ independent stages, CoRe-Search beats exhaustive $k$-sample homogeneous search, using fewer policy calls when $\rho < 1$ (Figure~\ref{fig:rq1_theory}c), iff

{\small
\begin{equation}
(1 - \beta_{\mathrm{fn}})\,\frac{\nu_{\mathrm{CoRe}}}{\nu_{\mathrm{full}}}\,\big[1 - (1 - \delta_\alpha)^{k-1}\big] > 1 - (1 - \delta)^{k-1},
\label{eq:phase_cond}
\end{equation}}
and beats single-policy gating whenever Eq.~\eqref{eq:phase_cond} holds with its right-hand side scaled by $\xi$.
\end{theorem}

\begin{proposition}[Black-Box 1-Sample Monte Carlo Bridge]
\label{prop:blackbox_mc}
Without logits (e.g., commercial APIs), $q_t$ can only be sampled. Assume exact semantic equivalence $\equiv_{\mathrm{sem}}$. Draw $a_1 \sim p_t$ and $a_{\mathrm{ref}} \sim q_t$, and let $\hat{M}(s_t) := \mathbb{I}[a_{\mathrm{ref}} \not\equiv_{\mathrm{sem}} a_1]$. Then $\mathbb{E}[\hat{M}(s_t) \mid a_1 \in m_1] = 1 - q_t(m_1)$, which equals $M_{\mathrm{erased}}(s_t;\eta)$ whenever only $m_1$ escapes erasure ($p_t(m_1) \ge \eta q_t(m_1)$ and $p_t(m) < \eta q_t(m)$ for all $m \neq m_1$). For $k \ge 2$, reusing $(a_1, a_{\mathrm{ref}})$ as Branches~1--2 uses $C_{\mathrm{CoRe\text{-}BB}}^{\mathrm{post}} \le C_{\mathrm{full}}^{\mathrm{post}}$ policy calls and $2(1-\hat{M}) + k\hat{M} \le k$ total LLM calls (including the probe) per visited state.
\end{proposition}

%% file: sec/4_method.tex
\section{CoRe-Search Framework}
\label{sec:method}

Guided by Theorems~\ref{thm:blinded_gating}--\ref{thm:pareto_phase}, \textbf{CoRe-Search} instantiates $p_t$ and $q_t$ with two LLMs: the post-trained policy $\pi_{\mathrm{post}}$ (e.g., an RLVR checkpoint) and an uncollapsed reference $\pi_{\mathrm{ref}}$ (its base checkpoint, a smaller sibling, or another model family). It adds three operators to standard tree search (Figure~\ref{fig:overview}, Algorithm~\ref{alg:core_search}): a support-erasure gate decides \emph{when} to branch, prefix forking decides \emph{what} to propose, and a protected horizon decides \emph{how long} new subtrees survive pruning.

\begin{algorithm}[t]
\footnotesize
\caption{\textbf{CoRe-Search} on Depth-$D$ Trees}
\label{alg:core_search}
\begin{algorithmic}[1]
\REQUIRE LLMs $\pi_{\mathrm{post}}, \pi_{\mathrm{ref}}$; depth $D$, width $k$, beam $B$; $\alpha, L_{\mathrm{fork}}, h_{\mathrm{protect}}$
\STATE $\mathcal{F}_0 \leftarrow \{s_0\}$
\FOR{$t = 0$ \TO $D - 1$}
    \STATE $\mathcal{F}_{t+1} \leftarrow \emptyset$
    \FORALL{$s_t \in \mathcal{F}_t$ (batched)}
        \STATE Draft $a_1 \sim \pi_{\mathrm{post}}(\cdot \mid s_t)$ \hfill\textcolor{bpGray}{\emph{// \S\ref{sec:op1}}}
        \STATE Score gate: Eq.~\ref{eq:dfwd_dec}/\ref{eq:ucore} or probe $\hat{M}(s_t)$
        \IF{gate does not fire}
            \STATE $\mathcal{F}_{t+1} \leftarrow \mathcal{F}_{t+1} \cup \{\textsc{Step}(s_t, a_1)\}$ \hfill\textcolor{bpGray}{\emph{// exploit}}
        \ELSE
            \STATE Keep $a_1$; fork $a_{2:k}$ via Eq.~\ref{eq:prefix_fork} \hfill\textcolor{bpGray}{\emph{// \S\ref{sec:op2}}}
            \STATE Add children to $\mathcal{F}_{t+1}$; protect forks \hfill\textcolor{bpGray}{\emph{// \S\ref{sec:op3}}}
        \ENDIF
    \ENDFOR
    \STATE Prune $\mathcal{F}_{t+1}$ to width $B$ (top-$(B{-}1)$ + $1$ protected fork, else top-$B$)
\ENDFOR
\RETURN best or consensus trajectory in $\mathcal{F}_D$
\end{algorithmic}
\end{algorithm}

\subsection{Operator 1: Support-Erasure Gate}
\label{sec:op1}

To break Lock~1 without extra samples on routine steps, $\pi_{\mathrm{post}}$ drafts $a_1 = (y_1, \dots, y_m)$ and we test whether $\pi_{\mathrm{ref}}$ retains strategies $\pi_{\mathrm{post}}$ erased.

\paragraph{Decision-Token Forward-KL ($D > 1$).}
With a shared tokenizer, $\pi_{\mathrm{ref}}$ scores $(s_t, a_1)$ in \emph{one parallel prefill}. Because free-text modes cannot be enumerated, we approximate Eq.~\eqref{eq:fkl_erasure} at strategic pivot tokens: skipping $L_{\mathrm{hdr}}$ header tokens, we take the top-$25\%$ reference-entropy positions $\mathcal{I}_{\mathrm{dec}}$ ($H(\pi_{\mathrm{ref}}(\cdot\mid s_t, y_{<i}))$) within window $L_{\mathrm{win}}$---capturing action verbs and algebraic pivots over boilerplate---and compare renormalized top-$K$ ($K{=}32$) $\tilde{p}_{\mathrm{ref}}^{(i)}$ against floored $\tilde{p}_{\mathrm{post}}^{(i,\varepsilon_{\min})}(v) \propto \max(\pi_{\mathrm{post}}^{(i)}(v), \varepsilon_{\min})$ ($\varepsilon_{\min}{=}10^{-4}$):

{\small
\begin{equation}
D_{\mathrm{fwd}}^{\mathrm{dec}}(s_t) = \frac{1}{|\mathcal{I}_{\mathrm{dec}}|} \sum_{i \in \mathcal{I}_{\mathrm{dec}}} D_{\mathrm{KL}}\!\Big(\tilde{p}_{\mathrm{ref}}^{(i)} \,\Big\|\, \tilde{p}_{\mathrm{post}}^{(i,\varepsilon_{\min})}\Big).
\label{eq:dfwd_dec}
\end{equation}}
When modes share low-entropy prefixes and split onto separated top-$K$ pivot supports with bounded within-mode lexical shift $\kappa_{\mathrm{lex}}$, Eq.~\eqref{eq:dfwd_dec} preserves Theorem~\ref{thm:blinded_gating}'s separation (Prop.~\ref{prop:token_bridge}, Appendix~\ref{app:token_bridge}) and correlates with semantic diversity erasure while plateauing by $K{=}32$ (\S\ref{sec:ablations}, Appendix~\ref{app:topk_passk}). We branch if $H_{\mathrm{post}}(s_t) > \tau_H$ or $D_{\mathrm{fwd}}^{\mathrm{dec}}(s_t) > \tau_D$.

\paragraph{Trace Bottleneck Localization ($D = 1$).}
In full traces, mid-derivation collapse mixes with token noise. From $H(\bar{\pi}_\alpha) = (1-\alpha)H(\pi_{\mathrm{post}}) + \alpha H(\pi_{\mathrm{ref}}) + \mathrm{JSD}_\alpha(\pi_{\mathrm{post}}\,\|\,\pi_{\mathrm{ref}})$ ($\bar{\pi}_\alpha = (1-\alpha)\pi_{\mathrm{post}} + \alpha\pi_{\mathrm{ref}}$), we drop $\alpha H(\pi_{\mathrm{ref}})$ phrasing noise and keep unit weight on policy entropy:

{\small
\begin{equation}
U_{\mathrm{CoRe}}(i) = H\!\big(\pi_{\mathrm{post}}^{(i)}\big) + \mathrm{JSD}_\alpha\!\big(\pi_{\mathrm{post}}^{(i)} \,\|\, \pi_{\mathrm{ref}}^{(i)}\big).
\label{eq:ucore}
\end{equation}}
Unlike unbounded Forward-KL, $\mathrm{JSD}_\alpha \le h_2(\alpha)$ bounds phrasing drift $\kappa_{\mathrm{lex}}$ across long derivations while strictly separating collapsed from deterministic bottlenecks (Appendix~\ref{app:token_bridge}), beating exact $H(\bar{\pi}_\alpha)$ in equal-cost audits (\S\ref{sec:ablations}, Table~\ref{tab:app_eq6}). A $16$-token window locates the peak $U_{\mathrm{CoRe}}^{\max}(a_1) > \tau_{\mathrm{mix}}$ at step $m^*$. All thresholds $(\tau_H, \tau_D, \tau_{\mathrm{mix}})$ are quantiles of unlabeled primary rollouts on $n_{\mathrm{cal}}{\in}[20,64]$ items (Table~\ref{tab:app_hyper}).

\paragraph{Black-Box Probe.}
Without logits, we draw one probe $a_{\mathrm{ref}} \sim \pi_{\mathrm{ref}}(\cdot\mid s_t)$ and branch if it disagrees with $a_1$ (Prop.~\ref{prop:blackbox_mc}): a different canonical action, \texttt{\textbackslash boxed\{\}} answer, or code paradigm (AST + Jaccard $<0.45$), or BGE cosine $<0.88$ for open-ended text (unsupervised 30\%-disagreement quantile; Appendix~\ref{app:impl}), counting all probe tokens.

\subsection{Operator 2: Prefix-Fork Restoration}
\label{sec:op2}

Branching alone does not break Lock~2: resampling $\pi_{\mathrm{post}}$ mostly returns paraphrases of $a_1$, while mixing reference logits over the whole sequence degrades execution. CoRe-Search therefore lets the reference decide only how a branch \emph{starts}.
\textbf{Branch 1 (anchor)} keeps $a_1$ intact (reusing prefix $y_{<m^*}$ for $D{=}1$), so a needless trigger costs no accuracy. \textbf{Branches $2 \dots k$ (prefix fork)} sample only their opening tokens ($i \in \{1, \dots, L_{\mathrm{fork}}\}$) from the normalized geometric mixture $\pi_\alpha$, subtracting repulsion $\lambda \in [0.35, 2.0]$ on $a_1$'s aligned opening tokens $y_{1,i}$ for $i \le L_{\mathrm{rep}} := \min(L_{\mathrm{fork}}, 12)$ (Table~\ref{tab:app_hyper}):

{\footnotesize
\begin{equation}
\begin{aligned}
\log \pi_\alpha^{(i)}(y_i) &= (1-\alpha)\log \pi_{\mathrm{post}}^{(i)}(y_i) + \alpha \log \pi_{\mathrm{ref}}^{(i)}(y_i) \\
&\quad - \lambda\,\mathbb{I}\!\big[y_i = y_{1,i},\, i \le L_{\mathrm{rep}}\big] - \log Z_\alpha^{(i)},
\end{aligned}
\label{eq:prefix_fork}
\end{equation}}
after which $\pi_{\mathrm{post}}$ continues from token $L_{\mathrm{fork}}{+}1$ in one batch. PDDL planning needs a single action verb ($L_{\mathrm{fork}}{=}1$), whereas open-vocabulary math, code, and WildBench mix an opening clause ($L_{\mathrm{fork}} \in \{16, 20\}$), reusing the full prompt (and $y_{<m^*}$) KV cache via \texttt{vLLM} prefix caching (Appendix~\ref{app:impl}). In black-box mode, Branch~2 may reuse $a_{\mathrm{ref}}$ (\S\ref{sec:exp_regime1}), and the remaining branches prompt $\pi_{\mathrm{post}}$ to avoid $a_1$'s strategy.

\subsection{Operator 3: Protected Horizon}
\label{sec:op3}

Valid detours often look worse before they look better: unstacking a tower raises the heuristic distance, and an unusual proof opening draws a low PRM score (Lock~3). In $D{>}1$ search, CoRe-Search grants the top forked child a \textbf{protected horizon} $h_{\mathrm{protect}} \in \{1, 2\}$, reserving the $B$-th beam slot while it stays non-cyclic (planning) or $\ge 0.45\times$ the layer's top PRM score.

%% file: sec/5_experiments.tex
\begin{table*}[t]
\centering
\small
\renewcommand{\arraystretch}{0.95}
\begin{minipage}{0.53\textwidth}
\centering
\textbf{(a) Post-training sharpens accuracy while collapsing diversity ($K{=}8$)}\\[1pt]
\resizebox{\linewidth}{!}{%
\begin{tabular}{lcccccccc}
\toprule
\multirow{2}{*}{\textbf{Stage}} & \multicolumn{5}{c}{\textbf{MATH (Hard)}} & \multicolumn{3}{c}{\textbf{BlocksWorld}} \\
\cmidrule(lr){2-6} \cmidrule(lr){7-9}
& \textbf{P@1} & \textbf{P@8} & \textbf{$N_{\mathrm{eff}}\uparrow$} & \textbf{FCSR$_{\mathrm{Ent}}$} & \textbf{FCSR$_{\mathrm{SC}}\downarrow$} & \textbf{Opt@1} & \textbf{$N_{\mathrm{eff}}$} & \textbf{FCSR$_{\mathrm{SC}}$} \\
\midrule
Base & 42.9 & 70.8 & \textbf{3.88} & .796 & \textbf{.284} & 47.8 & \textbf{2.26} & \textbf{.638} \\
SFT & \textbf{63.0} & \textbf{76.5} & 2.50 & \textbf{.793} & .448 & \textbf{68.9} & 1.95 & .727 \\
RLVR & 56.5 & 75.8 & 2.90 & \textcolor{bpPrior}{\textbf{1.000}} & \textcolor{bpPrior}{\textbf{.522}} & 66.9 & 2.17 & \textcolor{bpPrior}{\textbf{.737}} \\
\bottomrule
\end{tabular}}
\end{minipage}
\hfill
\begin{minipage}{0.45\textwidth}
\centering
\textbf{(b) Error-detection AUROC on low-entropy states}\\[1pt]
\resizebox{\linewidth}{!}{%
\begin{tabular}{llccccc}
\toprule
\textbf{Benchmark} & \textbf{Backbone} & \textbf{$H_{\mathrm{post}}$} & \textbf{PW-LR} & \textbf{\textcolor{bpOurs}{$D_{\mathrm{fwd}}^{\mathrm{dec}}$}} & \textbf{\textcolor{bpOurs}{$M_{\mathrm{eras}}$}} & \textbf{\textcolor{bpOurs}{$U_{\mathrm{CoRe}}$}} \\
\midrule
BlocksWorld & Qwen3-8B & .505 & .448 & .750 & \textbf{.780} & .590 \\
BlocksWorld & Llama-3.1-8B & \textbf{.627} & .296 & .599 & .586 & .529 \\
AIME & SimpleRL-7B & .816 & .691 & .702 & .618 & \textbf{.853} \\
LiveCodeBench & Qwen3-8B & .691 & .527 & .495 & .525 & \textbf{.717} \\
MATH & SimpleRL-7B & .536 & .561 & .546 & .517 & \textbf{.630} \\
\bottomrule
\end{tabular}}
\end{minipage}
\caption{\textbf{Diagnosing the homogenization trap.} (a) Post-training on Qwen2.5-Math-7B (Base w/ \texttt{\textbackslash n\textbackslash nProblem:} stops, as Figure~\ref{fig:rq1_theory}a; \textbf{Opt@1}: step-0 optimal rate) boosts single-pass accuracy while collapsing $N_{\mathrm{eff}}$ and inflating $\mathrm{FCSR}_{\mathrm{SC}}$. (b) Low-entropy ($H_{\mathrm{post}}{\le}\tau_H$) states across full-depth ($D{\le}14$) BlocksWorld trees and independent RQ1 primary-rollout $D{=}1$ traces; PW-LR drops below chance under rank reversal, $D_{\mathrm{fwd}}^{\mathrm{dec}}/M_{\mathrm{eras}}$ lead \texttt{Qwen3-8B} planning, and $U_{\mathrm{CoRe}}$ leads math/code.}
\label{tab:rq1_auroc}
\end{table*}

\section{Experiments}
\label{sec:exp}

We evaluate CoRe-Search on $1.5\text{B}$--$8\text{B}$ open-weight LLMs and commercial APIs, testing whether post-training blinds single-policy gates (\S\ref{sec:exp_rq1}), selective tree search escapes collapse (\S\ref{sec:exp_regime2}), parallel/black-box scaling holds (\S\ref{sec:exp_regime1}), and each operator matters (\S\ref{sec:ablations}).

\begin{figure*}[t]
\centering
\includegraphics[width=0.84\linewidth]{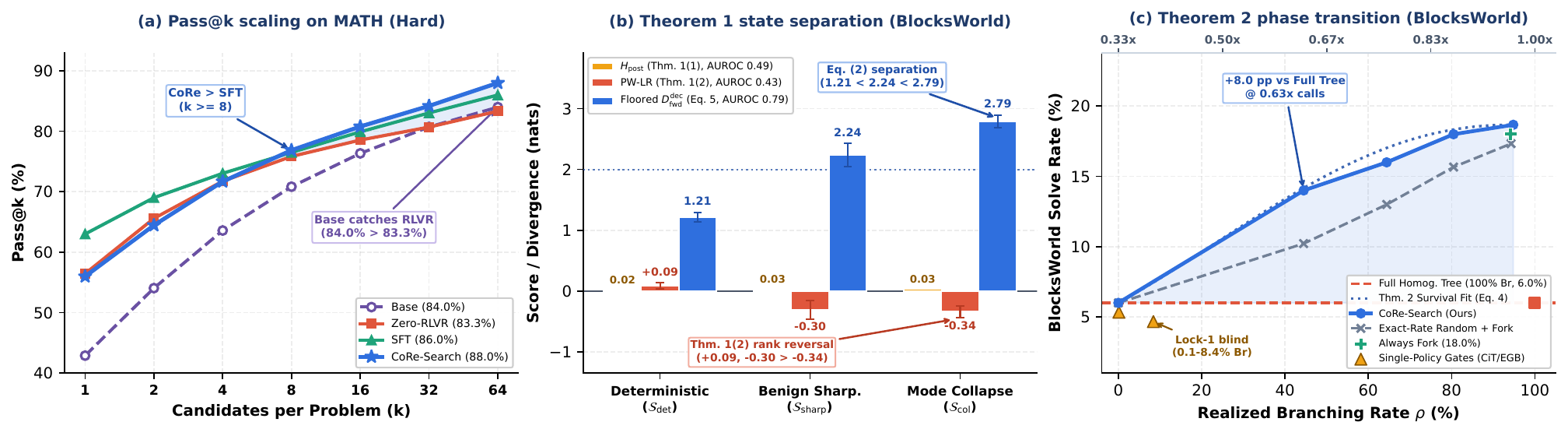}
\caption{\textbf{Support restoration reverses $\mathrm{Pass@}k$ stagnation and verifies Theorems~\ref{thm:blinded_gating}--\ref{thm:pareto_phase}.} \textbf{(a)} On MATH (Hard, $k{=}1\dots 64$), Base catches Zero-RLVR at $k{\ge}32$, while CoRe-Search overtakes SFT from $k{=}8$ ($88.0\%$ at $k{=}64$). \textbf{(b)} On $593$ 4-depth multi-action low-entropy BlocksWorld states (\texttt{Qwen3-8B}, $H_{\mathrm{post}}{\le}0.25$; primary-chain audit vs.\ full-tree Table~\ref{tab:rq1_auroc}b), $H_{\mathrm{post}}$ stays flat and PW-LR reverses rank, while floored $D_{\mathrm{fwd}}^{\mathrm{dec}}$ separates $\mathcal{S}_{\mathrm{det}} < \mathcal{S}_{\mathrm{sharp}} < \mathcal{S}_{\mathrm{col}}$ (Theorem~\ref{thm:blinded_gating}). \textbf{(c)} On BlocksWorld (\texttt{Qwen3-8B}), CoRe-Search beats Full Tree ($6.0\%$) and exact-rate Random+Fork, reaching $14.0\%$ at $0.63\times$ calls ($\rho{=}44.5\%$; Theorem~\ref{thm:pareto_phase}).}
\label{fig:rq1_theory}
\end{figure*}

\subsection{Experimental Setup}
\label{sec:setup}

\paragraph{Benchmarks and models.}
Following \citet{li2026cit}, we evaluate $D{>}1$ tree search and $D{=}1$ parallel scaling across four settings:
\textbf{Planning}: BlocksWorld \cite{valmeekam2023planbench} [$n{=}150$, $4$--$6$ blocks] in PDDL with the good-tower heuristic \cite{slaney2001blocksworld}, on \texttt{Llama-3.1-8B-Instruct} \cite{grattafiori2024llama} and \texttt{Qwen3-8B} \cite{yang2025qwen3} (base or \texttt{Llama-3.1-8B} probes);
\textbf{Math}: MATH \cite{lightman2024lets} [$n{=}500$; Hard $n{=}262$] and AIME~2024--2025 [$n{=}60$] on SimpleRL-7B \cite{zeng2025simplerl}, with Qwen2.5-Math-7B/1.5B-Instruct priors \cite{yang2024qwen25math} and Qwen2.5-Math-PRM-7B \cite{zhang2025lessons};
\textbf{Code \& Open-Ended}: LiveCodeBench (LCB) \cite{jain2025livecodebench} [$n{=}167$] on Qwen3-8B with unit tests, and WildBench \cite{lin2025wildbench} [$n{=}1{,}024$] on \texttt{Llama-3.1-8B-Instruct} (Gemini-3.8-Flash checklists, BGE $N_{\mathrm{eff}}$); and
\textbf{Commercial APIs}: DeepSeek-V4.1 and GPT-6.1-sol lacking logit/temperature access, with local $1.5\text{B}$--$8\text{B}$ probes on BeyondAIME \cite{bytedance_seed_2025_beyondaime} [$n{=}100$], CMIMC~2025 [$n{=}40$], AIME [$n{=}60$], LCB [$n{=}80$], and WildBench [$n{=}1{,}024$].
Local runs use $4{\times}$L20 GPUs (Table~\ref{tab:app_hyper}, Figures~\ref{fig:app_prompts}--\ref{fig:app_prompts_part2}).
\paragraph{Baselines and matched serving.}
In tree search ($k{=}3, B{=}3$), we compare Single Chain, Full Tree \cite{yao2023tot,hao2023rap}, FETCH \cite{wang2025fetch}, EGB, UAA \cite{huang2026uaa}, CiT (\texttt{BN-DP}/\texttt{BN-SC}, \citealp{li2026cit}), and four controls: \textbf{Always Fork} ($100\%$ forking w/o Lock~1), \textbf{Multi-Temp} ($T{\in}\{0.5, 0.9, 1.3\}$), \textbf{SC-MCTS* Div-Scorer} \cite{gao2024scmcts}, and \textbf{Exact-Budget Random Gate (+Fork)} (locked to $\rho$), on identical \texttt{Dual-vLLM} workers (Tables~\ref{tab:app_serving}, \ref{tab:app_blocks}).

\begin{table*}[t]
\centering
\small
\renewcommand{\arraystretch}{0.93}
\resizebox{\textwidth}{!}{%
\begin{tabular}{lccccccccccccccccc}
\toprule
\multirow{2}{*}{\textbf{Method}} & \multicolumn{5}{c}{\textbf{BlocksWorld (Llama-3.1)}} & \multicolumn{4}{c}{\textbf{BlocksWorld (Qwen3)}} & \multicolumn{3}{c}{\textbf{BlocksWorld (Black-Box)}} & \multicolumn{3}{c}{\textbf{AIME}} & \multicolumn{2}{c}{\textbf{MATH}} \\
\cmidrule(lr){2-6} \cmidrule(lr){7-10} \cmidrule(lr){11-13} \cmidrule(lr){14-16} \cmidrule(lr){17-18}
& \textbf{Acc$\uparrow$} & \textbf{Br\%} & \textbf{FCSR$\downarrow$} & \textbf{BER$\uparrow$} & \textbf{Time$\downarrow$} & \textbf{Acc$\uparrow$} & \textbf{Br\%} & \textbf{BER$\uparrow$} & \textbf{Time$\downarrow$} & \textbf{Acc$\uparrow$} & \textbf{FCSR$\downarrow$} & \textbf{BER$\uparrow$} & \textbf{Acc$\uparrow$} & \textbf{VRR} & \textbf{Tok$\downarrow$} & \textbf{Acc$\uparrow$} & \textbf{Tok$\downarrow$} \\
\midrule
Single Chain & 2.0 & 0.0 & 1.00 & -- & \textbf{49s} & 6.0 & 0.0 & -- & 42s & 6.0 & 1.00 & -- & 18.3 & \textbf{1.000} & \textbf{0.62M} & 70.6 & \textbf{2.56M} \\
\midrule
Full Tree (ToT-BS) & 24.0 & 100 & \textbf{.00} & 48.4 & 225s & 6.0 & 100 & 8.2 & 101s & 6.7 & \textbf{.00} & 8.9 & \textbf{20.0} & .750 & 4.81M & 77.2 & 22.5M \\
FETCH \cite{wang2025fetch} & 23.3 & 100 & \textbf{.00} & 48.3 & 230s & 6.0 & 100 & 8.0 & 106s & 6.0 & \textbf{.00} & 8.2 & \textbf{20.0} & .632 & 4.32M & 77.8 & 18.6M \\
Multi-Temp ($0.5/0.9/1.3$) & 22.7 & 100 & \textbf{.00} & 49.1 & 233s & 6.0 & 100 & 9.7 & 105s & 6.0 & \textbf{.00} & 10.3 & 13.3 & .667 & 3.18M & 76.8 & 19.0M \\
SC-MCTS* Div-Scorer & 24.7 & 100 & \textbf{.00} & 47.3 & 556s & 6.0 & 100 & 6.7 & 217s & 7.3 & \textbf{.00} & 7.6 & 16.7 & .625 & 5.06M & 76.8 & 23.8M \\
Always Fork (w/o Lock~1) & 33.3 & 98.0 & \textbf{.00} & 67.7 & 222s & \textbf{18.0} & 94.2 & 41.0 & 193s & \textbf{83.3} & \textbf{.00} & 86.9 & 15.0 & .692 & 4.30M & \textbf{79.8} & 19.8M \\
\midrule
EGB (Entropy Gate) & 3.3 & 11.8 & .82 & 56.3 & 89s & 5.3 & 0.1 & 0.0 & 42s & 4.0 & 1.00 & -- & 8.3 & .714 & 1.13M & 73.0 & 7.31M \\
UAA \cite{huang2026uaa} & 2.7 & 4.6 & .92 & 65.5 & 54s & 5.3 & 0.0 & -- & \textbf{38s} & 6.0 & .92 & 58.3 & 11.7 & \textbf{1.000} & 0.98M & 74.6 & 6.75M \\
CiT (\texttt{BN-DP}) \cite{li2026cit} & 2.0 & 14.6 & .87 & 51.3 & 125s & 4.7 & 8.4 & 13.6 & 67s & 4.0 & .89 & 15.4 & 13.3 & .889 & 2.44M & 70.6 & 8.62M \\
CiT (\texttt{BN-SC}) \cite{li2026cit} & 2.7 & 10.2 & .88 & \textbf{90.4} & 142s & 6.7 & 0.2 & \textbf{100.0} & 68s & 6.0 & .996 & \textbf{100.0} & 15.0 & .600 & 3.95M & 77.4 & 15.6M \\
\midrule
Random Gate (+Fork, exact $\rho$) & 33.7 & 93.3 & .05 & 68.8 & 217s & 15.7 & 80.5 & 41.4 & 179s & 38.7 & .44 & 90.3 & 18.3 & .733 & 1.93M & 76.0 & 11.9M \\
\rowcolor[RGB]{232,243,252}
\textbf{\textcolor{bpOurs}{CoRe-Search (Ours)}} & \textbf{35.3}$^\ddagger$ & 93.3 & .03 & 68.5 & 220s & \textbf{18.0}$^\ddagger$ & 80.5 & 43.1 & 193s & 35.3$^\ddagger$ & .39 & 90.0 & 16.7 & .769 & 3.10M & 77.0$^*$ & 12.4M \\
\bottomrule
\end{tabular}}
\caption{\textbf{Depth-$D$ selective tree search} ($k{=}3, B{=}3$, Acc/BER in \%, shortest-path FCSR, `--': $0\%$ Br., best in \textbf{bold}). BlocksWorld uses identical \texttt{Dual-vLLM} workers ($\rho$ sweep to $37.3\%$/$18.7\%$ in Table~\ref{tab:app_blocks}); black-box pairs Qwen3-8B with a Llama-3.1-8B probe and $\{a_1,a_{\mathrm{ref}}\}$ exclusion ($55\%$ Br., $187$\,s vs.\ Full Tree $261$\,s; $35.3\%$ w/o probe reuse). $^\ddagger p{<}.01$ vs.\ Full Tree, $^* p{<}.001$ vs.\ CiT-DP (two-sided tests; Appendix~\ref{app:impl}).}
\label{tab:regime2_main}
\end{table*}

\vspace{-1em}
\subsection{RQ1: Post-Training Blinds Policy Gates}
\label{sec:exp_rq1}

Post-training trades strategic breadth for single-pass sharpness, inducing multi-sample stagnation and single-policy gate blindness (Table~\ref{tab:rq1_auroc}a, Figure~\ref{fig:rq1_theory}a). On \texttt{Qwen2.5-Math-7B}, SFT and Zero-RLVR compress $N_{\mathrm{eff}}$ while inflating consensus $\mathrm{FCSR}$ past $50\%$ (and entropy $\mathrm{FCSR}{=}1.000$ under RLVR). Across $k{=}1\dots 64$ (Appendix~\ref{app:topk_passk}), i.i.d.\ sampling cannot recover erased modes so Base overtakes Zero-RLVR at $k{=}64$, whereas anchored CoRe-Search preserves $k{=}1$ sharpness and beats SFT from $k{=}8$ on MATH Hard ($88.0\%$ at $k{=}64$). Confirming Theorem~\ref{thm:blinded_gating} at low entropy (Table~\ref{tab:rq1_auroc}b, Figure~\ref{fig:rq1_theory}b), $H_{\mathrm{post}}$ nears chance on RL-sharpened planning and PW-LR drops \emph{below} chance under rank reversal; step-level $D_{\mathrm{fwd}}^{\mathrm{dec}}$/$M_{\mathrm{eras}}$ lead \texttt{Qwen3-8B} planning ($H_{\mathrm{post}}$ leads SFT \texttt{Llama-3.1-8B}), while bottleneck $U_{\mathrm{CoRe}}$ leads math/code ($0.630$--$0.853$ AUROC; under sequence-mean $H_{\mathrm{post}}$ filtering, local-window $H_{\mathrm{post}}$/DeepConf retain partial AUROC [Table~\ref{tab:app_eq6}] yet higher $\mathrm{FCSR}$ in Table~\ref{tab:regime1_main}).

\begin{table*}[t]
\centering
\small
\renewcommand{\arraystretch}{0.86}
\resizebox{\textwidth}{!}{%
\begin{tabular}{lccccccccccccccccc}
\toprule
\multirow{2}{*}{\textbf{Method}} & \multicolumn{4}{c}{\textbf{MATH (7B Prior)}} & \multicolumn{3}{c}{\textbf{MATH (1.5B Prior)}} & \multicolumn{3}{c}{\textbf{AIME}} & \multicolumn{4}{c}{\textbf{LiveCodeBench}} & \multicolumn{3}{c}{\textbf{WildBench}} \\
\cmidrule(lr){2-5} \cmidrule(lr){6-8} \cmidrule(lr){9-11} \cmidrule(lr){12-15} \cmidrule(lr){16-18}
& \textbf{Acc$\uparrow$} & \textbf{Hard} & \textbf{FCSR$\downarrow$} & \textbf{Out/E2E$\downarrow$} & \textbf{Acc$\uparrow$} & \textbf{FCSR$\downarrow$} & \textbf{Out/E2E$\downarrow$} & \textbf{Acc$\uparrow$} & \textbf{FCSR$\downarrow$} & \textbf{Out$\downarrow$} & \textbf{P@1$\uparrow$} & \textbf{FCSR$\downarrow$} & \textbf{$N_{\mathrm{eff}}$} & \textbf{Out$\downarrow$} & \textbf{Score$\uparrow$} & \textbf{$N_{\mathrm{eff}}\uparrow$} & \textbf{Out$\downarrow$} \\
\midrule
Single-CoT & 66.0 & 53.1 & 1.00 & 0.58 / 0.68 & 66.0 & 1.00 & 0.58 / 0.68 & 11.7 & 1.00 & 0.94 & 31.7 & 1.00 & 1.00 & 0.63 & 4.32 & 1.00 & 0.72 \\
\midrule
\multicolumn{18}{l}{\emph{\textbf{Consensus / Vote-Only Selection} (majority vote on Math; execution-output consensus on LiveCodeBench; semantic-medoid consensus on WildBench)}} \\
EGB (Vote) & 69.0 & 56.1 & .612 & \textbf{1.36} / \textbf{1.61} & 69.0 & .612 & \textbf{1.36} / \textbf{1.61} & 15.0 & .642 & \textbf{2.74} & 36.5 & .447 & 1.43 & \textbf{2.24} & 4.37 & 1.22 & \textbf{1.91} \\
DeepConf (Vote) \cite{fu2025deepconf} & 71.4 & 59.2 & .412 & 1.75 / 2.06 & 71.4 & .412 & 1.75 / 2.06 & 15.0 & .623 & 2.95 & \textbf{38.9} & .439 & 1.49 & 2.31 & 4.39 & 1.20 & 2.31 \\
Adaptive-SC (Vote) & \textbf{74.6} & \textbf{63.0} & .459 & 2.24 / 2.63 & \textbf{74.6} & .459 & 2.24 / 2.63 & 20.0 & \textbf{.226} & 6.54 & 35.9 & .842 & 1.60 & 2.25 & 4.36 & 1.24 & 2.23 \\
\rowcolor[RGB]{244,249,254}
\textbf{\textcolor{bpOurs}{CoRe (Gate + i.i.d., Vote)}} & 73.8$^\dagger$ & 62.2 & \textbf{.224} & 2.30 / 3.24 & 73.8$^\dagger$ & \textbf{.218} & 2.32 / 3.26 & 21.7 & .264 & 5.47 & 37.1 & \textbf{.237} & 1.63 & 3.01 & 4.39 & 1.25 & 3.20 \\
\rowcolor[RGB]{232,243,252}
\textbf{\textcolor{bpOurs}{CoRe-Search ($D{=}1$, Vote)}} & 72.4$^*$ & 60.3 & \textbf{.224} & 2.14 / 3.57 & 73.6$^*$ & \textbf{.218} & 2.17 / 3.58 & \textbf{23.3}$^\S$ & .264 & 5.09 & 32.9 & \textbf{.237} & \textbf{1.67} & 2.80 & \textbf{4.46}$^\ddagger$ & \textbf{1.31} & 3.22 \\
Self-Consistency (Full-$K$, Vote) & \emph{75.0} & \emph{63.4} & -- & \emph{3.48 / 4.07} & \emph{75.0} & -- & \emph{3.48 / 4.07} & \emph{21.7} & -- & \emph{7.77} & \emph{39.5} & -- & \emph{1.77} & \emph{3.82} & \emph{4.40} & \emph{1.35} & \emph{4.34} \\
\midrule
\multicolumn{18}{l}{\emph{\textbf{Verifier Selection} (Math \texttt{+PRM-7B} with \texttt{PRM-7B} forward tokens in \texttt{E2E}; unit-test execution on LiveCodeBench; checklist-free G-Eval self-rating on WildBench)}} \\
EGB (+PRM / Verifier) & 69.4 & 56.9 & .612 & \textbf{1.36} / \textbf{2.74} & 69.4 & .612 & \textbf{1.36} / \textbf{2.74} & 15.0 & .642 & \textbf{2.74} & 43.1 & .447 & 1.43 & \textbf{2.24} & 4.44 & 1.22 & \textbf{1.91} \\
DeepConf (+PRM / Verifier) \cite{fu2025deepconf} & 72.6 & 60.7 & .412 & 1.75 / 3.74 & 72.6 & .412 & 1.75 / 3.74 & 15.0 & .623 & 2.95 & 44.3 & .439 & 1.49 & 2.31 & 4.41 & 1.20 & 2.31 \\
Adaptive-SC (+PRM / Verifier) & \textbf{76.2} & \textbf{65.3} & .459 & 2.24 / 5.29 & \textbf{76.2} & .459 & 2.24 / 5.29 & \textbf{21.7} & \textbf{.226} & 6.54 & 46.7 & .842 & 1.60 & 2.25 & \textbf{4.51} & 1.24 & 2.23 \\
\rowcolor[RGB]{244,249,254}
\textbf{\textcolor{bpOurs}{CoRe (Gate + i.i.d., +PRM / Verif.)}} & 75.2$^\dagger$ & 64.5 & \textbf{.224} & 2.30 / 5.72 & 75.0$^\dagger$ & \textbf{.218} & 2.32 / 5.76 & \textbf{21.7} & .264 & 5.47 & \textbf{47.9}$^\S$ & \textbf{.237} & 1.63 & 3.01 & 4.46 & 1.25 & 3.20 \\
\rowcolor[RGB]{232,243,252}
\textbf{\textcolor{bpOurs}{CoRe-Search ($D{=}1$, +PRM / Verif.)}} & 74.2$^*$ & 63.4 & \textbf{.224} & 2.14 / 6.09 & 74.6$^*$ & \textbf{.218} & 2.17 / 6.11 & 18.3 & .264 & 5.09 & 45.5 & \textbf{.237} & \textbf{1.67} & 2.80 & 4.49$^\sharp$ & \textbf{1.31} & 3.22 \\
Best-of-$N$ (Full-$K$, +PRM / Verif.) & \emph{76.8} & \emph{66.0} & -- & \emph{3.48 / 8.19} & \emph{76.8} & -- & \emph{3.48 / 8.19} & \emph{25.0} & -- & \emph{7.77} & \emph{53.9} & -- & \emph{1.77} & \emph{3.82} & \emph{4.54} & \emph{1.35} & \emph{4.34} \\
\bottomrule
\end{tabular}}
\caption{\textbf{Depth-1 adaptive parallel scaling} across shared rollout pools under matched selectors (SimpleRL-7B on MATH/AIME, Qwen3-8B on LCB, Llama-3.1-8B on WildBench [$\mathrm{FCSR}$: $.953$ Adaptive-SC, $.633$ EGB, $.560$ DeepConf $\to\mathbf{.313}$]; `--': full-$K$). \texttt{Out/E2E} ($10^3$ tokens) includes $\pi_{\mathrm{ref}}$ prefill/fork and (\texttt{+PRM-7B} block) \texttt{PRM-7B} tokens (Always Fork +PRM: $75.2/76.0\%$ at $8.71/8.70\text{k}$). Best adaptive per block in \textbf{bold} ($^\ddagger p{\le}.036$ vs.\ Adaptive-SC \& EGB; $^\dagger p{\le}.013$ vs.\ EGB \& DeepConf; $^* p{\le}.005$, $^\S p{\le}.031$ vs.\ EGB; $^\sharp p{=}.043$ vs.\ DeepConf).}
\label{tab:regime1_main}
\end{table*}

\begin{table*}[t]
\centering
\small
\renewcommand{\arraystretch}{0.89}
\begin{minipage}{0.56\textwidth}
\centering
\textbf{(a) Component \& equal-cost Eq.~\eqref{eq:ucore} gate ablations}\\[1pt]
\resizebox{\linewidth}{!}{%
\begin{tabular}{lccccc}
\toprule
\textbf{Variant} & \textbf{BlocksWorld} & \textbf{AIME} & \textbf{MATH (7B)} & \textbf{MATH (1.5B)} & \textbf{Gate Audit} \\
\emph{\scriptsize Metric} & {\scriptsize Acc / FCSR$\downarrow$} & {\scriptsize Acc / Ora} & {\scriptsize Acc / Ora} & {\scriptsize Acc} & {\scriptsize AUROC$_{\mathrm{low}}$ / FCSR$\downarrow$} \\
\midrule
\rowcolor[RGB]{232,243,252}
\textbf{\textcolor{bpOurs}{Full CoRe-Search}} & \textbf{35.3} / \textbf{.030} & 16.7 / 21.7 & 74.2 / 78.4 & 74.6 & \textbf{.695} / \textbf{.224} \\
Single-policy gate (mean $H_{\mathrm{post}}$) & 2.0 / .899 & 13.3 / 18.3 & 72.0 / 76.0 & 72.6 & .568 / .288 \\
Pointwise log-ratio gate & 10.7$^\dagger$ / .742 & 11.7 / 18.3 & 70.4 / 74.2 & 70.4 & .563 / .359 \\
Exact $H(\bar{\pi}_\alpha)$ (with $\alpha H_{\mathrm{ref}}$) & 34.7 / .068 & 15.0 / 18.3 & 72.4 / 76.4 & 72.6 & .510 / .353 \\
Unreweighted $(1{-}\alpha)H_{\mathrm{post}}{+}\mathrm{JSD}_\alpha$ & 26.7 / .066 & \textbf{18.3} / \textbf{25.0} & 73.8 / 78.4 & 73.8 & .613 / .247 \\
Matched-rate random gate & 33.7 / .050 & \textbf{18.3} / \textbf{25.0} & 71.8 / 73.6 & 71.0 & .500 / .459 \\
w/o Lock~2 fork (Gate + i.i.d.) & 13.3 / .072 & 13.3 / 20.0 & \textbf{75.2} / \textbf{78.8} & \textbf{75.0} & \textsf{\scriptsize Same} \\
\bottomrule
\end{tabular}}
\end{minipage}
\hfill
\begin{minipage}{0.42\textwidth}
\centering
\textbf{(b) Controlled Lock-3 verifier typicality audit}\\[1pt]
\resizebox{\linewidth}{!}{%
\begin{tabular}{llccc}
\toprule
\textbf{Benchmark (Verifier)} & \textbf{Variant} & \textbf{Ora / BER} & \textbf{VRR$\uparrow$} & \textbf{Acc$\uparrow$} \\
\midrule
\multirow{2}{*}{MATH (\emph{PRM-7B})}
& Gate + i.i.d. & \textbf{78.8} {\scriptsize(Ora)} & \textbf{.954} & \textbf{75.2} \\
& Gate + Fork & 78.4 {\scriptsize(Ora)} & \textcolor{bpPrior}{.946} & 74.2 \\
\midrule
\multirow{2}{*}{LiveCodeBench (\emph{Unit Tests})}
& Gate + i.i.d. & \textbf{31.0} {\scriptsize(BER)} & \textbf{1.000} & \textbf{47.9} \\
& Gate + Fork & 26.4 {\scriptsize(BER)} & \textbf{1.000} & 45.5 \\
\midrule
\multirow{2}{*}{BlocksWorld (\emph{Tower Heur.})}
& $h_{\mathrm{protect}}{=}0$ & \textbf{50.2} {\scriptsize(BER)} & .970 & 10.7 \\
& $h_{\mathrm{protect}}{=}2$ & 49.1 {\scriptsize(BER)} & \textbf{.991} & \textbf{14.0} \\
\bottomrule
\end{tabular}}
\end{minipage}
\caption{\textbf{Component, gate, and verifier typicality ablations.} (a) BlocksWorld: \texttt{Dual-vLLM} \texttt{Llama-3.1-8B} ($\rho{\approx}89$--$93\%$, as Table~\ref{tab:regime2_main}; $^\dagger n_{\mathrm{cal}}$-calibrated $L_{\mathrm{fork}}{=}12$, $36.6\%$ Br.); AIME: $D{>}1$ tree ($k{=}3, B{=}3$); MATH \& Gate Audit: \emph{same} unified $n{=}500$ 2-i.i.d.+4-fork \texttt{+PRM-7B} pool as Table~\ref{tab:regime1_main} ($K{=}6, \rho{=}58\%$). (b) MATH: same 7B pool (4-i.i.d.+2-fork: $79.8\%$ Ora / $76.0\%$ Acc; on 113 valid pairs PRM tracks typicality at $r_{\mathrm{partial}}{=}+0.437$ with $14.1\%$ [12/85] flips); BlocksWorld: \texttt{Qwen3-8B} ($\rho{\approx}45\%$).}
\label{tab:ablations_funnel}
\end{table*}

\subsection{RQ2: Selective Tree Search}
\label{sec:exp_regime2}

\begin{figure}[t]
\centering
\includegraphics[width=\linewidth]{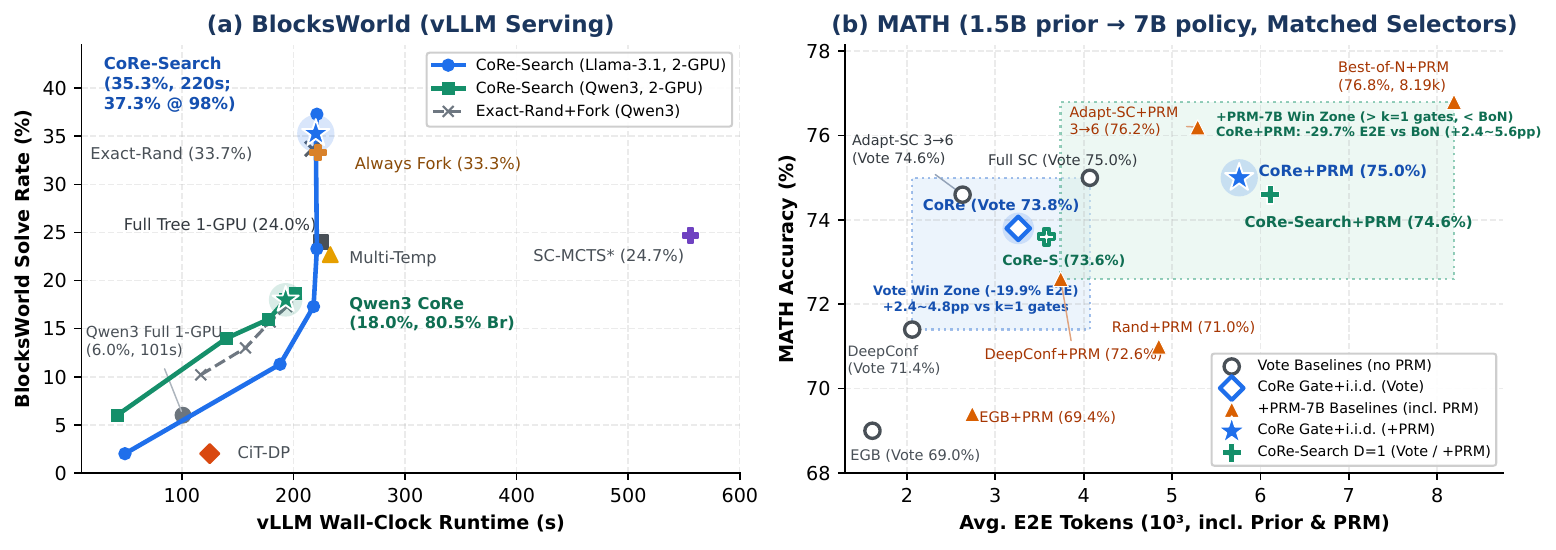}
\caption{\textbf{Runtime and matched-selector token frontiers.} \textbf{(a)} BlocksWorld runtime vs.\ solve rate. \textbf{(b)} Unified-pool MATH ($1.5\text{B}{\to}7\text{B}$) split into Vote-only and \texttt{+PRM-7B} selectors (\texttt{E2E} includes \texttt{PRM-7B} tokens).}
\label{fig:pareto_blocks}
\end{figure}

Across planning and math trees, proposal homogenization---not search width---is the bottleneck (Table~\ref{tab:regime2_main}, Figures~\ref{fig:rq1_theory}c, \ref{fig:pareto_blocks}a): uniform, multi-temperature, and divergence-rescoring searches stall on duplicated dead-ends, Always Fork restores erased transitions, and single-policy gates (EGB, UAA, CiT) collapse to $0\%$ on $6$-block horizons (Table~\ref{tab:app_blocks}). Confirming Theorem~\ref{thm:pareto_phase}, \textbf{CoRe-Search} beats Always Fork and exact-rate Random on \texttt{Llama-3.1-8B} ($35.3\%$ vs.\ $33.3\%$/$33.7\%$), matches Always Fork on \texttt{Qwen3-8B} ($18.0\%$, $80.5\%$ vs.\ $94.2\%$ Br.), and beats Random across all \texttt{Qwen3-8B} budgets ($\rho{\in}[45\%, 95\%]$), whereas Random matches/edges it at mid budgets on SFT \texttt{Llama-3.1-8B}, 1-sample black-box planning ($38.7\%$ vs.\ $35.3\%$), and $n{=}60$ AIME trees ($18.3\%$ vs.\ $16.7\%$; Appendix~\ref{app:blocks_sig}). On MATH, online OR-gating ($L_{\mathrm{fork}}{=}20$, $41.8\%$ Br.) matches Full Tree ($77.0\%$ vs.\ $77.2\%$) at $-45\%$ tokens ($12.4\text{M}$ vs.\ $22.5\text{M}$; Table~\ref{tab:app_math500_tree}), and black-box planning cuts runtime by $28\%$ vs.\ Full Tree. White-box \texttt{Dual-vLLM} runs $\pi_{\mathrm{post}}$ and $\pi_{\mathrm{ref}}$ on $2$ concurrent GPUs ($3.36$--$4.65\times$ over sequential IPC; Table~\ref{tab:app_serving}), trading ${\sim}2\times$ GPU-seconds on short-action BlocksWorld for $1.5$--$3\times$ solve rates while saving $36$--$45\%$ tokens on AIME/MATH.

\begin{table}[t]
\centering
\small
\renewcommand{\arraystretch}{0.93}
\resizebox{\columnwidth}{!}{%
\begin{tabular}{lcccccccc}
\toprule
\multirow{2}{*}{\textbf{Method ($K{=}4$)}} & \multicolumn{3}{c}{\textbf{AIME (DeepSeek-V4.1)}} & \multicolumn{2}{c}{\textbf{BeyondAIME (DS)}} & \multicolumn{2}{c}{\textbf{AIME (GPT-6.1-sol)}} & \textbf{LCB} \\
\cmidrule(lr){2-4} \cmidrule(lr){5-6} \cmidrule(lr){7-8} \cmidrule(lr){9-9}
& \textbf{Acc$\uparrow$} & \textbf{Calls$\downarrow$} & \textbf{E2E$\downarrow$} & \textbf{Acc$\uparrow$} & \textbf{Calls$\downarrow$} & \textbf{Acc$\uparrow$} & \textbf{Calls$\downarrow$} & \textbf{P@1$\uparrow$} \\
\midrule
Single-CoT & 63.3 & \textbf{1.00} & \textbf{1.91k} & 46.0 & \textbf{1.00} & 95.0 & \textbf{1.00} & 38.8 \\
CiT (\texttt{BN-DP}) & 61.7 & 4.37 & 8.56k & 51.0 & 4.93 & 96.7 & 2.07 & 57.5 \\
Adaptive-SC & 63.3 & 3.12 & 7.04k & 51.0 & 3.49 & 96.7 & 2.20 & 61.3 \\
Full i.i.d.\ SC & 63.3 & 4.28 & 8.79k & 51.0 & 4.29 & 96.7 & 4.03 & 61.3 \\
\midrule
Random Cross-Family & 68.1 & 2.91 & 4.63k & 59.4 & 3.31 & 96.4 & 2.84 & \textbf{93.8} \\
Always-On Cross-Family & \textbf{73.3} & 4.27 & 7.66k & \textbf{68.0} & 4.21 & \textbf{98.3} & 4.02 & \textbf{93.8} \\
\rowcolor[RGB]{232,243,252}
\textbf{\textcolor{bpOurs}{CoRe-Search (Ours)}} & \textbf{73.3}$^*$ & 3.07 & 5.69k & \textbf{68.0}$^\ddagger$ & 3.39 & \textbf{98.3} & 2.85 & \textbf{93.8}$^\dagger$ \\
\bottomrule
\end{tabular}}
\caption{\textbf{Commercial black-box APIs.} Mutual probing between \texttt{DeepSeek-V4.1} (DS) and \texttt{GPT-6.1-sol} across AIME, BeyondAIME, and LCB (Random CF: $50$ exact-rate permutations; Table~\ref{tab:app_blackbox_full}). $^*p{\le}.047$ vs.\ Random/CiT; $^\ddagger p{\le}10^{-4}$ vs.\ i.i.d.\ SC \& Random; $^\dagger p{\le}10^{-4}$ vs.\ i.i.d.\ SC ($100\%$ LCB).}
\label{tab:blackbox_frontier}
\end{table}

\subsection{RQ3: Parallel and Black-Box Scaling}
\label{sec:exp_regime1}

\paragraph{Open-weight parallel scaling.}
Across all five $D{=}1$ tasks (Table~\ref{tab:regime1_main}), cross-distribution gating cuts $\mathrm{FCSR}$ by $1.8$--$3.5\times$ over single-rollout gates (and $.842/.953{\to}\mathbf{.237/.313}$ over Adaptive-SC on code/open-ended). Under \emph{Vote-Only}, prefix forking beats even Full-$K$ SC on collapsed \textbf{AIME} ($\mathbf{23.3\%}$ vs.\ $21.7\%$, $-35\%$ out; $p{=}.031$ vs.\ EGB) and \textbf{WildBench} ($\mathbf{4.46}$ vs.\ $4.40$, $-26\%$ out; $p{=}.036$ vs.\ Adaptive-SC), whereas $1.5\text{B}$ Gate+i.i.d.\ matches $7\text{B}$ on \textbf{MATH} ($73.8\%$ Vote at $3.26\text{k}$, $75.0\%$ \texttt{+PRM} at $5.76\text{k}$ vs.\ $8.19\text{k}$ Best-of-$N$, $-30\%$ E2E; Figure~\ref{fig:pareto_blocks}b) and beats all $k{=}1{\to}6$ gates ($p{\le}.013$). Under \emph{Verifier Selection}, unit tests lift Gate+i.i.d.\ to lead \textbf{LiveCodeBench} ($\mathbf{47.9\%}$ vs.\ $46.7\%$ Adaptive-SC, $43.1\%$ EGB; $p{=}.016$), while multi-rollout Adaptive-SC ($k{=}3{\to}K$ on $100\%$ of items) slightly leads \textbf{MATH}/\textbf{WildBench} self-rating ($76.2\%$, $4.51$ vs.\ $4.49$; n.s.\ $p{\ge}.20$) and ties Gate+i.i.d.\ on \textbf{AIME} ($\mathbf{21.7\%}$ at $+16\%$ tokens), where \texttt{PRM-7B} penalizes valid forks ($\mathrm{Ora@8}\;26.7\%{\to}\mathbf{30.0\%}$, yet $23.3\%$ Vote${\to}18.3\%$ \texttt{+PRM}; Lock~3).

\paragraph{Commercial black-box and cross-capability coupling.}
On closed APIs (Table~\ref{tab:blackbox_frontier}), cross-family probing matches always-on accuracy on AIME, BeyondAIME, and LCB ($+10.0$ to $+17.0$\,pp over i.i.d.\ SC on \texttt{DeepSeek-V4.1} math) with $19$--$29\%$ fewer math calls ($100\%$ LCB trigger); gains persist without probe reuse (Table~\ref{tab:app_blackbox_full}), and WildBench cuts calls by $27\%$ while lifting $N_{\mathrm{eff}}$ ($1.05{\to}1.42$; Table~\ref{tab:app_wildbench_judges}). Coupling with five local $1.5\text{B}$--$8\text{B}$ models (Appendix~\ref{app:weak_strong}, Table~\ref{tab:app_weak_strong}) shows \emph{exploration--execution asymmetry}: non-voting \textbf{weak-to-strong probing} matches frontier gains at $1.5\text{B}$ ($3.91{\to}3.55$ calls), whereas \textbf{strong-to-weak prefixing} lifts $N_{\mathrm{eff}}$ ($3.84{\to}4.64$) with modest AIME gain ($26.7\%{\to}28.3\%$) from solver limits.
\subsection{RQ4: Gate Cutoff and Typicality Audits}
\label{sec:ablations}
Each component targets a distinct lock (Table~\ref{tab:ablations_funnel}a). Single-policy entropy and PW-LR gates fail under collapse, whereas top-$25\%$ reference-uncertainty filtering correlates with exact semantic-mode divergence ($\rho{=}+0.357$, $p{<}10^{-17}$) and diversity erasure $\Delta N_{\mathrm{eff}}$ ($\rho{=}+0.385$/$+0.244$ on Qwen3/Llama vs.\ $+0.138$/$-0.130$ unfiltered; $U_{\mathrm{CoRe}}^{\max}$ tracks MATH $N_{\mathrm{eff}}$ at $\rho{=}+0.342$, $p{<}10^{-14}$; Table~\ref{tab:app_pos_corr}), top-$K$ support saturates at $K{=}32$ (Figure~\ref{fig:app_scaling}b), and dropping $H_{\mathrm{ref}}$ sharpens equal-cost detection (Table~\ref{tab:app_eq6}). Rankings hold across threshold/window choices (Tables~\ref{tab:app_hyper}, \ref{tab:app_pos_corr}). Matched valid-proof audits confirm \emph{verifier typicality bias} (Table~\ref{tab:ablations_funnel}b): PRMs reject $14.1\%$ of valid forks by tracking policy likelihood, whereas unit tests do not, and protected horizons consistently lift VRR (Appendix~\ref{app:blocks_sig}).

\textbf{Overall Takeaways.}
\label{sec:insights}
Our results highlight three principles: decoupled exploration and execution, where $1.5\text{B}$ priors and local $7\text{B}$ probes cheaply expose blind spots in stronger policies; regime-adaptive modularity, where cross-distribution gating suffices under strict syntax, while pivot forking or mode-excluded probing recovers collapsed planning and Olympiad modes; and protected non-monotonic recovery, where anchoring primary rollouts and shielding early detours prevents typicality-biased pruning. Qualitative cases in Appendix~\ref{app:qual_cases} further illustrate these mechanisms.

%% file: sec/6_conclusion.tex
\section{Conclusion}
\label{sec:conclusion}

We introduced \textbf{CoRe-Search}, a training-free test-time scaling framework that breaks the post-training homogenization trap. We proved that floored forward divergence against an uncollapsed reference LLM overcomes single-policy gate blindness, and paired it with anchored opening-pivot forking and a protected horizon. Across planning, math, code, and open-ended tasks, CoRe-Search advances the accuracy--compute frontier, suggesting that small or cross-family references can explore while the sharp LLM executes. Surfacing erased modes demands prior breadth rather than solver scale. Decoupling exploration from execution across models thus reconciles single-pass sharpness with test-time diversity.

%% file: sec/x_limitation.tex
\section*{Limitations}
While CoRe-Search effectively mitigates confident mode collapse across open-weight policies and closed commercial APIs, its design introduces two practical considerations.\footnote{See \S\ref{sec:insights} and Appendix~\ref{app:qual_cases} (Figures~\ref{fig:qual_cases}--\ref{fig:qual_cases_cd}) for trajectory case studies, and Appendix~\ref{app:weak_strong} (Table~\ref{tab:app_weak_strong}) for cross-capability weak-to-strong probing analyses.}
First, white-box divergence gating and prefix mixing require a shared-tokenizer reference prior (whereas cross-family setups rely on black-box semantic probing), and on strict-syntax tasks such as single-model code generation, injecting raw base-checkpoint tokens beyond a brief opening pivot can occasionally perturb surface formatting (\S\ref{sec:insights}). CoRe-Search bounds this sensitivity by preserving the unmodified policy rollout as an anchor branch and confining prior mixing to a fixed short window (default $L_{\mathrm{fork}} \in \{1, \dots, 20\}$; Table~\ref{tab:app_hyper}). Future work could incorporate adaptive pivot-length schedules, automatic reference routing, and trajectory distillation back into post-trained policies \citep{zhang2024restmcts,li2026dmpo} to internalize broader mode coverage at single-pass cost.

Second, off-the-shelf process verifiers remain susceptible to typicality bias and step-scoring variance when evaluating non-canonical trajectories (\S\ref{sec:ablations}, Table~\ref{tab:ablations_funnel}b). Although reserving a protected horizon shields early detours against transient score dips, downstream search quality remains bounded by the underlying verifier. Future work could investigate hybrid, typicality-calibrated verification that combines execution-grounded checks with debiased process reward models \citep{lightman2024lets,zhang2025lessons}, enabling joint proposal-verifier optimization and more reliable exploration.

\section*{Ethical Considerations}
All experiments use public mathematical, coding, planning, and open-ended benchmarks (PlanBench BlocksWorld, MATH, AIME, BeyondAIME, CMIMC, LiveCodeBench, and WildBench) containing no personal or sensitive data. CoRe-Search operates strictly at inference time without weight updates or new data collection. While cross-model probing can reduce redundant reasoning compute and expose single-model blind spots, agreement between two correlated language models does not guarantee factual correctness, and downstream deployments in high-stakes settings remain subject to the biases and failure modes of the underlying models and verifiers.

%% file: sec/x_appendix.tex
\appendix

\section*{Appendix of CoRe-Search}

This supplementary material provides in-depth insights into our theoretical guarantees, implementation details, extended evaluations, and qualitative analyses for \textbf{CoRe-Search}. The appendix is organized as follows:
\setcounter{tocdepth}{-1}
\addtocontents{toc}{\protect\setcounter{tocdepth}{2}}

\tableofcontents

\section{Complete Mathematical Proofs and Numerical Verification}
\label{app:proofs}

This appendix provides self-contained proofs for Theorem~\ref{thm:blinded_gating}, Theorem~\ref{thm:pareto_phase}, and Proposition~\ref{prop:blackbox_mc} from \S\ref{sec:theorems}, followed by numerical Monte Carlo verification of our analytical bounds.

\subsection{Proof of Theorem~\ref{thm:blinded_gating} (Single-Policy Non-Identifiability \& Floored Forward-KL Separability)}

\begin{proof}
\textbf{Part 1(a) (Two-World Identifiability Impossibility and Entropy Blindness).}
Fix any sharpened policy distribution $p^*$ over $\mathcal{M} = \{m_1, \dots, m_M\}$ ($M \ge 2$) satisfying $p^*(m_1) = 1 - \tilde{\delta} \ge 1 - \delta$ ($\tilde{\delta} \le \delta < 1/2$). Construct two latent states that induce the \emph{exact same} policy distribution $p_t \equiv p^*$:
(i) a deterministic state $s_{\mathrm{det}}$ where $m_1$ is the unique valid next step and the uncollapsed prior satisfies $q_{\mathrm{det}}(m_1) \ge 1 - \epsilon_0$, and
(ii) a collapsed error state $s_{\mathrm{col}}$ where $m_1$ is an invalid dead-end while a valid alternative $m_2^*$ carries prior mass $q_{\mathrm{col}}(m_2^*) \ge \Delta$ ($q_{\mathrm{col}}(m_1) \le 1 - \Delta$), erased to $p^*(m_2^*) \le \tilde{\delta}$ by Reverse-KL post-training.
For \emph{any} (possibly randomized) training-free output-distribution or sample-consistency gate $g(p_t, a^{(1:k)}) \in \{0, 1\}$ that observes only $p_t$ and $k$ i.i.d.\ draws $a^{(1:k)} \sim p_t$ (without inspecting raw state text $s_t$ via trained classifiers or auxiliary prompt-level critics), the marginal distribution of $(p_t, a^{(1:k)})$ is identical under $s_{\mathrm{det}}$ and $s_{\mathrm{col}}$ (both equal to $(p^*, (p^*)^{\otimes k})$). Consequently, $\mathbb{P}(g = 1 \mid s_{\mathrm{col}}) = \mathbb{P}(g = 1 \mid s_{\mathrm{det}})$, so $\mathrm{TPR}(g) = \mathrm{FPR}(g)$ for every threshold ($\mathrm{AUROC} = 1/2$ and $\mathrm{FCSR}(g) = 1 - \mathrm{FPR}(g)$).

For the Shannon entropy gate specifically, partitioning $H(p_t) = -\sum_{m=1}^M p_t(m)\log p_t(m)$ between $\{m_1\}$ and $\bar{\mathcal{M}} = \mathcal{M}\setminus\{m_1\}$ gives:
{\small
\begin{align}
H(p_t) &= -(1-\tilde{\delta})\log(1-\tilde{\delta}) - \sum_{m \in \bar{\mathcal{M}}} p_t(m)\log p_t(m) \nonumber\\
&= h_2(\tilde{\delta}) + \tilde{\delta}\, H\!\left(\frac{p_t(\cdot \cap \bar{\mathcal{M}})}{\tilde{\delta}}\right) \nonumber\\
&\le h_2(\tilde{\delta}) + \tilde{\delta}\log(M - 1),
\label{eq:app_fano}
\end{align}}
by the maximum-entropy bound over $|\bar{\mathcal{M}}| = M - 1$ outcomes \cite{cover1991elements} (with $0\log 0 := 0$). Since $f(u) := h_2(u) + u\log(M-1)$ has derivative $f'(u) = \log\frac{(1-u)(M-1)}{u} > 0$ for all $u \in (0, \frac{M-1}{M})$ and $\tilde{\delta} \le \delta < \frac{1}{2} \le \frac{M-1}{M}$, $H(p_t) \le f(\delta) \le \tau_H$, forcing $\mathbb{I}[H(p_t) > \tau_H] = 0$ ($\mathrm{FCSR} = 1$).

\textbf{Part 1(b) (Consensus-Gate False Suppression Bound).}
Draw $k$ i.i.d.\ samples $a^{(1)}, \dots, a^{(k)} \sim p_t$ and set $X_j := \mathbb{I}[a^{(j)} \in m_1] \stackrel{\text{i.i.d.}}{\sim} \mathrm{Bernoulli}(p_t(m_1))$, $\bar{X}_k = \frac{1}{k}\sum_{j=1}^k X_j$. Because $\hat{r}_{\mathrm{SC}}(s_t) = \max_{m \in \mathcal{M}} \frac{1}{k}\sum_{j=1}^k \mathbb{I}[a^{(j)} \in m] \ge \bar{X}_k$, whenever $R < 1 - \delta \le p_t(m_1)$ Hoeffding's inequality gives:
{\small
\begin{align}
\mathbb{P}\!\big(\hat{r}_{\mathrm{SC}}(s_t) < R\big)
&\le \mathbb{P}\!\big(\bar{X}_k - p_t(m_1) < -(p_t(m_1) - R)\big) \nonumber\\
&\le \exp\!\Big(-2k\big(p_t(m_1) - R\big)^2\Big) \nonumber\\
&\le \exp\!\Big(-2k(1 - \delta - R)^2\Big),
\end{align}}
so $\mathbb{P}(\hat{r}_{\mathrm{SC}}(s_t) \ge R) \ge 1 - \exp(-2k(1-\delta-R)^2)$.

\textbf{Part 2 (Pointwise Log-Ratio Rank Reversal vs.\ Unconditional Floored Forward-KL Separation).}
First, compare a valid \emph{benign-sharpening} state $s_{\mathrm{sharp}}$ and an invalid \emph{targeted-collapse} state $s_{\mathrm{col}}$ sharing identical dominant policy confidence $p_t(m_1) = 1 - \delta$. On $s_{\mathrm{sharp}}$, the prior places moderate plurality mass $q_{\mathrm{sharp}}(m_1) = 1 - \Delta_1$ on valid $m_1$ and post-training retains non-erased residual tail mass $p_{\mathrm{sharp}}(m) \ge c_{\mathrm{tail}} > \varepsilon_{\min}$ for all $m \neq m_1$. On $s_{\mathrm{col}}$, a seductive greedy trap $m_1$ already carried higher prior mass $q_{\mathrm{col}}(m_1) = 1 - \Delta_2 > 1 - \Delta_1$ ($\Delta_2 < \Delta_1$), while a valid competitor subset $\mathcal{M}_{\mathrm{eras}} \subset \bar{\mathcal{M}}$ of prior mass $q_{\mathrm{col}}(\mathcal{M}_{\mathrm{eras}}) = \Delta_{\mathrm{eras}} \in (0, \Delta_2]$ is erased by Reverse-KL post-training to $p_{\mathrm{col}}(m) \le \varepsilon_{\min}$ for all $m \in \mathcal{M}_{\mathrm{eras}}$. Because pointwise log-ratio inspects only $m_1$,
{\small
\begin{equation}
\mathrm{PW}(s_{\mathrm{sharp}}) = \log\frac{1-\delta}{1-\Delta_1} > \log\frac{1-\delta}{1-\Delta_2} = \mathrm{PW}(s_{\mathrm{col}}),
\end{equation}}
proving strict rank reversal ($\mathrm{AUROC} < 1/2$ across $(s_{\mathrm{sharp}}, s_{\mathrm{col}})$ pairs). Conversely, under $\varepsilon_{\min}$-floored $p_t^{(\varepsilon_{\min})}(m) = \max(p_t(m), \varepsilon_{\min}) / Z_t$ ($1 \le Z_t \le 1 + M\varepsilon_{\min}$), on $s_{\mathrm{sharp}}$ we have $p_{\mathrm{sharp}}^{(\varepsilon_{\min})}(m_1) \ge \frac{1-\delta}{1+M\varepsilon_{\min}}$ and $p_{\mathrm{sharp}}^{(\varepsilon_{\min})}(m) \ge \frac{c_{\mathrm{tail}}}{1+M\varepsilon_{\min}}$, yielding
{\footnotesize
\begin{align}
D_{\mathrm{fwd}}^{(\varepsilon_{\min})}(s_{\mathrm{sharp}})
&\le \log(1+M\varepsilon_{\min}) + (1-\Delta_1)\log\frac{1-\Delta_1}{1-\delta} \nonumber\\
&\quad + \Delta_1\log\frac{1}{c_{\mathrm{tail}}} \nonumber\\
&\le \log(1+M\varepsilon_{\min}) + \Delta_1\log\frac{1}{c_{\mathrm{tail}}},
\end{align}}
whenever $1-\Delta_1 \le 1-\delta$. Meanwhile, on $s_{\mathrm{col}}$, $\sum_{m \in \mathcal{M}_{\mathrm{eras}}} p_{\mathrm{col}}^{(\varepsilon_{\min})}(m) \le |\mathcal{M}_{\mathrm{eras}}|\varepsilon_{\min}$ and the remaining terms satisfy $(1-\Delta_{\mathrm{eras}})\log\frac{1-\Delta_{\mathrm{eras}}}{1} = (1-\Delta_{\mathrm{eras}})\log(1-\Delta_{\mathrm{eras}})$ by the Log-Sum Inequality, giving
{\footnotesize
\begin{equation}
D_{\mathrm{fwd}}^{(\varepsilon_{\min})}(s_{\mathrm{col}})
\ge \Delta_{\mathrm{eras}}\log\frac{1}{|\mathcal{M}_{\mathrm{eras}}|\varepsilon_{\min}} - h_2(\Delta_{\mathrm{eras}}).
\end{equation}}
Since the lower bound grows as $\Delta_{\mathrm{eras}}\log(1/\varepsilon_{\min})$ while the upper bound on $s_{\mathrm{sharp}}$ approaches $\Delta_1\log(1/c_{\mathrm{tail}})$, $D_{\mathrm{fwd}}^{(\varepsilon_{\min})}(s_{\mathrm{col}}) > D_{\mathrm{fwd}}^{(\varepsilon_{\min})}(s_{\mathrm{sharp}})$ holds strictly whenever $\varepsilon_{\min} < \frac{1}{|\mathcal{M}_{\mathrm{eras}}|}\exp\!\big(-\frac{\Delta_1\log(1/c_{\mathrm{tail}}) + h_2(\Delta_{\mathrm{eras}}) + \log 2}{\Delta_{\mathrm{eras}}}\big)$ (for $M{=}5, \delta{=}0.04, \varepsilon_{\min}{=}10^{-4}$: $\mathrm{PW}(s_{\mathrm{sharp}}){=}0.69 > 0.41{=}\mathrm{PW}(s_{\mathrm{col}})$ vs.\ $D_{\mathrm{fwd}}^{(10^{-4})}(s_{\mathrm{col}}){=}2.41 > 1.00{=}D_{\mathrm{fwd}}^{(10^{-4})}(s_{\mathrm{sharp}})$, qualitatively consistent with the full-benchmark \texttt{Qwen3-8B} state audit in Figure~\ref{fig:rq1_theory}b). Note that if $q_t(m_1) = \epsilon \ll 1$ and $1-\epsilon$ off-mode prior mass is erased (extreme low-prior skill gain), both $\mathrm{PW}$ and $D_{\mathrm{fwd}}^{(\varepsilon_{\min})}$ exceed collapsed thresholds because any prior-referenced score detects support shift; CoRe-Search handles this regime losslessly by retaining $a_1 \sim p_t$ as Branch~1.

Now consider general separation between $s_{\mathrm{col}}$ and $s_{\mathrm{det}}$ under $p_t^{(\varepsilon_{\min})}(m) = \max(p_t(m), \varepsilon_{\min}) / Z_t$ with $\varepsilon_{\min} \in (0, \delta/M]$, where $1 \le Z_t = \sum_{m'=1}^M \max(p_t(m'), \varepsilon_{\min}) \le 1 + M\varepsilon_{\min}$.
On \emph{any} collapsed state $s_{\mathrm{col}}$ with $q_t(m_1) = 1 - \tilde{\Delta} \le 1 - \Delta$ ($\tilde{\Delta} \ge \Delta$) and $p_t(m_1) = 1 - \tilde{\delta} \ge 1 - \delta$, the total floored tail mass satisfies $\sum_{m \in \bar{\mathcal{M}}} p_t^{(\varepsilon_{\min})}(m) \le \frac{\tilde{\delta} + (M-1)\varepsilon_{\min}}{Z_t} \le \delta + (M-1)\varepsilon_{\min} =: \delta_\varepsilon$, while $p_t^{(\varepsilon_{\min})}(m_1) \le 1$. Applying the Log-Sum Inequality over $\bar{\mathcal{M}}$:
{\footnotesize
\begin{align}
D_{\mathrm{fwd}}^{(\varepsilon_{\min})}(s_{\mathrm{col}})
&= (1-\tilde{\Delta})\log\frac{1-\tilde{\Delta}}{p_t^{(\varepsilon_{\min})}(m_1)} \nonumber\\
&\quad + \sum_{m \in \bar{\mathcal{M}}} q_t(m)\log\frac{q_t(m)}{p_t^{(\varepsilon_{\min})}(m)} \nonumber\\
&\ge (1-\tilde{\Delta})\log(1-\tilde{\Delta}) + \tilde{\Delta}\log\frac{\tilde{\Delta}}{\delta_\varepsilon} \nonumber\\
&= \tilde{\Delta}\log\frac{1}{\delta_\varepsilon} - h_2(\tilde{\Delta}) \nonumber\\
&\ge \Delta\log\frac{1}{\delta_\varepsilon} - h_2(\Delta),
\end{align}}
because $g(u) := u\log(u/\delta_\varepsilon) + (1-u)\log(1-u)$ has derivative $g'(u) = \log\frac{u}{(1-u)\delta_\varepsilon} \ge 0$ for all $u \ge \Delta \ge \delta_\varepsilon \ge \frac{\delta_\varepsilon}{1+\delta_\varepsilon}$.

Conversely, on \emph{any} deterministic state $s_{\mathrm{det}}$ with $q_t(m_1) = 1 - \tilde{\epsilon} \ge 1 - \epsilon_0$ ($\tilde{\epsilon} \in [0, \epsilon_0]$) and $p_t(m_1) \ge 1 - \delta$ (allowing \emph{arbitrary} residual tail probabilities $p_t(m) \in [0, \delta]$, including $p_t(m) \to 0^+$ or $\tilde{\epsilon} = 0$), note that $q_t(m)\log q_t(m) \le 0$ for every $m$, $\max(p_t(m_1), \varepsilon_{\min}) \ge 1-\delta$, and $\max(p_t(m), \varepsilon_{\min}) \ge \varepsilon_{\min}$ for $m \in \bar{\mathcal{M}}$:
{\footnotesize
\begin{align}
D_{\mathrm{fwd}}^{(\varepsilon_{\min})}(s_{\mathrm{det}})
&= \log Z_t + \sum_{m=1}^M q_t(m)\log q_t(m) \nonumber\\
&\quad - q_t(m_1)\log\max(p_t(m_1),\varepsilon_{\min}) \nonumber\\
&\quad - \sum_{m\in\bar{\mathcal{M}}} q_t(m)\log\max(p_t(m),\varepsilon_{\min}) \nonumber\\
&\le \log(1 + M\varepsilon_{\min}) + (1-\tilde{\epsilon})\log\frac{1}{1-\delta} \nonumber\\
&\quad + \tilde{\epsilon}\log\frac{1}{\varepsilon_{\min}} \nonumber\\
&\le \log\frac{1 + M\varepsilon_{\min}}{1 - \delta} + \epsilon_0\log\frac{1}{\varepsilon_{\min}}.
\end{align}}
Comparing the general bounds gives strict separation $D_{\mathrm{fwd}}^{(\varepsilon_{\min})}(s_{\mathrm{col}}) > D_{\mathrm{fwd}}^{(\varepsilon_{\min})}(s_{\mathrm{det}})$ whenever $\epsilon_0 < \big[\Delta\log(1/\delta_\varepsilon) - h_2(\Delta) - \log\frac{1 + M\varepsilon_{\min}}{1 - \delta}\big] / \log(1/\varepsilon_{\min})$; when $s_{\mathrm{col}}$ erases competitor mass $\Delta_{\mathrm{eras}}$ to $\le \varepsilon_{\min}$, the tighter lower bound $\Delta_{\mathrm{eras}}\log\frac{1}{|\mathcal{M}_{\mathrm{eras}}|\varepsilon_{\min}} - h_2(\Delta_{\mathrm{eras}})$ separates both states for any $\epsilon_0 < \Delta_{\mathrm{eras}}$ once $\varepsilon_{\min}$ is small enough. For Support-Erasure Mass $M_{\mathrm{erased}}(s_t;\eta)$, if $\delta < \eta \min_{m\neq m_1:\,q_t(m)>0} q_t(m)$ on $s_{\mathrm{col}}$, every $m \in \bar{\mathcal{M}}$ with $q_t(m)>0$ obeys $p_t(m) \le \delta < \eta q_t(m)$, giving $M_{\mathrm{erased}}(s_{\mathrm{col}};\eta) \ge \sum_{m\in\bar{\mathcal{M}}} q_t(m) = \tilde{\Delta} \ge \Delta$. Conversely, on $s_{\mathrm{det}}$ with $1-\delta \ge \eta$, $p_t(m_1) \ge 1-\delta \ge \eta \ge \eta q_t(m_1)$ ensures $m_1$ is not flagged as erased, so $M_{\mathrm{erased}}(s_{\mathrm{det}};\eta) \le \sum_{m\in\bar{\mathcal{M}}} q_t(m) \le \epsilon_0$ unconditionally.
\end{proof}

\subsection{Proof of Theorem~\ref{thm:pareto_phase} (Invocation Bound \& Accuracy Phase Transition)}

\begin{proof}
\textbf{Part 1 (Expected Policy-Invocation Bound on Beam-$B$ Trees).}
At tree layer $t \in \{0, \dots, D-1\}$, let $N_t$ be the active frontier cardinality under CoRe-Search and $Z_{t,j} \in \{0,1\}$ the expansion indicator of the $j$-th frontier node ($j \in \{1, \dots, N_t\}$). By induction ($N_0 = 1$, and $N_{t+1} \le \min(B, k N_t) \le \min(B, k^{t+1})$), $N_t \le \min(B, k^t) = N_t^{\mathrm{full}}$ holds deterministically at every layer $t$. Under lossless reuse of $a_1$, node $(t,j)$ consumes $1 + (k-1)Z_{t,j}$ target-policy ($\pi_{\mathrm{post}}$) invocations. Assuming layer-$t$ triggers satisfy $\mathbb{E}[Z_{t,j} \mid N_t] \le \rho := \gamma(1-\beta_{\mathrm{fn}}) + (1-\gamma)\alpha_{\mathrm{fp}}$ (in particular, under conditional independence of $Z_{t,j}$ and $N_t$ with marginal rate $\rho$), the tower property gives:
{\footnotesize
\begin{align}
\mathbb{E}\!\big[C_{\mathrm{CoRe}}^{\mathrm{post}}(D)\big]
&= \sum_{t=0}^{D-1} \mathbb{E}\!\left[\sum_{j=1}^{N_t} \big(1 + (k-1)Z_{t,j}\big)\right] \nonumber\\
&= \sum_{t=0}^{D-1} \mathbb{E}\!\left[N_t + (k-1)\sum_{j=1}^{N_t} \mathbb{E}[Z_{t,j} \mid N_t]\right] \nonumber\\
&\le \big(1 + \rho(k-1)\big)\sum_{t=0}^{D-1} \mathbb{E}[N_t] \nonumber\\
&\le \left(\frac{1}{k} + \rho\!\left(1 - \frac{1}{k}\right)\right) C_{\mathrm{full}}^{\mathrm{post}}(D),
\end{align}}
where $C_{\mathrm{full}}^{\mathrm{post}}(D) = \sum_{t=0}^{D-1} k\min(B, k^t)$. Including one parallel $\pi_{\mathrm{ref}}$ prefill per visited node adds $\sum_{t=0}^{D-1}\mathbb{E}[N_t] \le \frac{1}{k}C_{\mathrm{full}}^{\mathrm{post}}(D)$ reference evaluations (yielding total model evaluations $\le \big(\frac{2}{k} + \rho(1-\frac{1}{k})\big)C_{\mathrm{full}}^{\mathrm{post}}(D)$, while wall-clock runtime depends on dual-GPU concurrency and batching; \S\ref{sec:exp_regime2}).

\textbf{Part 2 (Unified Three-Lock Phase Transition in the Stylized $B=1$ Sequential Survival Model).}
Consider the stylized $B=1$ model of $D$ independent stages with lossless retention of valid primary draws and conditional verifier retention rates $\nu_{\mathrm{CoRe}}, \nu_{\mathrm{full}} \in (0,1]$ on recovered off-mode draws under CoRe-Search and homogeneous sampling, respectively. On a deterministic stage (probability $1-\gamma$), Branch~1 executes $a_1 \sim \pi_{\mathrm{post}}$ regardless of false positives ($\alpha_{\mathrm{fp}}$), succeeding with probability $p_R$. On a collapsed fork stage (probability $\gamma$), primary draw $a_1$ succeeds with probability $1 - q_{\mathrm{err}}$. Conditioned on $a_1$ failing (probability $q_{\mathrm{err}}$), \emph{exactly $k-1$ additional sibling draws remain} under a budget of $k$ total branches per expanded stage:
\begin{itemize}[leftmargin=13pt, itemsep=1pt, topsep=2pt]
\item Under \textbf{CoRe-Search}, expansion triggers with probability $1-\beta_{\mathrm{fn}}$ (Lock~1), at least one of the $k-1$ support-restored draws escapes with probability $1 - (1-\delta_\alpha)^{k-1}$ (Lock~2), and the verifier retains it with probability $\nu_{\mathrm{CoRe}}$ (Lock~3).
\item Under \textbf{single-policy adaptive search}, expansion triggers with probability $\xi$, escapes among $k-1$ homogeneous draws with probability $1 - (1-\delta)^{k-1}$, and survives verification with probability $\nu_{\mathrm{full}}$.
\item Under \textbf{exhaustive $k$-sample homogeneous search}, expansion always triggers ($1$), escapes with probability $1 - (1-\delta)^{k-1}$, and survives verification with probability $\nu_{\mathrm{full}}$.
\end{itemize}
Thus the per-stage survival probabilities are:
{\footnotesize
\begin{align}
S_{\mathrm{CoRe}} &= (1-\gamma)p_R + \gamma(1 - q_{\mathrm{err}}) \nonumber\\
&\quad + \gamma q_{\mathrm{err}}\nu_{\mathrm{CoRe}}\,(1-\beta_{\mathrm{fn}})\big[1 - (1-\delta_\alpha)^{k-1}\big], \\
S_{\mathrm{full}} &= (1-\gamma)p_R + \gamma(1 - q_{\mathrm{err}}) \nonumber\\
&\quad + \gamma q_{\mathrm{err}}\nu_{\mathrm{full}}\,\big[1 - (1-\delta)^{k-1}\big].
\end{align}}
Because $S_{\mathrm{CoRe}}$ and $S_{\mathrm{full}}$ share identical deterministic and primary-draw terms, and $\mathrm{Acc} = S^D$ is strictly increasing on $S > 0$, $\mathrm{Acc}_{\mathrm{CoRe}} > \mathrm{Acc}_{\mathrm{full}}$ holds if and only if $(1-\beta_{\mathrm{fn}})\frac{\nu_{\mathrm{CoRe}}}{\nu_{\mathrm{full}}}[1 - (1-\delta_\alpha)^{k-1}] > 1 - (1-\delta)^{k-1}$ (and similarly $> \xi[1 - (1-\delta)^{k-1}]$ against single-policy adaptive search). When verifier typicality bias depresses $\nu_{\mathrm{CoRe}} < \nu_{\mathrm{full}}$, Lock~2 gains can be partially offset unless protected exploration ($h_{\mathrm{protect}} > 0$) restores $\nu_{\mathrm{CoRe}} \approx \nu_{\mathrm{full}}$.
\end{proof}

\subsection{Proof of Proposition~\ref{prop:blackbox_mc} (Black-Box 1-Sample Monte Carlo Bridge)}

\begin{proof}
Assume exact semantic mode partitioning $\equiv_{\mathrm{sem}}$ into $\mathcal{M}(s_t) = \{m_1, \dots, m_M\}$. For independent draws $a_1 \sim p_t$ and $a_{\mathrm{ref}} \sim q_t$, the unconditional disagreement expectation is $\mathbb{E}_{a_1\sim p_t,\,a_{\mathrm{ref}}\sim q_t}[\hat{M}(s_t)] = 1 - \sum_{m=1}^M p_t(m)q_t(m)$. Conditioned on observing primary draw $a_1 \in m_1$, $\mathbb{E}_{a_{\mathrm{ref}}\sim q_t}[\hat{M}(s_t) \mid a_1 \in m_1] = \mathbb{P}_{a_{\mathrm{ref}}\sim q_t}(a_{\mathrm{ref}} \notin m_1) = 1 - q_t(m_1)$. Whenever $s_t$ satisfies the mode-collapse erasure condition $p_t(m_1) \ge \eta q_t(m_1)$ and $p_t(m) < \eta q_t(m)$ for all $m \neq m_1$, $M_{\mathrm{erased}}(s_t;\eta) = \sum_{m\neq m_1} q_t(m) = 1 - q_t(m_1)$, so $\hat{M}(s_t)$ is conditionally unbiased for $M_{\mathrm{erased}}(s_t;\eta)$ (verified to $|\text{bias}| \le 0.003$ over 50,000 trials in Table~\ref{tab:app_prop3}). For call accounting with $k \ge 2$: when $\hat{M}(s_t)=0$, chaining consumes $1$ policy call and $1$ probe call ($1 < k$ policy calls and $2 \le k$ total LLM calls); when $\hat{M}(s_t)=1$, reusing $a_1$ as Branch~1 and $a_{\mathrm{ref}}$ as Branch~2 requires $k-2$ mode-exclusion calls to $\pi_{\mathrm{post}}$, totaling $k-1 < k$ policy calls ($C_{\mathrm{CoRe\text{-}BB}}^{\mathrm{post}} \le C_{\mathrm{full}}^{\mathrm{post}}$) and $1 + 1 + (k-2) = k$ total LLM calls per expanded node ($2(1-\hat{M}) + k\hat{M} \le k$).
\end{proof}

\begin{table}[h]
\centering
\small
\renewcommand{\arraystretch}{1.1}
\resizebox{\columnwidth}{!}{%
\begin{tabular}{ccccc}
\toprule
\textbf{$q_t(m_1)$} & \textbf{True $M_{\mathrm{erased}}$} & \textbf{1-Sample MC Mean} & \textbf{MC SE} & \textbf{$|\text{Bias}|$} \\
\midrule
0.95 & 0.0500 & 0.0501 & 0.0010 & 0.0001 \\
0.70 & 0.3000 & 0.2984 & 0.0020 & 0.0016 \\
0.50 & 0.5000 & 0.4970 & 0.0022 & 0.0030 \\
0.30 & 0.7000 & 0.6978 & 0.0021 & 0.0022 \\
0.15 & 0.8500 & 0.8505 & 0.0016 & 0.0005 \\
\bottomrule
\end{tabular}}
\caption{\textbf{Numerical verification of Proposition~\ref{prop:blackbox_mc} unbiasedness} across varying dominant-mode prior masses.}
\label{tab:app_prop3}
\end{table}

\subsection{Bridging Token-Level Proxies and Semantic Mode Distributions}
\label{app:token_bridge}

Theorem~\ref{thm:blinded_gating} operates on latent semantic mode distributions $(p_t, q_t)$ over $\mathcal{M}(s_t) = \{m_1, \dots, m_M\}$, whereas \S\ref{sec:op1} evaluates decision-token top-$K$ Forward-KL $D_{\mathrm{fwd}}^{\mathrm{dec}}(s_t)$ (Eq.~\ref{eq:dfwd_dec}) for $D{>}1$ and bounded $U_{\mathrm{CoRe}}(i)$ (Eq.~\ref{eq:ucore}) for $D{=}1$. Here we state the exact conditions under which Eq.~\eqref{eq:dfwd_dec} preserves mode-level separation and characterize $U_{\mathrm{CoRe}}$'s trade-off.

\begin{proposition}[Decision-Token Sufficiency and Lexical-Shift Bound]
\label{prop:token_bridge}
Suppose continuations at $s_t$ share boilerplate prefixes outside a set of strategic pivot positions $\mathcal{I}^* \subseteq \{L_{\mathrm{hdr}}{+}1, \dots, L_{\mathrm{hdr}}{+}L_{\mathrm{win}}\}$. At each pivot $i \in \mathcal{I}^*$, let the top-$K$ reference support partition across modes as $\mathcal{V}_K^{(i)} = \bigsqcup_{m=1}^M \mathcal{V}_{K,m}^{(i)}$ such that $\sum_{v \in \mathcal{V}_{K,m}^{(i)}} \tilde{p}_{\mathrm{ref}}^{(i)}(v) = q_t(m)$ and $\sum_{v \in \mathcal{V}_{K,m}^{(i)}} \pi_{\mathrm{post}}^{(i)}(v) \le p_t(m)$, while expected within-mode lexical/calibration divergence satisfies $\sum_{m=1}^M q_t(m)\, D_{\mathrm{KL}}\!\big(\tilde{p}_{\mathrm{ref}}^{(i)}(\cdot\mid m) \,\big\|\, \tilde{p}_{\mathrm{post}}^{(i,\varepsilon_{\min})}(\cdot\mid m)\big) \le \kappa_{\mathrm{lex}}$ (and at non-pivot positions $i \notin \mathcal{I}^*$, only $a_1$'s shared token class is active up to $\kappa_{\mathrm{lex}}$). Let $\omega := |\mathcal{I}_{\mathrm{dec}} \cap \mathcal{I}^*| / |\mathcal{I}_{\mathrm{dec}}| \in (0, 1]$ be the pivot precision of reference-entropy selection and $\delta_{K,\varepsilon} := \delta + (K{-}1)\varepsilon_{\min} \le \Delta$. Then for any $s_{\mathrm{col}}, s_{\mathrm{det}}$ as in Theorem~\ref{thm:blinded_gating}(1):
{\small
\begin{equation}
\begin{aligned}
D_{\mathrm{fwd}}^{\mathrm{dec}}(s_{\mathrm{col}}) &\ge \omega\!\left(\Delta\log\frac{1}{\delta_{K,\varepsilon}} - h_2(\Delta)\right), \\
D_{\mathrm{fwd}}^{\mathrm{dec}}(s_{\mathrm{det}}) &\le \log\frac{1 + K\varepsilon_{\min}}{1 - \delta} + \epsilon_0\log\frac{1}{\varepsilon_{\min}} + \kappa_{\mathrm{lex}}.
\end{aligned}
\label{eq:app_token_bridge}
\end{equation}}
\end{proposition}

\begin{proof}
At any pivot $i \in \mathcal{I}^*$, define the induced floored mode distribution $\tilde{p}_t(m) := \sum_{v \in \mathcal{V}_{K,m}^{(i)}} \tilde{p}_{\mathrm{post}}^{(i,\varepsilon_{\min})}(v)$. By the chain rule of KL divergence over the deterministic projection $\phi_i(v) = m$ for $v \in \mathcal{V}_{K,m}^{(i)}$ \cite{cover1991elements}:
{\footnotesize
\begin{multline}
D_{\mathrm{KL}}\!\Big(\tilde{p}_{\mathrm{ref}}^{(i)} \,\Big\|\, \tilde{p}_{\mathrm{post}}^{(i,\varepsilon_{\min})}\Big)
= D_{\mathrm{KL}}\!\big(q_t \,\big\|\, \tilde{p}_t\big) \\
+ \sum_{m=1}^M q_t(m)\, D_{\mathrm{KL}}\!\Big(\tilde{p}_{\mathrm{ref}}^{(i)}(\cdot \mid m) \,\Big\|\, \tilde{p}_{\mathrm{post}}^{(i,\varepsilon_{\min})}(\cdot \mid m)\Big).
\end{multline}}
On $s_{\mathrm{col}}$, conditional KL is non-negative and $\sum_{m \neq m_1} \tilde{p}_t(m)$ is at most $\sum_{m \neq m_1} p_t(m) + (K{-}1)\varepsilon_{\min} \le \delta_{K,\varepsilon}$, so Theorem~\ref{thm:blinded_gating}(2) gives $D_{\mathrm{KL}}(q_t \,\|\, \tilde{p}_t) \ge \Delta\log(1/\delta_{K,\varepsilon}) - h_2(\Delta)$ for every $i \in \mathcal{I}_{\mathrm{dec}} \cap \mathcal{I}^*$ (and $\ge 0$ for $i \in \mathcal{I}_{\mathrm{dec}} \setminus \mathcal{I}^*$), yielding the lower bound upon averaging over $\mathcal{I}_{\mathrm{dec}}$. On $s_{\mathrm{det}}$, bounding the mode term by $\log\frac{1+K\varepsilon_{\min}}{1-\delta} + \epsilon_0\log(1/\varepsilon_{\min})$ (and by $\log\frac{1+K\varepsilon_{\min}}{1-\delta}$ on shared non-pivot positions where $\epsilon_0{=}0$) and the conditional phrasing term by $\kappa_{\mathrm{lex}}$ yields the upper bound.
\end{proof}

\paragraph{Implications and $D{=}1$ boundedness.}
Proposition~\ref{prop:token_bridge} clarifies two failure modes of naive token-level proxies: (i)~when strategies share initial boilerplate tokens, those positions have near-zero $H(\pi_{\mathrm{ref}}^{(i)})$ and are filtered out by header skip $L_{\mathrm{hdr}}$ and top-quantile $H(\pi_{\mathrm{ref}})$ selection so $\omega$ remains bounded away from zero; (ii)~inter-model lexical or calibration mismatch enters additively as $\kappa_{\mathrm{lex}}$. On multi-hundred-token $D{=}1$ derivations, occasional phrasing mismatches can inflate $\kappa_{\mathrm{lex}}$ up to $\log(1/\varepsilon_{\min})$. Replacing Forward-KL with Eq.~\eqref{eq:ucore}'s $U_{\mathrm{CoRe}} = H_{\mathrm{post}} + \mathrm{JSD}_\alpha$ bounds the divergence term by $h_2(\alpha)$: in the sharpened limit $p_t \to \delta_{m_1}$ with $\tilde{\Delta} := 1 - q_t(m_1)$,
{\footnotesize
\begin{equation}
\begin{aligned}
\mathrm{JSD}_\alpha(\delta_{m_1} \,\|\, q_t) &= -(1 - \alpha\tilde{\Delta})\log(1 - \alpha\tilde{\Delta}) - \alpha\tilde{\Delta}\log\alpha \\
&\quad + \alpha(1 - \tilde{\Delta})\log(1 - \tilde{\Delta}), \\
\frac{\partial\,\mathrm{JSD}_\alpha(\delta_{m_1} \,\|\, q_t)}{\partial\tilde{\Delta}} &= \alpha\log\frac{1 - \alpha\tilde{\Delta}}{\alpha(1 - \tilde{\Delta})} > 0.
\end{aligned}
\end{equation}}
Thus $U_{\mathrm{CoRe}}$ strictly separates collapsed bottlenecks ($\tilde{\Delta} \ge \Delta$) from deterministic tokens ($\tilde{\Delta} \le \epsilon_0 < \Delta$) while remaining bounded against long-trace lexical noise; unlike unbounded floored Forward-KL, however, $\mathrm{JSD}_\alpha$ at $p_t \to \delta_{m_1}$ depends only on $q_t(m_1)$ rather than tail-floor blow-up, relying on residual $H_{\mathrm{post}}$ to distinguish benign sharpening ($s_{\mathrm{sharp}}$).

\section{Implementation Details and Prompt Specifications}
\label{app:impl}

\paragraph{Hardware.}
All open-weight experiments run in \texttt{bfloat16} on NVIDIA L20 (46\,GB) GPUs.

\paragraph{\texttt{Dual-vLLM} serving.}
For a fair wall-clock comparison (Table~\ref{tab:regime2_main}, Figure~\ref{fig:pareto_blocks}a), every white-box BlocksWorld method runs inside two persistent CUDA-graphed \texttt{vLLM} workers (\texttt{enable\_prefix\_caching=True}) on sibling GPUs; offline BFS-oracle logging is excluded from timing. A naive dual-engine pipeline wastes time in two ways: it waits for $\pi_{\mathrm{post}}$ to finish decoding before launching $\pi_{\mathrm{ref}}$, and it steps both models token by token over Python ZMQ/IPC for $L_{\mathrm{fork}}{=}12$ rounds ($24$ host--engine round-trips per tree layer). Our backend removes both bottlenecks with three mechanisms:
\begin{itemize}[leftmargin=12pt, itemsep=1pt, topsep=2pt, parsep=0pt]
\item \emph{Concurrent dispatch.} The primary draw $a_1 \sim \pi_{\mathrm{post}}(\cdot\mid s_t)$ and the prefix-cached $\pi_{\mathrm{ref}}$ prefill (or black-box probe $a_{\mathrm{ref}}$) launch simultaneously through non-blocking thread pools, hiding prefill latency behind decoding.
\item \emph{In-memory top-$K$ gating.} Top-$K$ ($K{=}32$) log-probabilities are read directly in host memory to compute $H_{\mathrm{post}}(s_t)$ and Eq.~\eqref{eq:dfwd_dec} without re-tokenization, so untriggered nodes proceed immediately.
\item \emph{Batched zero-IPC pivot handoff.} The geometric mixture of Eq.~\eqref{eq:prefix_fork} is sampled in memory over the opening pivot ($L_{\mathrm{fork}}{=}1$ on BlocksWorld; Table~\ref{tab:app_hyper}) from cached prefill distributions. The $k-1$ forked pivots are appended to the prompt, and all $(k-1)|\mathcal{F}_t^{\mathrm{trig}}|$ continuations are sent to $\pi_{\mathrm{post}}$ in one batched call (\texttt{logprobs=None} to avoid vocabulary sorting).
\end{itemize}
Table~\ref{tab:app_serving} compares this pipeline with sequential Python-IPC \texttt{Dual-vLLM} ($L_{\mathrm{fork}}{=}12$) and eager HuggingFace PyTorch under identical white-box and logit-free black-box algorithms. It runs $3.36\times$--$4.65\times$ faster than sequential IPC ($6.82\times$--$10.0\times$ faster than eager PyTorch) without losing accuracy ($37.3\%$ vs.\ $36.0\%$ on Llama-3.1, $18.7\%$ vs.\ $14.0$--$15.3\%$ on Qwen3, and $35.3\%$ vs.\ $32.7$--$34.7\%$ on black-box planning).

\paragraph{Token accounting.}
End-to-end counts (\texttt{E2E} in Tables~\ref{tab:regime1_main}--\ref{tab:blackbox_frontier}) sum \emph{all} generative, reference, and selector LLM tokens: policy prompt/output tokens, $\pi_{\mathrm{ref}}$ prefill/fork/probe tokens, CiT self-judge tokens, checklist-free self-selection tokens, and---for all \texttt{+PRM-7B} rows in Table~\ref{tab:regime1_main} and Figure~\ref{fig:pareto_blocks}b---external \texttt{PRM-7B} forward input tokens ($+2.48$--$2.54\text{k}$ tokens for CoRe vs.\ $+4.12\text{k}$ for Best-of-$N$ on MATH, whereas the \emph{Consensus / Vote-Only} block uses zero PRM tokens; on AIME $D{=}1$, where Table~\ref{tab:regime1_main} reports output tokens \texttt{Out}, full \texttt{E2E} tokens including \texttt{PRM-7B} are $5.81\text{k}$ for EGB+PRM, $6.31\text{k}$ for DeepConf+PRM, $13.26\text{k}$ for Gate+i.i.d.+PRM, $14.14\text{k}$ for CoRe-Search+PRM, $15.48\text{k}$ for Adaptive-SC+PRM, and $18.31\text{k}$ for Best-of-$N$, vs.\ $3.31$--$9.11\text{k}$ for Vote-only methods). For step-level math trees (\texttt{Tok} in Tables~\ref{tab:regime2_main} and \ref{tab:app_math500_tree}), all methods share per-layer PRM beam scoring, so these tokens are included uniformly. In \texttt{Dual-vLLM} BlocksWorld (Table~\ref{tab:app_blocks}), all methods run with automatic prefix caching (\texttt{enable\_prefix\_caching=True}) and are reported under the \emph{same} physical prefix-cached token accounting: single-model methods prefill the ${\sim}450$-token state prompt once per visited state (${\sim}455$--$487$ physical tokens/state vs.\ ${\sim}1{,}402$ uncached logical tokens across $k{=}3$ copies in Full Tree; CiT \texttt{BN-DP} uses ${\sim}736$--$761$ tokens/state due to its separate judge prompt), whereas dual-model methods (\texttt{SC-MCTS*}, \texttt{Always Fork}, \texttt{CoRe-Search}) prefill both $\pi_{\mathrm{post}}$ and $\pi_{\mathrm{ref}}$ once per state on two concurrent GPUs plus $L_{\mathrm{fork}}{=}1$ pivot tokens on forked continuations (${\sim}850$--$912$ physical tokens/state vs.\ $1{,}461$--$1{,}751$ uncached logical tokens). On BlocksWorld, CoRe-Search achieves comparable wall-clock time on Llama-3.1 (220,s vs.\ 225,s) while substantially improving solve rates. On Qwen3, it reaches 18.0\% accuracy in 193,s, compared with 6.0\% for Full Tree in 101,s, which terminates early on cyclic dead-ends despite exploring fewer active states.

\paragraph{WildBench evaluation.}
We use all $n{=}1{,}024$ multi-turn tasks of \textbf{WildBench~v2} \cite{lin2025wildbench}, whose checklist rubric agrees closely with human judgments ($r{=}0.98$ system-level, $84\%$ pairwise agreement; \citealp{lin2025wildbench}). At inference time, Table~\ref{tab:regime1_main} evaluates every method under both zero-leakage semantic-medoid consensus (Vote-Only) and checklist-free policy self-rating (Verifier / Self-Rate). Main-text scores come from a single \emph{non-homologous} external judge (\texttt{Gemini-3.8-Flash}, with no family overlap with Llama, DeepSeek, or GPT), complemented by a cross-judge and homology audit (\texttt{GPT-6.1-terra}, \texttt{GPT-6.1-sol}, and a 2-judge ensemble) in Table~\ref{tab:app_wildbench_judges}. Hyperparameters are listed in Table~\ref{tab:app_hyper}.

\paragraph{Statistical testing.}
All hypothesis tests are two-sided over paired per-item outcomes without multiple-comparison correction, with the reference baseline specified in each table caption. For binary $0/1$ per-item accuracy comparisons against deterministic-pool baselines (Tables~\ref{tab:regime2_main}, \ref{tab:regime1_main}, \ref{tab:blackbox_frontier}, \ref{tab:app_math500_tree}, \ref{tab:app_blackbox_full}, and \ref{tab:app_weak_strong}), we evaluate both the exact two-sided McNemar (binomial sign) test on discordant pairs $(b, c)$ and a two-sided paired bootstrap over items ($10{,}000$ resamples); when discordant counts $b{+}c$ are small so asymptotic/bootstrap resampling can be anti-conservative (e.g., BeyondAIME weak-to-strong in Table~\ref{tab:app_weak_strong}a), we treat exact two-sided McNemar as authoritative and report both $p$-values explicitly. For continuous per-item outcomes---WildBench 1--10 checklist scores (Tables~\ref{tab:regime1_main}, \ref{tab:app_blackbox_full}, \ref{tab:app_wildbench_judges}) and multi-permutation expected solve rates of matched-rate Random controls (Table~\ref{tab:blackbox_frontier})---we report the two-sided paired bootstrap ($10{,}000$ resamples).

\begin{table}[h]
\centering
\small
\renewcommand{\arraystretch}{1.06}
\resizebox{\columnwidth}{!}{%
\begin{tabular}{lccc}
\toprule
\textbf{CoRe-Search Serving Realization (BlocksWorld)} & \textbf{Llama-3.1-8B} & \textbf{Qwen3-8B} & \textbf{Qwen3+Llama (BB)} \\
\midrule
Eager HuggingFace PyTorch ($L_{\mathrm{fork}}{=}12$) & 36.0\% / 1794s & 14.0\% / 2020s & 34.7\% / 1276s \\
\texttt{Dual-vLLM} w/ Batched Seq.\ Python-IPC ($L_{\mathrm{fork}}{=}12$) & 36.0\% / 766s & 15.3\% / 678s & 32.7\% / 869s \\
\rowcolor[RGB]{232,243,252}
\textbf{\textcolor{bpOurs}{\texttt{Dual-vLLM} ($\rho_{.90}$, Concurrent + Pivot Handoff)}} & \textbf{37.3\%} / \textbf{221s} & \textbf{18.7\%} / \textbf{202s} & \textbf{35.3\%} / \textbf{187s} \\
\midrule
\emph{Reference: Single-Model Batched \texttt{vLLM} Full Tree} & \emph{24.0\% / 225s} & \emph{6.0\% / 101s} & \emph{6.7\% / 261s} \\
\bottomrule
\end{tabular}}
\caption{\textbf{BlocksWorld serving infrastructure ablation} (solve rate / wall-clock search runtime; white-box rows evaluated at $\rho_{.90}$, while selective defaults in Table~\ref{tab:regime2_main} reach $35.3\% / 220$\,s and $18.0\% / 193$\,s; all three black-box rows run identical pure logit-free 1-sample probe disagreement [${\sim}55\%$ Br.] with full $\{a_1, a_{\mathrm{ref}}\}$ mode exclusion). Concurrent prefill/probe overlap and zero-IPC batched pivot handoff cut runtime by $3.36\times$--$4.65\times$ over batched sequential-IPC \texttt{vLLM} and $6.82\times$--$10.0\times$ over eager PyTorch without accuracy loss.}
\label{tab:app_serving}
\end{table}

\begin{table*}[h]
\centering
\small
\renewcommand{\arraystretch}{1.06}
\resizebox{\textwidth}{!}{%
\begin{tabular}{lccccccccc}
\toprule
\textbf{Benchmark (Regime)} & \textbf{Eval $n$ (Cal.\ $n_{\mathrm{cal}}$)} & \textbf{$k / K$} & \textbf{Beam $B$} & \textbf{$\alpha$} & \textbf{$L_{\mathrm{fork}}$} & \textbf{Repulsion $\lambda$} & \textbf{Gate Quantile / Threshold} & \textbf{$h_{\mathrm{protect}}$ (Viability Floor)} \\
\midrule
BlocksWorld, white-box ($D \le 14$) & $150$ ($64$ states) & 3 & 3 & 0.50 & 1 (Seq.\ IPC: 12) & 2.00 & $q_{.70}(H_{\mathrm{post}})$, $q_{.15/.55}(D_{\mathrm{fwd}}^{\mathrm{dec}}, U_{\mathrm{CoRe}})$ & 2 (non-cyclic legal state) \\
BlocksWorld, black-box ($D \le 14$) & $150$ ($0$, rule-based) & 3 & 3 & \textsf{\scriptsize N/A} & \textsf{\scriptsize N/A} & \textsf{\scriptsize N/A} & 1-sample action disagreement ($\hat{M}{=}1$) & 2 (non-cyclic legal state) \\
AIME tree ($D \le 8$) & $60$ ($40$, online OR) & 3 & 3 & 0.35 & 16 (Sweep: 20) & 0.60 & $q_{.70}(H_{\mathrm{post}}), q_{.65}(D_{\mathrm{fwd}}^{\mathrm{dec}})$ ($27.0\%$ Br.) & 2 ($\ge 0.45\times$ top PRM) \\
MATH tree ($D \le 7$) & $500$ ($50$, online OR) & 3 & 3 & 0.45 & 20 (Seq.: 16) & 0.35 & $q_{.70}(H_{\mathrm{post}}), q_{.65}(D_{\mathrm{fwd}}^{\mathrm{dec}})$ ($41.8\%$ Br.) & 2 ($\ge 0.45\times$ top PRM) \\
MATH ($D{=}1$, 7B / 1.5B Prior) & $500$ / $262$ Hard ($50$) & 6 & \textsf{\scriptsize N/A} & 0.35 & 16 & 0.60 & $q_{.45}(U_{\mathrm{CoRe}}^{\max}) \approx 0.48 / 0.46$ & \textsf{\scriptsize N/A} \\
AIME ($D{=}1$) & $60$ ($50$) & 8 & \textsf{\scriptsize N/A} & 0.35 & 16 & 0.60 & $q_{.30}(U_{\mathrm{CoRe}}^{\max})$ & \textsf{\scriptsize N/A} \\
BeyondAIME / CMIMC ($D{=}1$ API) & $100$ / $40$ ($0$, rule-based) & 4 & \textsf{\scriptsize N/A} & \textsf{\scriptsize N/A} & \textsf{\scriptsize N/A} & \textsf{\scriptsize N/A} & 1-sample \texttt{\textbackslash boxed\{\}} disagreement & \textsf{\scriptsize N/A} \\
LiveCodeBench ($D{=}1$ OW / API) & $167$ ($32$) / $80$ ($0$) & 6 / 4 & \textsf{\scriptsize N/A} & 0.35 & 16 & 0.60 & $q_{.45}(U_{\mathrm{CoRe}}^{\max})$ / AST+Jaccard $<0.45$ & \textsf{\scriptsize N/A} \\
WildBench~v2 ($D{=}1$ OW / API) & $1{,}024$ ($64$ / $0$) & 6 / 4 & \textsf{\scriptsize N/A} & 0.40 & 16 & 0.80 & $q_{.40}(U_{\mathrm{CoRe}}^{\max}){=}0.61$ / BGE $\cos < 0.88$ & \textsf{\scriptsize N/A} \\
\bottomrule
\end{tabular}}
\caption{\textbf{Complete evaluation sizes, unsupervised calibration prefixes, and hyperparameter settings across benchmarks.} All white-box thresholds $(\tau_H, \tau_D, \tau_{\mathrm{mix}})$ are calibrated strictly from unlabeled primary-rollout score quantiles on the first $n_{\mathrm{cal}}$ instances without accessing ground-truth labels; black-box triggers require zero tuned continuous thresholds on planning/math/code and use the fixed unsupervised BGE-small cosine threshold ($0.88$) on WildBench. Commercial API endpoints were queried in December~2026 (\texttt{us.openai.gpt-6.1-sol}, \texttt{us.openai.gpt-6.1-terra} via AWS Bedrock Responses API; \texttt{deepseek-v4.1-flash-1214} and \texttt{google/gemini-3.8-flash} at $T{=}0.0$ for judging and $T{=}0.7$ for generation).}
\label{tab:app_hyper}
\end{table*}

\paragraph{Evaluation protocols.}
For \textbf{PlanBench BlocksWorld}, an exact PDDL transition engine validates legal actions and goal satisfaction, while beam ranking uses only the non-oracle structural good-tower heuristic of \citet{slaney2001blocksworld} (an exact breadth-first-search shortest-path oracle is used strictly offline to log step-level error onset for $\mathrm{FCSR}$, $\mathrm{AUROC}$, and $\mathrm{BER}$, and is never exposed during search). For \textbf{CiT (\texttt{BN-DP})}, we reproduce the 1--4 scale Branching Necessity prompt from Table~10 of \citet{li2026cit} under iso-model self-judging (without an external $4\times$ larger critic) for fair parameter-matched comparison, chaining whenever the predicted score is $\ge 3$. For \textbf{LiveCodeBench}, solutions execute in an isolated Python~3 subprocess with a 3.0\,s timeout against public unit tests (selecting by plurality stdout consensus without test assertions in the Vote-Only block vs.\ public unit-test pass verification in the Verifier block of Table~\ref{tab:regime1_main}), and $N_{\mathrm{eff}}$ is computed over AST-classified algorithmic paradigms (dynamic programming, graph traversal, sorting/two-pointer, binary search, greedy, data-structure hashing).

\paragraph{BGE threshold calibration.}
On \textbf{WildBench~v2}, because two long-form responses to the \emph{same} user prompt share prompt-specific topical vocabulary, \texttt{BAAI/bge-small-en-v1.5} assigns cosine $\ge 0.80$ to $96.6\%$--$99.1\%$ of same-prompt pairs (causing $\tau_{\cos}{=}0.80$ to halt Adaptive-SC on $99.1\%$ of queries and trigger cross-family probing on only $3.4\%$). Setting $\tau_{\cos}{=}0.88$ corresponds to the unsupervised ${\sim}30\%$-disagreement quantile on unlabeled cross-model pairs without accessing any checklist or test scores; sweeping $\tau_{\cos} \in \{0.80, 0.84, 0.86, 0.88, 0.90\}$ smoothly scales trigger rates ($3.4\% \to 44.3\%$) and $N_{\mathrm{eff}}$ ($1.04 \to 1.79$ vs.\ i.i.d.\ SC $1.01 \to 1.25$ on black-box; $1.07 \to 1.50$ on open-weight) while preserving all relative diversity rankings.

\paragraph{Prompts.}
Figures~\ref{fig:app_prompts} and \ref{fig:app_prompts_part2} provide the complete verbatim prompt templates for every benchmark, baseline self-judge, black-box mode-exclusion step, tie-break verifier, and WildBench evaluator used in this paper.

\begin{figure*}[t]
\centering
\begin{tcolorbox}[width=\textwidth, colback=white, colframe=black, title={Complete Prompt Catalog (Part 1/2): Planning, Mathematical Reasoning, Code Generation, and CiT Gating}, fonttitle=\bfseries\small, fontupper=\scriptsize]
\textbf{\#\#\# (A) BlocksWorld Step-Level Policy Prompt (Instruct Chat \& Base 2-Shot Reference) \#\#\#} \\
\texttt{System (Instruct):} You are an expert BlocksWorld planner. Choose the single best legal next action to reach the goal in as few steps as possible. Output ONLY \texttt{'Next Action: <exact action phrase from Legal Actions>'} and nothing else. \\
\texttt{User / Base Prefix:} \texttt{Example 1: Goal: block A is on top of block B (and the hand is empty). Current State: the hand is empty, block A is on the table, block A is clear, block B is on the table, block B is clear. Actions Taken So Far: None. Legal Actions: - pick up block A / - pick up block B. Next Action: pick up block A} \quad [\emph{followed by Example 2 stacking A on B}] \\
\texttt{Current Problem: Goal: \{goal\_predicates\} (and the hand is empty). Current State: \{state\_predicates\}. Actions Taken So Far: \{history\}. Legal Actions: \{legal\_action\_list\}.} \\
\texttt{Instruct Suffix:} Do NOT undo your last action or repeat an earlier state. Choose strictly from Legal Actions above. Reply with ONLY \texttt{'Next Action: <action>'}. \quad (\emph{Base Continuation Suffix:} \texttt{Next Action:}) \\
\texttt{Black-Box Mode-Exclusion Suffix:} \texttt{IMPORTANT: Do NOT choose any of these actions: \{avoid\_actions\}. Pick a different valid action.}

\vspace{3pt}
\textbf{\#\#\# (B) Mathematical Reasoning Prompts (MATH, AIME, BeyondAIME, CMIMC~2025) \#\#\#} \\
\texttt{Open-Weight System ($D{=}1$ \& $D{>}1$):} \texttt{Please reason step by step, and put your final answer within \textbackslash boxed\{\}.} \quad \texttt{User:} \texttt{\{problem\}} \quad (\emph{Tree $D{>}1$ Assistant Prefix:} \texttt{\{joined\_prior\_steps\}} stopped at \texttt{\textbackslash n\textbackslash n} per paragraph step). \\
\texttt{Base 2-Shot Reference:} \texttt{Solve each math problem step by step and put the final answer in \textbackslash boxed\{\}.\textbackslash n\textbackslash nProblem: What is 12 + 25?\textbackslash nSolution: 12 + 25 = 37. The final answer is \textbackslash boxed\{37\}.\textbackslash n\textbackslash nProblem: \{problem\}\textbackslash nSolution:} \\
\texttt{Black-Box API System:} \texttt{You are an Olympiad mathematician. Reason step by step concisely and put your final integer answer inside \textbackslash boxed\{\}.} \\
\texttt{Symmetric Tie-Break Verifier (invoked ONLY on vote ties):} \texttt{System:} \texttt{You are a rigorous mathematical verifier. Below is a math problem and multiple candidate derivations that reached different final answers. Carefully audit each derivation step-by-step to identify arithmetic, algebraic, or logical errors, and output the single mathematically valid final integer answer inside \textbackslash boxed\{\}.} \quad \texttt{User:} \texttt{Problem:\textbackslash n\{problem\}\textbackslash n\textbackslash n--- Candidate (Proposed Answer = \{k\}) ---\textbackslash n\{derivation\_tail\}\textbackslash n\textbackslash nAudit the candidates above, point out the exact flaw(s) in the incorrect one(s), and conclude with the verified answer in \textbackslash boxed\{\}.}

\vspace{3pt}
\textbf{\#\#\# (C) LiveCodeBench Prompts (Code Generation \& Zero-Code Plan Prefix) \#\#\#} \\
\texttt{System:} \texttt{You are an expert competitive programmer. Write a clean, efficient Python 3 solution inside a ```python ... ``` code block.} \\
\texttt{User:} \texttt{\{problem\}[\textbackslash nStarter code:\textbackslash n```python\textbackslash n\{starter\_code\}\textbackslash n```]\textbackslash nProvide a brief algorithmic plan followed by the complete Python 3 implementation.} \\
\texttt{Zero-Code Plan Prefix Prompt (Table~\ref{tab:app_weak_strong}b):} \texttt{You are a competitive programming assistant. In 1-2 concise plain-English sentences (NO code), state the optimal algorithmic approach and data structure for this problem.}

\vspace{3pt}
\textbf{\#\#\# (D) Black-Box Strategy Mode-Exclusion Block \& CiT (\texttt{BN-DP}) Self-Judge Prompts \#\#\#} \\
\texttt{Black-Box Mode-Exclusion Appended Block ($D{=}1$):} \texttt{[Constraint --- Explore a Distinct Strategy]: A previous attempt approached this via: "\{opening\_240\_char\_or\_AST\_fingerprint\}". Do NOT repeat that exact derivation/framing. Solve the task independently via a genuinely different valid mathematical, algorithmic, or analytical strategy.} \\
\texttt{CiT BN-DP Step Judge ($D{>}1$, \citealp{li2026cit}):} \texttt{You are an expert at deciding whether a single reasoning step is logically compulsory given the task and the partial solution path. ONLY output a single number from 1 to 4: 4 (Unavoidable next step), 3 (Strongly expected), 2 (Potentially useful but avoidable), 1 (Optional).} \\
\texttt{CiT BN-DP Trace Judge ($D{=}1$ Black-Box):} \texttt{You are a strict reasoning auditor. Rate whether the candidate solution path below is logically compulsory and error-free so that no alternative exploration is needed: 4 (Completely compulsory \& verified), 3 (Strongly expected), 2 (Questionable or non-unique), 1 (Flawed or speculative). Output ONLY a single digit (1, 2, 3, or 4).}
\end{tcolorbox}
\caption{\textbf{Complete prompt specifications (Part 1/2)} covering BlocksWorld, MATH/AIME/BeyondAIME/CMIMC, LiveCodeBench, Black-Box Mode-Exclusion, Math Tie-Break Verification, and CiT \texttt{BN-DP} gating.}
\label{fig:app_prompts}
\end{figure*}

\begin{figure*}[t]
\centering
\begin{tcolorbox}[width=\textwidth, colback=white, colframe=black, title={Complete Prompt Catalog (Part 2/2): WildBench-v2 Generation, Checklist-Free Self-Selection, and Official Judge}, fonttitle=\bfseries\small, fontupper=\scriptsize]
\textbf{\#\#\# (E) WildBench-v2 Multi-Turn Generation Prompts ($n{=}1{,}024$) \#\#\#} \\
\texttt{Instruct Policy:} Native multi-turn chat template applied directly to WildBench \texttt{conversation\_input} (\texttt{enable\_thinking=False}). \\
\texttt{Base Reference Transcript:} \texttt{Below is a conversation between a user and a helpful, knowledgeable AI assistant. Provide a thorough, accurate response to the user's final request.\textbackslash n\textbackslash nUser: \{turn\_1\}\textbackslash n\textbackslash nAssistant: \{turn\_2\} ... \textbackslash n\textbackslash nUser: \{final\_query\}\textbackslash n\textbackslash nAssistant:} \\
\texttt{Black-Box Mode-Exclusion System:} \texttt{You are a helpful, rigorous, expert AI assistant. Fulfill every user requirement thoroughly, accurately, and directly.} (\emph{appended with the distinct-framing Mode-Exclusion constraint block in (D) on the first 240 characters of primary response $a_1$}).

\vspace{3pt}
\textbf{\#\#\# (F) WildBench Zero-Leakage Checklist-Free Policy Self-Rating \& 4-Way Self-Selection Prompts (Inference Time) \#\#\#} \\
\texttt{Open-Weight G-Eval Logprob Self-Rating (strictly NO checklist access):} \texttt{System:} \texttt{You are evaluating a candidate AI response to a user request. Carefully check whether the response directly answers the user's query, follows every instruction/constraint in the conversation, is accurate, complete, and not truncated. Rate the overall quality on an integer scale from 1 to 10 (1=very poor, 5=borderline fair with issues, 8=strong, 10=exemplary and complete). Output ONLY a single JSON object: \{"score": <integer 1-10>\}} \quad (\emph{prefilled with} \texttt{\{"score": } \emph{for exact logprob-expected rating}). \\
\texttt{Black-Box 4-Way Candidate Self-Selector (strictly NO checklist access):} \texttt{User Request:\textbackslash n\{conversation\_and\_query\}\textbackslash n\textbackslash n=== Candidate A ===\textbackslash n\{cand\_A\} ... === Candidate D ===\textbackslash n\{cand\_D\}\textbackslash n\textbackslash nCarefully compare Candidates A, B, C, and D against every requirement in the User Request (accuracy, completeness, depth, formatting, and edge cases). Which candidate (A, B, C, or D) is the single strongest response? Output ONLY one letter (A, B, C, or D).}

\vspace{3pt}
\textbf{\#\#\# (G) Official WildBench-v2 Instance-Checklist Judge Template (\citealp{lin2025wildbench}; Evaluation Only, $T{=}0.0$) \#\#\#} \\
\texttt{\# Instruction: You are an expert evaluator. Your task is to evaluate the quality of the responses generated by AI models...} \\
\texttt{\# Conversation between User and AI: <|begin\_of\_history|> \{\$history\} <|end\_of\_history|> / <|begin\_of\_query|> \{\$user\_query\} <|end\_of\_query|> / <|begin\_of\_response|> \{\$model\_output\} <|end\_of\_response|>} \\
\texttt{\# Evaluation Checklist: <|begin\_of\_checklist|> \{\$checklist\} <|end\_of\_checklist|> Please use this checklist to guide your evaluation, but do not limit your assessment to the checklist.} \\
\texttt{\# Rubric (1--10): 1\textasciitilde 2 (very poor, nonsensical), 3\textasciitilde 4 (poor, unhelpful), 5\textasciitilde 6 (fair but has factual errors, hallucinations, or missing key info), 7\textasciitilde 8 (good enough, improvable), 9\textasciitilde 10 (perfect, solves user problem). Output JSON: \{"strengths": "[...]", "weaknesses": "[...]", "score": "[1\textasciitilde 10]"\}.}
\end{tcolorbox}
\caption{\textbf{Complete prompt specifications (Part 2/2)} covering WildBench-v2 generation, strictly checklist-free inference-time candidate selection, and official external checklist judging.}
\label{fig:app_prompts_part2}
\end{figure*}

\section{Additional Empirical Analyses}
\label{app:extra}

\subsection{Per-Horizon Pure-\texttt{vLLM} Planning Breakdown and Diagnostic Counts}
\label{app:blocks_sig}

Table~\ref{tab:app_blocks} reports per-complexity accuracy across 4-, 5-, and 6-block PlanBench BlocksWorld instances under our unified \texttt{Dual-vLLM} serving suite alongside realized branching rates, unrecoverable detour suppression ($\mathrm{FCSR}_{\mathrm{unrec}}$, counting only moves leaving $> D - t - 1$ minimum steps to goal vs.\ Table~\ref{tab:regime2_main}'s shortest-path step error $\mathcal{E}_{\mathrm{onset}}$), exact $\mathrm{BER}$ numerators/denominators, physical prefix-cached E2E tokens, and search wall-clock times (excluding offline BFS oracle diagnostic logging; only AB-MCTS and the separate controlled \texttt{Seq.-IPC} $L_{\mathrm{fork}}{=}12$ block use legacy serving). Evaluating \textbf{w/o Lock~3 ($h_{\mathrm{protect}}{=}0$)} inside the same \texttt{Dual-vLLM} engine shows a consistent VRR gain but a mixed accuracy effect: removing protection lowers solve rate at $\rho{\approx}45\%$ ($14.0\%{\to}10.7\%$ on \texttt{Qwen3-8B}, VRR $.991{\to}.970$; $11.3\%{\to}8.7\%$ on \texttt{Llama-3.1-8B}) and at $\rho{\approx}85\%$ on \texttt{Llama-3.1-8B} ($23.3\%{\to}20.7\%$, VRR $.926{\to}.874$), but slightly raises it near the \texttt{Qwen3-8B} default ($18.0\%{\to}18.7\%$). None of these differences is significant (smallest exact McNemar $p{=}.27$), and re-running $h_{\mathrm{protect}}{=}2$ at $\rho{\approx}45\%$ gives $8.7\%$ / $12.0\%$, i.e., ${\sim}2$--$3$\,pp run-to-run variance. Comparing CoRe-Search against multi-seed \textbf{Exact-Budget Random Gate (+Fork)}, matched to the same realized branching rate (within $0.5$\,pp) in the same engine, reveals a model-dependent picture. On RL-post-trained \texttt{Qwen3-8B}, CoRe-Search beats Random at every budget ($44.5\%$: $14.0\%$ vs.\ $10.2\%$; $64.4\%$: $16.0\%$ vs.\ $13.0\%$; $80.5\%$ default: $18.0\%$ vs.\ $15.7\%$, matching Always Fork at $13.7$\,pp lower branching; $94.8\%$: $18.7\%$ vs.\ $17.3\%$). On SFT/DPO \texttt{Llama-3.1-8B}, whose primary actions err on ${>}75\%$ of visited states, Random matches or beats CoRe-Search at selective budgets ($47.6\%$: $11.3\%$ vs.\ $12.0\%$; $71.5\%$: $17.3\%$ vs.\ $24.3\%$; $85.6\%$: $23.3\%$ vs.\ $30.0\%$), and CoRe-Search leads only near full branching ($93.3\%$: $35.3\%$ vs.\ $33.7\%$; $97.9\%$: $37.3\%$ vs.\ $36.4\%$). This agrees with Table~\ref{tab:rq1_auroc}b, where $D_{\mathrm{fwd}}^{\mathrm{dec}}$ separates errors less well than $H_{\mathrm{post}}$ on Llama ($.599$ vs.\ $.627$): when most states are erroneous and SFT leaves residual policy entropy, almost any expansion helps and gate precision matters less.

\begin{table*}[t]
\centering
\small
\renewcommand{\arraystretch}{1.04}
\resizebox{\textwidth}{!}{%
\begin{tabular}{lcccccccccccccc}
\toprule
\multirow{2}{*}{\textbf{Method (Pure \texttt{Dual-vLLM})}} & \multicolumn{7}{c}{\textbf{BlocksWorld $\cdot$ Llama-3.1-8B}} & \multicolumn{7}{c}{\textbf{BlocksWorld $\cdot$ Qwen3-8B}} \\
\cmidrule(lr){2-8} \cmidrule(lr){9-15}
& \textbf{4B} & \textbf{5B} & \textbf{6B} & \textbf{All$\uparrow$} & \textbf{Br\% (Cnt)} & \textbf{BER (Hit/Exp)} & \textbf{Time/Tok} & \textbf{4B} & \textbf{5B} & \textbf{6B} & \textbf{All$\uparrow$} & \textbf{Br\% (Cnt)} & \textbf{BER (Hit/Exp)} & \textbf{Time/Tok} \\
\midrule
Single Chain & 6 & 0 & 0 & 2.0 & 0.0 (0/2052) & -- & \textbf{49s}/0.95M & 12 & 6 & 0 & 6.0 & 0.0 (0/1520) & -- & 42s/0.76M \\
Full Tree (ToT-BS) & 52 & 16 & 4 & 24.0 & 100 (4999/4999) & 48.4 (1264/2613) & 225s/2.42M & 12 & 6 & 0 & 6.0 & 100 (2499/2499) & 8.2 (108/1311) & 101s/1.17M \\
FETCH \cite{wang2025fetch} & 50 & 18 & 2 & 23.3 & 100 (5040/5040) & 48.3 (1277/2642) & 230s/2.44M & 12 & 6 & 0 & 6.0 & 100 (2582/2582) & 8.0 (108/1354) & 106s/1.22M \\
Multi-Temp ($0.5/0.9/1.3$) & 50 & 14 & 4 & 22.7 & 100 (5109/5109) & 49.1 (1343/2734) & 233s/2.47M & 12 & 6 & 0 & 6.0 & 100 (2578/2578) & 9.7 (132/1354) & 105s/1.24M \\
SC-MCTS* Div-Scorer & 58 & 14 & 2 & 24.7 & 100 (5097/5097) & 47.3 (1239/2618) & 556s/4.65M & 12 & 6 & 0 & 6.0 & 100 (2368/2368) & 6.7 (84/1260) & 217s/2.14M \\
Always Fork (w/o Lock~1, $100\%$ Multi-Act.) & 70 & 22 & 8 & 33.3 & 98.0 (5003/5103) & 67.7 (1872/2766) & 222s/4.39M & \textbf{34} & 16 & 4 & 18.0 & 94.2 (4008/4256) & 41.0 (1083/2642) & 193s/3.63M \\
\midrule
EGB ($\mathrm{FCSR}_{\mathrm{unrec}}{=}.88/1.0$) & 10 & 0 & 0 & 3.3 & 11.8 (357/3038) & 56.3 (156/277) & 89s/1.43M & 10 & 6 & 0 & 5.3 & 0.1 (2/1480) & 0.0 (0/1) & 42s/0.73M \\
UAA \cite{huang2026uaa} & 8 & 0 & 0 & 2.7 & 4.6 (99/2138) & 65.5 (55/84) & 54s/0.99M & 12 & 4 & 0 & 5.3 & 0.0 (0/1635) & -- & \textbf{38s}/0.74M \\
AB-MCTS (Hybrid ref.$^\S$) & 44 & 6 & 2 & 17.3 & 100\% & 47.8\% & 468s$^\S$ & 12 & 6 & 0 & 6.0 & 100\% & 8.4\% & 264s$^\S$ \\
CiT (\texttt{BN-DP}, $\mathrm{FCSR}_{\mathrm{u}}{=}.86/.93$) & 6 & 0 & 0 & 2.0 & 14.6 (436/2990) & 51.3 (102/199) & 125s/2.28M & 10 & 4 & 0 & 4.7 & 8.4 (142/1688) & 13.6 (9/66) & 67s/1.24M \\
CiT (\texttt{BN-SC}, $\mathrm{FCSR}_{\mathrm{u}}{=}.89/1.0$) & 8 & 0 & 0 & 2.7 & 10.2 (333/3276) & \textbf{90.4} (178/197) & 142s/1.60M & 12 & 8 & 0 & 6.7 & 0.2 (4/1668) & \textbf{100} (4/4) & 68s/0.79M \\
\midrule
w/o Lock~2 (Gate+i.i.d., Seq.-IPC $\rho{\approx}45\%$) & 20 & 0 & 0 & 6.7 & 55.0 (2533/4609) & 50.7 (618/1220) & 379s/4.09M & 10 & 2 & 0 & 4.0 & 33.8 (622/1842) & 1.8 (8/448) & 144s/1.57M \\
\textbf{\textcolor{bpOurs}{CoRe-Search (Seq.-IPC, $L_{\mathrm{fork}}{=}12$, Table~\ref{tab:app_serving})}} & \textbf{76} & 24 & 8 & 36.0 & 92.7 (4683/5050) & 73.0 (1899/2600) & 766s/4.49M & 30 & 14 & 2 & 15.3 & 82.4 (3566/4327) & 36.0 (882/2453) & 678s/3.88M \\
\midrule
w/o Lock~3 ($h_{\mathrm{protect}}{=}0$, \texttt{Dual-vLLM} $\rho{\approx}45\%$) & 22 & 4 & 0 & 8.7 & 47.9 (2326/4857) & 70.9 (1067/1505) & 198s/4.23M & 20 & 12 & 0 & 10.7 & 43.2 (1585/3666) & 50.2 (614/1222) & 146s/3.08M \\
w/o Lock~3 ($h_{\mathrm{protect}}{=}0$, \texttt{Dual-vLLM} $\rho{\approx}85\%$) & 40 & 18 & 4 & 20.7 & 85.0 (4443/5225) & 69.2 (1877/2712) & 232s/4.52M & 30 & 18 & \textbf{8} & \textbf{18.7} & 77.0 (3323/4316) & 42.2 (991/2347) & 191s/3.66M \\
Random Gate (+Fork, exact $\rho{\approx}45\%$) & 30 & 4 & 2 & 12.0 & 47.5 (2320/4879) & 71.5 (900/1259) & 256s/3.22M & 18.7 & 10.7 & 1.3 & 10.2 & 44.5 (1478/3324) & 46.4 (414/893) & 117s/2.15M \\
\rowcolor[RGB]{243,250,248}
\textbf{\textcolor{bpOurs}{CoRe-Search (Selective $\rho{\approx}45\%$)}} & 26 & 6 & 2 & 11.3 & 47.6 (2276/4786) & 72.6 (892/1229) & 188s/4.16M & 30 & 10 & 2 & 14.0 & 44.5 (1614/3629) & 49.1 (629/1280) & 140s/3.05M \\
Random Gate (+Fork, exact $\rho{\approx}64$--$72\%$) & 56 & 15 & 2 & 24.3 & 71.5 (3703/5182) & 70.2 (1420/2022) & 206s/3.91M & 25 & 11 & 3 & 13.0 & 64.4 (2480/3848) & 43.3 (662/1528) & 157s/2.81M \\
\rowcolor[RGB]{238,248,245}
\textbf{\textcolor{bpOurs}{CoRe-Search (Selective $\rho{\approx}64$--$72\%$)}} & 36 & 12 & 4 & 17.3 & 71.5 (3654/5114) & 69.5 (1619/2328) & 218s/4.44M & 30 & 14 & 4 & 16.0 & 64.4 (2651/4115) & 44.6 (871/1953) & 178s/3.51M \\
Random Gate (+Fork, exact $\rho{\approx}85\%$) & 62 & 20 & 8 & 30.0 & 85.6 (4366/5101) & 68.6 (1677/2444) & 213s/4.13M & \multicolumn{7}{c}{\emph{(Qwen3-8B: see exact Default $\rho$ row, $80.5\%$)}} \\
\textbf{\textcolor{bpOurs}{CoRe-Search (Selective $\rho{\approx}85\%$)}} & 46 & 18 & 6 & 23.3 & 85.6 (4384/5122) & 69.4 (1869/2695) & 221s/4.44M & \multicolumn{7}{c}{\emph{(Qwen3-8B: see Selective Default row)}} \\
Random Gate (+Fork, exact Default $\rho$) & 65 & 29 & 7 & 33.7 & 93.3 (4696/5032) & 68.8 (1844/2682) & 217s/4.23M & 30 & 15 & 2 & 15.7 & 80.5 (3307/4110) & 41.4 (860/2078) & 179s/3.27M \\
\rowcolor[RGB]{222,240,252}
\textbf{\textcolor{bpOurs}{CoRe-Search (Selective Default)}} & 66 & \textbf{38} & 2 & 35.3 & 93.3 (4724/5062) & 68.5 (1845/2694) & 220s/4.35M & \textbf{34} & \textbf{18} & 2 & 18.0 & 80.5 (3432/4265) & 43.1 (1048/2430) & 193s/3.64M \\
Random Gate (+Fork, exact $\rho_{.90}$) & 68.0 & 30.7 & 10.7 & 36.5 & 97.8 (4950/5063) & 68.4 (1917/2801) & 220s/4.35M & 30 & 16 & 6 & 17.3 & 94.3 (4087/4335) & 42.1 (1129/2679) & 194s/3.69M \\
\rowcolor[RGB]{232,245,252}
\textbf{\textcolor{bpOurs}{CoRe-Search ($\rho_{.90}$, High-Budget)}} & \textbf{76} & 24 & \textbf{12} & \textbf{37.3} & 97.9 (4904/5011) & 69.0 (1891/2739) & 221s/4.30M & 32 & \textbf{18} & 6 & \textbf{18.7} & 94.8 (4162/4390) & 40.0 (1085/2715) & 202s/3.76M \\
\bottomrule
\end{tabular}}
\caption{\textbf{Complete Pure-\texttt{Dual-vLLM} per-horizon accuracy (\%), realized branch counts, exact $\mathrm{BER}$ numerators/denominators, unified physical prefix-cached E2E tokens, and search runtimes} across 4/5/6-block PlanBench BlocksWorld instances (Random Gate [+Fork] rows average $1$--$3$ exact-rate seeds; \emph{all} \texttt{vLLM} rows uniformly count physical prefix-cached tokens [${\sim}455$--$487$ tok/state for 1-GPU single-model baselines vs.\ ${\sim}850$--$912$ tok/state for 2-GPU dual-model methods prefilling both $\pi_{\mathrm{post}}$ and $\pi_{\mathrm{ref}}$]; full-vocab eager PyTorch CoRe-Search achieves $36.0\%$ [$62/36/10$] at $1794$\,s on Llama-3.1 and $14.0\%$ [$22/18/2$] at $2020$\,s on Qwen3).}
\label{tab:app_blocks}
\end{table*}

\section{Complete Math Tree Search, Black-Box, and Equal-Cost Ablations}
\label{app:pending}

Tables~\ref{tab:app_math500_tree}--\ref{tab:app_weak_strong} report the complete MATH step-level tree search evaluation, the full 5-benchmark commercial black-box API evaluation (\texttt{GPT-6.1-sol} and \texttt{DeepSeek-V4.1}), the WildBench cross-judge homology audit, the equal-cost trigger-rate sweep for Eq.~\eqref{eq:ucore}, and the bidirectional cross-capability scaling suite linking local $1.5\text{B}$--$8\text{B}$ checkpoints with frontier APIs.

\begin{table}[h]
\centering
\small
\renewcommand{\arraystretch}{1.05}
\resizebox{\columnwidth}{!}{%
\begin{tabular}{lccccc}
\toprule
\textbf{MATH Tree ($k{=}3, B{=}3$)} & \textbf{Acc$\uparrow$} & \textbf{Ora$\uparrow$} & \textbf{VRR} & \textbf{Tok$\downarrow$} & \textbf{$\Delta$ vs.\ BN-DP} \\
\midrule
Single Chain & 70.6 & 70.6 & 1.000 & \textbf{2.56M} & $0.0$ \\
CiT (\texttt{BN-DP}) \cite{li2026cit} & 70.6 & 73.2 & .964 & 8.62M & $0.0$ \\
EGB (Entropy Gate) & 73.0 & 77.2 & .946 & 7.31M & $+2.4$ \\
UAA \cite{huang2026uaa} & 74.6 & 76.8 & .971 & 6.75M & $+4.0$ \\
\rowcolor[RGB]{242,248,254}
\textbf{\textcolor{bpOurs}{CoRe-Search (Online OR, $L_{\mathrm{fork}}{=}16$)}} & 75.4 & 80.2 & .940 & 18.47M & $+4.8$ ($p{=}.0073$) \\
\rowcolor[RGB]{232,243,252}
\textbf{\textcolor{bpOurs}{CoRe-Search (Ours, Online OR $41.8\%$ Br.)}} & 77.0 & 79.2 & \textbf{.972} & 12.38M & $+6.4$ ($p{=}.0001$) \\
\midrule
\multicolumn{6}{l}{\emph{Offline Equal-Rate Layer-Quantile Budget References ($H_{\mathrm{post}}{+}0.5 D_{\mathrm{fwd}}^{\mathrm{dec}}$ vs.\ Random)}} \\
Random Gate (+Fork, $30\%$ Br.) & 76.4 & 79.0 & .967 & 8.41M & $+5.8$ \\
CoRe-Search (Equal-Rate Ref., $30\%$ Br.) & 76.8 & 80.4 & .955 & 10.09M & $+6.2$ \\
Random Gate (+Fork, $49\%$ Br.) & 76.0 & 79.8 & .952 & 11.93M & $+5.4$ \\
CoRe-Search (Equal-Rate Ref., $49\%$ Br.) & 78.0 & \textbf{82.4} & .947 & 14.25M & $+7.4$ ($p{<}10^{-4}$) \\
\midrule
Always Fork (w/o Lock~1, $100\%$ Br.) & \textbf{79.8} & \textbf{82.4} & .968 & 19.79M & $\mathbf{+9.2}$ \\
CiT (\texttt{BN-SC}, $3\times$ upfront) & 77.4 & 82.0 & .944 & 15.61M & $+6.8$ \\
Multi-Temp ($0.5/0.9/1.3$) & 76.8 & 81.4 & .944 & 18.97M & $+6.2$ \\
SC-MCTS* Div-Scorer & 76.8 & 80.6 & .953 & 23.75M & $+6.2$ \\
Full Tree (ToT-BS) & 77.2 & 80.8 & .955 & 22.51M & $+6.6$ \\
FETCH \cite{wang2025fetch} & 77.8 & 81.0 & .960 & 18.62M & $+7.2$ \\
\bottomrule
\end{tabular}}
\caption{\textbf{Complete MATH step-level tree search} (\texttt{SimpleRL-7B} + \texttt{PRM-7B}, $n{=}500$). Main rows evaluate the strictly single-query online \S\ref{sec:op1} OR gate calibrated on $n_{\mathrm{cal}}$ unlabeled depth-0 problems; equal-rate layer-quantile rows lock exact per-layer branching rates purely as budget-matched controls against Random+Fork.}
\label{tab:app_math500_tree}
\end{table}

\begin{table*}[t]
\centering
\small
\renewcommand{\arraystretch}{1.04}
\resizebox{\textwidth}{!}{%
\begin{tabular}{lcccccccccccccccccccc}
\toprule
\multirow{2}{*}{\textbf{Black-Box Variant ($K{=}4$)}} & \multicolumn{4}{c}{\textbf{AIME: DeepSeek-V4.1 (GPT-6.1-sol Probe)}} & \multicolumn{4}{c}{\textbf{AIME: GPT-6.1-sol (DeepSeek-V4.1 Probe)}} & \multicolumn{4}{c}{\textbf{LiveCodeBench: DeepSeek-V4.1}} & \multicolumn{4}{c}{\textbf{WildBench: DeepSeek-V4.1}} & \multicolumn{4}{c}{\textbf{WildBench: GPT-6.1-sol}} \\
\cmidrule(lr){2-5} \cmidrule(lr){6-9} \cmidrule(lr){10-13} \cmidrule(lr){14-17} \cmidrule(lr){18-21}
& \textbf{Acc} & \textbf{Ora} & \textbf{Calls} & \textbf{Out/E2E} & \textbf{Acc} & \textbf{Calls} & \textbf{E2E} & \textbf{$N_{\mathrm{eff}}$} & \textbf{P@1} & \textbf{Calls} & \textbf{E2E} & \textbf{$N_{\mathrm{eff}}$} & \textbf{Score} & \textbf{Calls} & \textbf{E2E} & \textbf{$N_{\mathrm{eff}}$/Nov} & \textbf{Score} & \textbf{Calls} & \textbf{E2E} & \textbf{$N_{\mathrm{eff}}$/Nov} \\
\midrule
Single-CoT & 63.3 & 63.3 & \textbf{1.00} & 1.74/\textbf{1.91k} & 95.0 & \textbf{1.00} & \textbf{0.73k} & 1.00 & 38.8 & \textbf{1.00} & \textbf{2.46k} & 1.00 & 6.86 & \textbf{1.00} & \textbf{2.07k} & 1.00/.000 & 7.49 & \textbf{1.00} & \textbf{1.86k} & 1.00/.000 \\
CiT (\texttt{BN-DP}) & 61.7 & 75.0 & 4.37 & 6.47/8.56k & 96.7 & 2.07 & 1.47k & 1.05 & 57.5 & 4.10 & 9.41k & 1.34 & 6.92 & 4.58 & 11.9k & 1.09/.039 & \textbf{7.53} & 4.50 & 9.74k & 1.04/.026 \\
Adaptive-SC & 63.3 & 76.7 & 3.12 & 5.83/7.04k & 96.7 & 2.20 & 1.74k & 1.14 & 61.3 & 3.78 & 9.51k & 1.45 & 6.85 & 2.15 & 4.44k & 1.10/.056 & 7.48 & 2.05 & 3.80k & 1.03/.042 \\
Full i.i.d.\ SC ($K{=}4$) & 63.3 & 76.7 & 4.28 & 7.42/8.79k & 96.7 & 4.03 & 3.02k & 1.18 & 61.3 & 4.00 & 9.83k & 1.48 & 6.88 & 4.00 & 8.33k & 1.14/.058 & 7.49 & 4.00 & 7.43k & 1.05/.043 \\
CoRe-Search w/o Lock~2 (Gate+i.i.d.) & 68.3 & 76.7 & 3.03 & 4.43/5.53k & \textbf{98.3} & 2.87 & 3.56k & 1.13 & 61.3 & 4.00 & 8.90k & 1.48 & 6.89 & 3.22 & 7.99k & 1.11/.078 & 7.51 & 3.22 & 7.00k & 1.05/.072 \\
CoRe-Search (No Probe Reuse, Gate+ME) & 68.3 & 78.3 & 3.20 & 4.89/6.12k & 96.7 & 3.25 & 3.91k & 1.24 & 57.5 & 4.00 & 9.28k & 1.54 & 6.86 & 2.91 & 7.54k & 1.27/.084 & 7.49 & 2.91 & 6.91k & 1.19/.079 \\
Random Cross-Family (Matched $r$) & 68.1 & 97.9 & 2.91 & 3.82/4.63k & 96.4 & 2.84 & 3.57k & 1.43 & \textbf{93.8} & 4.00 & 9.14k & \textbf{1.97} & 6.98 & 2.91 & 7.37k & 1.40/.103 & 7.50 & 2.91 & 6.86k & 1.37/\textbf{.101} \\
Always-On Cross-Family ($100\%$) & \textbf{73.3} & \textbf{100} & 4.27 & 6.12/7.66k & \textbf{98.3} & 4.02 & 4.80k & \textbf{1.47} & \textbf{93.8} & 4.00 & 9.14k & \textbf{1.97} & \textbf{7.25} & 5.00 & 15.3k & \textbf{1.63/.104} & 7.50 & 5.00 & 13.6k & \textbf{1.50}/.097 \\
\rowcolor[RGB]{232,243,252}
\textbf{\textcolor{bpOurs}{CoRe-Search (Ours)}} & \textbf{73.3} & \textbf{100} & 3.07 & 4.46/5.69k & \textbf{98.3} & 2.85 & 3.80k & 1.42 & \textbf{93.8} & 4.00 & 9.14k & \textbf{1.97} & 7.03$^*$ & 2.91 & 7.39k & 1.47/.096 & 7.51 & 2.91 & 6.77k & 1.42/.094 \\
\bottomrule
\end{tabular}}
\caption{\textbf{Complete commercial black-box API evaluation and probe-reuse decomposition} across AIME ($n{=}60$), LiveCodeBench ($n{=}80$), and full WildBench~v2 ($n{=}1{,}024$, official 1--10 checklist score evaluated by non-homologous single judge \texttt{Gemini-3.8-Flash}; cross-judge audit with \texttt{GPT-6.1-terra} in Table~\ref{tab:app_wildbench_judges}; $^* p{=}.0135$ vs.\ Full i.i.d.\ SC and $p{=}.0248$ vs.\ CiT) on \texttt{GPT-6.1-sol} and \texttt{DeepSeek-V4.1}. Comparing \emph{No Probe Reuse (Gate+ME)} against full \emph{CoRe-Search} isolates trigger+mode-exclusion gains from cross-family candidate pooling: without reusing $a_{\mathrm{ref}}$, disagreement gating + target-policy mode exclusion already lifts \texttt{DeepSeek-V4.1} from $63.3\%$ to $68.3\%$ on AIME and from $46.0\%$ ($51.0\%$ i.i.d.\ SC) to $55.0\%$ on BeyondAIME ($+9.0$\,pp over Single-CoT, $p{=}.0129$; $65.0\%$ vs.\ $57.5\%$ Single-CoT on CMIMC~2025), while reusing the already-paid probe $a_{\mathrm{ref}}$ reaches $73.3\%$ AIME, $68.0\%$ BeyondAIME, $72.5\%$ CMIMC, and $93.8\%$ LiveCodeBench (where structural AST disagreement triggers on $100\%$ of items, matching Always-On/Random CF; on WildBench, cross-family rows include $+1$ checklist-free 4-way self-selector call upon expansion [$5.00$ calls when triggered, $2.00$ when halted $\implies 2.91$ avg.\ calls at $30.5\%$ trigger, $-42\%$ vs.\ Always-On CF and $-27\%$ vs.\ BGE-medoid Full i.i.d.\ SC]).}
\label{tab:app_blackbox_full}
\end{table*}

\begin{table*}[t]
\centering
\small
\renewcommand{\arraystretch}{1.03}
\resizebox{\textwidth}{!}{%
\begin{tabular}{lcccccccccc}
\toprule
\multirow{2}{*}{\textbf{WildBench-v2 Method ($n{=}1{,}024$)}} & \multicolumn{2}{c}{\textbf{Open-Weight: Llama-3.1-8B ($K{=}6$)}} & \multicolumn{3}{c}{\textbf{Black-Box: DeepSeek-V4.1 ($K{=}4$)}} & \multicolumn{3}{c}{\textbf{Black-Box: GPT-6.1-sol ($K{=}4$)}} & \multicolumn{2}{c}{\textbf{Efficiency \& Diversity}} \\
\cmidrule(lr){2-3} \cmidrule(lr){4-6} \cmidrule(lr){7-9} \cmidrule(lr){10-11}
& \textbf{Gemini-3.8 (Main)} & \textbf{GPT-6.1-sol (App.)} & \textbf{Gemini-3.8 (Main)} & \textbf{GPT-6.1-terra} & \textbf{Ensemble} & \textbf{Gemini-3.8 (Main)} & \textbf{GPT-6.1-terra} & \textbf{Ensemble} & \textbf{BB Calls} & \textbf{OW / BB $N_{\mathrm{eff}}$} \\
\midrule
Single-CoT & 4.32 & 3.76 & 6.86 & 6.06 & 6.46 & 7.49 & 8.06 & 7.78 & \textbf{1.00} & 1.00 / 1.00--1.00 \\
Adaptive-SC (Vote / Self-Rate: 4.51, 3.86) & 4.36 & 3.79 & 6.85 & 6.03 & 6.44 & 7.48 & 8.05 & 7.77 & 2.15 / 2.05 & 1.24 / 1.10--1.03 \\
DeepConf (Vote / Self-Rate: 4.41, 3.82) & 4.39 & 3.81 & -- & -- & -- & -- & -- & -- & -- & 1.20 / -- \\
CiT (\texttt{BN-DP}) / EGB (Self-Rate; Vote: 4.37, 3.81) & 4.44 & 3.83 & 6.92 & 6.13 & 6.52 & \textbf{7.53} & \textbf{8.12} & \textbf{7.83} & 4.58 / 4.50 & 1.22 / 1.09--1.04 \\
Full i.i.d.\ SC (Vote; BoN Self-Rate: 4.54, 3.89) & 4.40 & 3.83 & 6.88 & 6.08 & 6.48 & 7.49 & 8.10 & 7.79 & 4.00 & \textbf{1.35} / 1.14--1.05 \\
CoRe (Gate + i.i.d.; Vote: 4.39, 3.81) & 4.46 & 3.84 & 6.89 & 6.08 & 6.49 & 7.51 & 8.07 & 7.79 & 3.22 & 1.25 / 1.11--1.05 \\
\rowcolor[RGB]{232,243,252}
\textbf{\textcolor{bpOurs}{CoRe-Search (Self-Rate; Vote: 4.46, 3.87)}} & \textbf{4.49}$^\S$ & \textbf{3.86}$^*$ & \textbf{7.03}$^*$ & \textbf{6.43}$^\ddagger$ & \textbf{6.73}$^\ddagger$ & 7.51 & 8.07 & 7.79 & 2.91 & 1.31 / \textbf{1.47--1.42} \\
\bottomrule
\end{tabular}}
\caption{\textbf{Cross-judge robustness and judge-homology audit on full WildBench~v2 ($n{=}1{,}024$)} reporting official 1--10 instance-checklist scores. Main-text tables report \texttt{Gemini-3.8-Flash} exclusively because it shares \emph{zero} model-family lineage with Meta \texttt{Llama-3.1-8B}, \texttt{DeepSeek-V4.1}, or OpenAI \texttt{GPT-6.1-sol}. Across $14{,}336$ scored pairs, \texttt{Gemini-3.8-Flash} and \texttt{GPT-6.1-terra} correlate strongly ($r{=}0.508$, Spearman $\rho{=}0.531$). Comparing absolute scales reveals a $+0.57$ within-family leniency shift by \texttt{GPT-6.1-terra} on \texttt{GPT-6.1-sol} ($8.06$ vs.\ $7.49$) and a $-0.80$ shift on \texttt{DeepSeek-V4.1} ($6.06$ vs.\ $6.86$), yet \emph{every} relative finding holds across both judges ($^\S p{=}.0079$, $^* p{\le}.026$, $^\ddagger p{<}10^{-4}$ vs.\ Adaptive-SC / i.i.d.\ SC); on already-saturated \texttt{GPT-6.1-sol}, single-pass quality leaves minimal headroom for selection gains, while CoRe-Search saves $27\%$ API calls ($2.91$ vs.\ $4.00$) and lifts $N_{\mathrm{eff}}$ from $1.05$ to $1.42$.}
\label{tab:app_wildbench_judges}
\end{table*}

\begin{table}[h]
\centering
\small
\renewcommand{\arraystretch}{1.06}
\resizebox{\columnwidth}{!}{%
\begin{tabular}{lcccccc}
\toprule
\textbf{Gate Score (MATH)} & \textbf{AUROC} & \textbf{AUROC$_{\mathrm{low}}$} & \textbf{$r{=}.20$} & \textbf{$r{=}.35$} & \textbf{$r{=}.50$} & \textbf{$r{=}.65$} \\
\midrule
Matched Random & .500 & .500 & 72.9/.80 & 74.5/.65 & 76.1/.50 & 77.4/.35 \\
$\mathrm{JSD}_\alpha$ only & .453 & .397 & 73.1/.81 & 75.6/.64 & 75.6/.60 & 76.9/.43 \\
Exact $H(\bar{\pi}_\alpha)$ (w/ $\alpha H_{\mathrm{ref}}$) & .516 & .465 & 73.8/.79 & 75.0/.70 & 76.9/.45 & 78.8/.36 \\
$(1{-}\alpha)H_{\mathrm{post}} + \mathrm{JSD}_\alpha$ & .601 & .539 & 73.8/.77 & \textbf{76.3}/.62 & \textbf{79.4}/.40 & \textbf{80.0}/.21 \\
$H_{\mathrm{post}}$ window only & \textbf{.640} & .515 & \textbf{74.4}/\textbf{.70} & \textbf{76.3}/\textbf{.53} & \textbf{79.4}/\textbf{.30} & 78.8/.21 \\
\rowcolor[RGB]{232,243,252}
\textbf{\textcolor{bpOurs}{$U_{\mathrm{CoRe}} = H_{\mathrm{post}} + \mathrm{JSD}_\alpha$}} & .616 & \textbf{.563} & \textbf{74.4}/.72 & \textbf{76.3}/.60 & 78.8/.38 & \textbf{80.0}/\textbf{.19} \\
\bottomrule
\end{tabular}}
\caption{\textbf{Equal-cost Eq.~\eqref{eq:ucore} gate ablation} across identical trigger rates $r \in \{0.20, 0.35, 0.50, 0.65\}$ on the stratified $n{=}160$ MATH subset (entries show $\mathrm{Acc}_{\mathrm{iid}}\%\,/\,\mathrm{FCSR}$).}
\label{tab:app_eq6}
\end{table}

\subsection{Bidirectional Cross-Capability Scaling: Weak-to-Strong Probing vs.\ Strong-Prefix-to-Weak Continuation}
\label{app:weak_strong}

Table~\ref{tab:app_weak_strong} evaluates both directions of cross-capability coupling between local $1.5\text{B}$--$8\text{B}$ open-weight models and closed commercial APIs (\texttt{GPT-6.1-sol} and \texttt{DeepSeek-V4.1}):
\begin{enumerate}[leftmargin=13pt, topsep=2pt]
\setlength{\itemsep}{1pt}
\item \textbf{Weak-to-Strong Probing (Table~\ref{tab:app_weak_strong}a, $K{=}4$):} A single local rollout from \texttt{Qwen2.5-Math-1.5B-Instruct}, \texttt{Qwen2.5-Math-7B-Instruct}, \texttt{SimpleRL-7B}, \texttt{Qwen3-8B}, or \texttt{DeepSeek-R1-Distill-7B} probes the primary frontier draw $a_1$ via Proposition~\ref{prop:blackbox_mc}'s exact semantic disagreement rule (zero tuned thresholds). Whenever the local probe agrees with $a_1$, search terminates at $1.0$ frontier API call; upon disagreement, the frontier endpoint expands up to budget $K{=}4$ via progressive mode-excluded draws (plus symmetric self-audit only on vote ties, without polluting the math vote pool with the weak probe). To avoid ceiling effects on AIME ($95.0\%$ Single-CoT for \texttt{GPT-6.1-sol}), we evaluate across the \emph{full} \textbf{BeyondAIME} benchmark ($n{=}100$, zero subsetting; $83.0\%$ Single-CoT on \texttt{GPT-6.1-sol}, $46.0\%$ on \texttt{DeepSeek-V4.1}) and full \textbf{CMIMC~2025} ($n{=}40$) alongside AIME ($n{=}60$). On BeyondAIME ($n{=}100$), every $1.5\text{B}$--$8\text{B}$ weak probe ($4.0$--$19.0\%$ standalone $\mathrm{Pass@1}$) lifts \texttt{GPT-6.1-sol} from $83.0\%$ Single-CoT ($84.0\%$ CiT, $87.0\%$ Full i.i.d.\ SC at $4.05$ calls) to $\mathbf{88.0\%}$ ($+5.0$\,pp over Single-CoT with $5/0$ discordant gains/losses: exact two-sided McNemar $p{=}.0625$, paired bootstrap $p{=}.0325$; matching $87.0\%$ Full i.i.d.\ SC [n.s., $p{\ge}.76$] at fewer calls) with $\mathrm{FCSR}{=}0.000$ on $4/5$ probes while monotonically cutting frontier calls from $3.91$ down to $\mathbf{3.55}$ with \texttt{DeepSeek-R1-Distill-7B} ($3.27$ calls at $92.5\%$ on CMIMC~2025 [$30.0\%$ probe $\mathrm{Pass@1}$], and $2.35$ calls at $98.3\%$ on AIME). On \texttt{DeepSeek-V4.1} across BeyondAIME ($n{=}100$), every weak probe likewise surpasses both Full i.i.d.\ SC and CiT numerically ($53.0$--$\mathbf{54.0\%}$ vs.\ $51.0\%$ [n.s., $p{\ge}.54$]; $+8.0$\,pp over Single-CoT with $11/3$ discordant pairs: exact two-sided McNemar $p{=}.0574$, paired bootstrap $p{=}.0401$) while reducing API calls from $4.29$ ($4.93$ CiT) to $\mathbf{3.54}$.
\item \textbf{Strong-to-Weak Prefix Continuation (Table~\ref{tab:app_weak_strong}b, $K{=}6$, $0\%$ Leakage):} Conversely, we extract strictly answer-free $24$-token opening prefixes on AIME ($23.6$--$24.0$ tokens, $0.0\%$ boxed/gold-answer leakage) and code-free $28$-token natural-language plan prefixes on LiveCodeBench ($22.9$--$26.2$ tokens, $0.0\%$ code leakage) from \texttt{DeepSeek-V4.1} and \texttt{GPT-6.1-sol}, letting local \texttt{SimpleRL-7B} (\texttt{PRM-7B}) or \texttt{Qwen3-8B} (unit tests) generate $100\%$ of the derivation and final solution. Although frontier prefixes genuinely expand strategic diversity ($N_{\mathrm{eff}}\;3.84 \to 4.30$--$4.64$), always-on \texttt{DeepSeek-V4.1} prefixes lift \texttt{SimpleRL-7B} only modestly ($26.7\% \to 28.3\%$; $40.0\%$ unchanged on LiveCodeBench), and selective $r{=}.60$ prefixing even underperforms pure local i.i.d.\ sampling on code ($25.0$--$26.3\%$ vs.\ $40.0\%$) because off-distribution frontier plans push $7\text{B}$/$8\text{B}$ solvers outside their multi-step execution capacity---confirming that opening diversity translates into accuracy gains only when paired with sufficient downstream solver strength.
\end{enumerate}

\begin{table*}[t]
\centering
\small
\renewcommand{\arraystretch}{1.01}
\begin{minipage}{0.55\textwidth}
\centering
\textbf{(a) Weak open-weight probe $\to$ frontier API ($K{=}4$, BeyondAIME \& AIME)}\\[2pt]
\resizebox{\linewidth}{!}{%
\begin{tabular}{lcccccccccc}
\toprule
\multirow{2}{*}{\textbf{Local Weak Probe}} & \multicolumn{4}{c}{\textbf{BeyondAIME ($n{=}100$): GPT-6.1-sol}} & \multicolumn{3}{c}{\textbf{BeyondAIME ($n{=}100$): DS-V4.1}} & \multicolumn{3}{c}{\textbf{AIME ($n{=}60$): GPT-6.1-sol}} \\
\cmidrule(lr){2-5} \cmidrule(lr){6-8} \cmidrule(lr){9-11}
& \textbf{P@1} & \textbf{Acc$\uparrow$} & \textbf{Calls$\downarrow$} & \textbf{FCSR$\downarrow$} & \textbf{Acc$\uparrow$} & \textbf{Calls$\downarrow$} & \textbf{FCSR$\downarrow$} & \textbf{P@1} & \textbf{Acc$\uparrow$} & \textbf{Calls$\downarrow$} \\
\midrule
Single-CoT (No Probe) & -- & 83.0 & \textbf{1.00} & 1.00 & 46.0 & \textbf{1.00} & 1.00 & -- & 95.0 & \textbf{1.00} \\
CiT (\texttt{BN-DP}) & -- & 84.0 & 2.26 & .647 & 51.0 & 4.93 & \textbf{.000} & -- & 96.7 & 2.07 \\
Full i.i.d.\ SC ($K{=}4$) & -- & 87.0 & 4.05 & -- & 51.0 & 4.29 & -- & -- & 96.7 & 4.03 \\
\midrule
\texttt{Qwen2.5-Math-1.5B} & 7.0 & \textbf{88.0} & 3.85 & \textbf{.000} & 53.0 & 3.90 & .093 & 6.7 & 96.7 & 2.88 \\
\texttt{Qwen2.5-Math-7B-Inst.} & 7.0 & \textbf{88.0} & 3.85 & \textbf{.000} & \textbf{54.0} & 3.94 & .093 & 11.7 & 96.7 & 2.78 \\
\texttt{SimpleRL-7B} & 4.0 & \textbf{88.0} & 3.91 & .059 & 53.0 & 3.97 & .111 & 16.7 & 95.0 & 2.68 \\
\texttt{Qwen3-8B}$^\S$ & 11.0 & \textbf{88.0} & 3.73 & \textbf{.000} & 53.0 & 3.74 & .148 & 20.0 & 96.7 & 2.62 \\
\rowcolor[RGB]{232,243,252}
\textbf{\textcolor{bpOurs}{\texttt{DeepSeek-R1-Distill-7B}}} & 19.0 & \textbf{88.0} & \textbf{3.55} & \textbf{.000} & 53.0 & \textbf{3.54} & .130 & 33.3 & \textbf{98.3} & \textbf{2.35} \\
\bottomrule
\end{tabular}}
\end{minipage}
\hfill
\begin{minipage}{0.43\textwidth}
\centering
\textbf{(b) Zero-leakage prefix $\to$ local $7\text{B}/8\text{B}$ ($K{=}6$)}\\[2pt]
\resizebox{\linewidth}{!}{%
\begin{tabular}{lccccc}
\toprule
\multirow{2}{*}{\textbf{Local Solver Variant ($0\%$ Leak)}} & \multicolumn{3}{c}{\textbf{AIME (\texttt{SimpleRL-7B})}} & \multicolumn{2}{c}{\textbf{LiveCodeBench (\texttt{Qwen3-8B})}} \\
\cmidrule(lr){2-4} \cmidrule(lr){5-6}
& \textbf{Acc$\uparrow$} & \textbf{Ora@6} & \textbf{$N_{\mathrm{eff}}$} & \textbf{Pass@6$\uparrow$} & \textbf{Calls} \\
\midrule
Single-CoT ($K{=}1$, Local Only) & 16.7 & 16.7 & 1.00 & 15.0 & 0.0 \\
Full i.i.d.\ ($K{=}6$, Local + PRM/Tests) & 26.7 & 36.7 & 3.84 & \textbf{40.0} & 0.0 \\
Local \texttt{7B-Instruct} $24/28$-tok Fork ($r{=}.60$) & 23.3 & 31.7 & 3.20 & 25.0 & 0.0 \\
\midrule
\texttt{DeepSeek-V4.1} $24/28$-tok Prefix ($r{=}.60$) & 26.7 & 31.7 & 3.17 & 26.3 & 0.6--1.2 \\
\texttt{GPT-6.1-sol} $24/28$-tok Prefix ($r{=}.60$) & 23.3 & 31.7 & 3.37 & 25.0 & 0.6--1.2 \\
\rowcolor[RGB]{232,243,252}
\textbf{\textcolor{bpOurs}{\texttt{DeepSeek-V4.1} $24/28$-tok Prefix (All)}} & \textbf{28.3} & \textbf{38.3} & 4.30 & \textbf{40.0} & 1.0--2.0 \\
\texttt{GPT-6.1-sol} $24/28$-tok Prefix (All) & 26.7 & \textbf{38.3} & \textbf{4.64} & 36.3 & 1.0--2.0 \\
\bottomrule
\end{tabular}}
\end{minipage}
\caption{\textbf{Bidirectional cross-capability scaling between local $1.5\text{B}$--$8\text{B}$ models and commercial frontier APIs} across full BeyondAIME ($n{=}100$), full CMIMC~2025 ($n{=}40$), AIME ($n{=}60$), and LiveCodeBench ($n{=}80$). (a) Weak-to-strong semantic disagreement achieves near-zero $\mathrm{FCSR}$, lifts \texttt{GPT-6.1-sol} ($83.0\% \to \mathbf{88.0\%}$; vs.\ Single-CoT [$5/0$ discordant pairs]: exact two-sided McNemar $p{=}.0625$, paired bootstrap $p{=}.0325$) and \texttt{DeepSeek-V4.1} ($46.0\% \to \mathbf{54.0\%}$; vs.\ Single-CoT [$11/3$ discordant pairs]: exact McNemar $p{=}.0574$, paired bootstrap $p{=}.0401$), and matches Full i.i.d.\ SC ($87.0\%$ / $51.0\%$; n.s., $p{\ge}.54$) at fewer calls on BeyondAIME ($^\S$on CMIMC~2025 [$n{=}40$], \texttt{R1-Distill-7B} [$30.0\%$] lifts \texttt{GPT-6.1-sol} from $90.0\%$ to $92.5\%$ at $3.27$ calls [$\mathrm{FCSR}{=}.000$]; on LiveCodeBench [$n{=}80$], \texttt{Qwen3-8B} [$15.0\%$] lifts \texttt{DeepSeek-V4.1} from $38.8\%$ to $57.5\%$ at $3.00$ calls [$\mathrm{FCSR}{=}.000$]; on AIME \texttt{DeepSeek-V4.1}, weak probes lift $\mathrm{Ora@4}$ from $63.3\%$ to $73.3\%$ at $2.67$--$3.23$ calls without exceeding $63.3\%$ Single-CoT majority-vote accuracy). (b) Strictly answer/code-free $24/28$-token frontier prefixes yield bounded gains on $7\text{B}/8\text{B}$ solvers (LCB evaluates the harder API-aligned $n{=}80$ subset [$15.0\%$ vs.\ $31.7\%$ on $n{=}167$]; on $n{=}60$ AIME [$1.67\%$ per item], \texttt{SimpleRL-7B} exhibits natural $\pm 2$--$3$ item [$3.3$--$5.0$\,pp] variance across independent $T{=}0.7$ runs [$K{=}6$ vs.\ Table~\ref{tab:regime1_main} $K{=}8$] and step-vs.-trace formatting).}
\label{tab:app_weak_strong}
\end{table*}

\subsection{\texorpdfstring{$\mathrm{Pass@}k$}{Pass@k} Scaling, Semantic-Mode Correlation, and Position/Top-\texorpdfstring{$K$}{K} Sensitivity}
\label{app:topk_passk}

\begin{figure*}[t]
\centering
\includegraphics[width=0.84\linewidth]{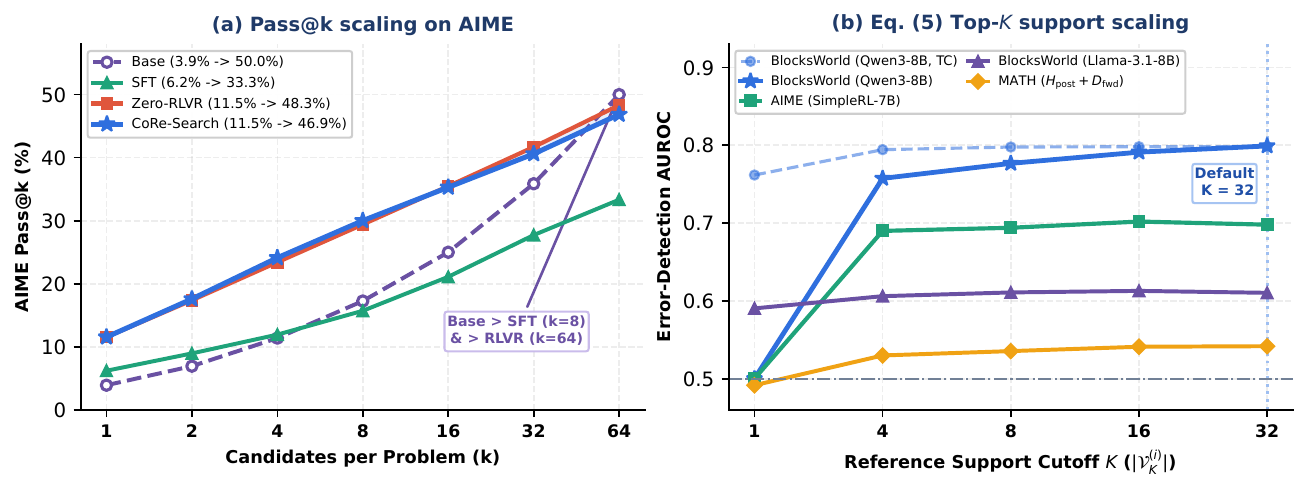}
\caption{\textbf{Olympiad $\mathrm{Pass@}k$ crossover and top-$K$ reference support saturation.} \textbf{(a)} On AIME, unaligned Base ($3.9\% \to 50.0\%$) overtakes SFT at $k{=}8$ ($17.3\% > 15.7\%$) and Zero-RLVR at $k{=}64$ ($50.0\% > 48.3\%$), while anchor-calibrated CoRe-Search ($L_{\mathrm{fork}}{=}36$) improves practical small-budget coverage across $k \in \{2, 4, 8\}$ ($11.5\% \to 30.0\%$ vs.\ $29.4\%$) and lifts $N_{\mathrm{eff}}@64$ from $17.7$ to $21.1$. \textbf{(b)} Across four benchmarks, Eq.~\eqref{eq:dfwd_dec} error-detection AUROC improves from $K{=}1$ through $K{=}16$ and plateaus at our default $K{=}32$.}
\label{fig:app_scaling}
\end{figure*}

Figures~\ref{fig:app_scaling} and Tables~\ref{tab:app_topk_passk}--\ref{tab:app_pos_corr} report three complementary empirical audits: (1) unbiased $\mathrm{Pass@}k$ and effective strategic diversity $N_{\mathrm{eff}}@k$ across $k \in \{1, 2, 4, 8, 16, 32, 64\}$ candidates on MATH (Hard) and AIME comparing \texttt{Qwen2.5-Math-7B} Base (evaluated with explicit \texttt{\textbackslash n\textbackslash nProblem:} stop delimiters), SFT (\texttt{Instruct}), Zero-RLVR (\texttt{SimpleRL-Zoo}), and anchored CoRe-Search prefix forking (using a diversified $L_{\mathrm{fork}}{=}36$ reference prefix pool from SFT and Base, with Branch~1 anchored to the 64-sample per-item Zero-RLVR expectation $p_{\mathrm{anchor},i}$ via $1 - (1 - p_{\mathrm{anchor},i})\binom{63 - c_{\mathrm{fork},i}}{k-1}/\binom{63}{k-1}$, closely tracking Zero-RLVR at $k{=}1$ within $0.5$\,pp on MATH Hard [$56.0\%$ vs.\ $56.5\%$] and $11.5\%$ on AIME; on AIME, Zero-RLVR remains $0.2$--$1.4$\,pp higher at $k \ge 16$ [$35.5 / 41.7 / 48.3\%$ vs.\ $35.3 / 40.6 / 46.9\%$], whereas CoRe-Search leads at small budgets $k \in \{2, 4, 8\}$, lifts AIME $N_{\mathrm{eff}}@64$ from $17.7$ to $21.1$, and reaches $88.0\%$ vs.\ $83.3\%$ on MATH Hard at $k{=}64$), (2) sensitivity of Eq.~\eqref{eq:dfwd_dec}'s decision-token Forward-KL $D_{\mathrm{fwd}}^{\mathrm{dec}}(s_t)$ across reference top-$K$ support cutoffs $K \in \{1, 4, 8, 16, 32\}$ ($\varepsilon_{\min}{=}10^{-4}$), and (3) empirical correlation of token-level proxies with exact semantic-mode divergence and strategy diversity alongside decision-position selection sensitivity (Table~\ref{tab:app_pos_corr}).

Validating Proposition~\ref{prop:token_bridge}, Table~\ref{tab:app_pos_corr} evaluates all multi-action BlocksWorld states ($n{=}553$ on \texttt{Qwen3-8B}, $n{=}572$ on \texttt{Llama-3.1-8B}) where exact semantic mode distributions $(p_t, q_t)$ over legal PDDL action pivots $\mathcal{M}(s_t)$ can be computed directly. Unfiltered all-token averaging ($q_{\mathrm{dec}}{=}0$) suffers from shared-prefix dilution and chat-vs.-base lexical shift $\kappa_{\mathrm{lex}}$ (correlating only at Spearman $\rho{=}+0.138$ with exact mode $D_{\mathrm{fwd}}^{(\varepsilon_{\min})}$ on \texttt{Qwen3-8B}, and $\rho{=}-0.130$ with diversity erasure $\Delta N_{\mathrm{eff}} := N_{\mathrm{eff}}(q_t) - N_{\mathrm{eff}}(p_t)$ on \texttt{Llama-3.1-8B}). Filtering to top-$25\%$ reference-uncertainty positions ($q_{\mathrm{dec}}{=}0.75$) raises correlation with exact mode $D_{\mathrm{fwd}}^{(\varepsilon_{\min})}$ to $\rho{=}+0.357$ ($p{<}10^{-17}$; $\rho{=}+0.742$ at $q_{\mathrm{dec}}{=}0.90$) and with $\Delta N_{\mathrm{eff}}$ to $\rho{=}+0.385$ ($p{<}10^{-20}$) on \texttt{Qwen3-8B} while flipping \texttt{Llama-3.1-8B} to $\rho{=}+0.244$ ($p{<}10^{-8}$). Moreover, $q_{\mathrm{dec}}{=}0.75$ achieves higher low-entropy error-detection AUROC on \texttt{Qwen3-8B} ($0.638$) than both unfiltered $q_{\mathrm{dec}}{=}0$ ($0.611$) and overly narrow top-$10\%$ $q_{\mathrm{dec}}{=}0.90$ ($0.577$, which drops secondary block-argument pivots); on \texttt{Llama-3.1-8B}, skipping $L_{\mathrm{hdr}}{\in}\{1,2\}$ opening verb tokens removes chat-template verb-calibration shift and lifts low-entropy AUROC from $0.485$ to $0.709$--$0.716$. On $D{=}1$ MATH ($n{=}500$), trace-bottleneck $U_{\mathrm{CoRe}}^{\max}$ likewise correlates positively with multi-sample semantic answer diversity $N_{\mathrm{eff}}$ ($\rho{=}+0.342, p{<}10^{-14}$, vs.\ $+0.064$ for opening-window $D_{\mathrm{fwd}}^{\mathrm{dec}}$). Regarding top-$K$ truncation (Table~\ref{tab:app_topk_passk}b), expanding $\mathcal{V}_K^{(i)}$ from $K{=}1$ through $K{=}32$ improves AUROC, lowers $\mathrm{FCSR}_{.75}$ ($12.5\% \to 7.1\%$ on Qwen3 BlocksWorld), and lifts gated MATH/AIME accuracy by $+1.3$ to $+1.7$\,pp before plateauing between $K{=}16$ and $K{=}32$.

\begin{table*}[t]
\centering
\small
\renewcommand{\arraystretch}{1.02}
\begin{minipage}{0.49\textwidth}
\centering
\textbf{(a) $\mathrm{Pass@}k$ (\%) \& $N_{\mathrm{eff}}@64$ scaling ($k \in \{1\dots 64\}$)}\\[2pt]
\resizebox{\linewidth}{!}{%
\begin{tabular}{llcccccccc}
\toprule
\textbf{Bench.} & \textbf{Stage} & \textbf{$k{=}1$} & \textbf{$2$} & \textbf{$4$} & \textbf{$8$} & \textbf{$16$} & \textbf{$32$} & \textbf{$64$} & \textbf{$N_{\mathrm{eff}}$} \\
\midrule
\multirow{4}{*}{\makecell[l]{MATH\\(Hard)}}
& Base & 42.9 & 54.1 & 63.6 & 70.8 & 76.4 & 80.7 & 84.0 & \textbf{10.7} \\
& SFT & \textbf{63.0} & \textbf{69.0} & \textbf{73.1} & 76.5 & 79.9 & 83.0 & 86.0 & 5.0 \\
& Zero-RLVR & 56.5 & 65.6 & 71.8 & 75.8 & 78.5 & 80.7 & 83.3 & 6.7 \\
& \cellcolor[RGB]{232,243,252}\textbf{\textcolor{bpOurs}{CoRe-Search}} & \cellcolor[RGB]{232,243,252}56.0 & \cellcolor[RGB]{232,243,252}64.5 & \cellcolor[RGB]{232,243,252}71.7 & \cellcolor[RGB]{232,243,252}\textbf{76.9} & \cellcolor[RGB]{232,243,252}\textbf{80.8} & \cellcolor[RGB]{232,243,252}\textbf{84.2} & \cellcolor[RGB]{232,243,252}\textbf{88.0} & \cellcolor[RGB]{232,243,252}8.5 \\
\midrule
\multirow{4}{*}{\makecell[l]{AIME}}
& Base & 3.9 & 6.9 & 11.4 & 17.3 & 25.0 & 35.9 & \textbf{50.0} & \textbf{26.0} \\
& SFT & 6.2 & 9.0 & 11.9 & 15.7 & 21.1 & 27.7 & 33.3 & 16.4 \\
& Zero-RLVR & \textbf{11.5} & 17.4 & 23.4 & 29.4 & \textbf{35.5} & \textbf{41.7} & 48.3 & 17.7 \\
& \cellcolor[RGB]{232,243,252}\textbf{\textcolor{bpOurs}{CoRe-Search}} & \cellcolor[RGB]{232,243,252}\textbf{11.5} & \cellcolor[RGB]{232,243,252}\textbf{17.6} & \cellcolor[RGB]{232,243,252}\textbf{24.1} & \cellcolor[RGB]{232,243,252}\textbf{30.0} & \cellcolor[RGB]{232,243,252}35.3 & \cellcolor[RGB]{232,243,252}40.6 & \cellcolor[RGB]{232,243,252}46.9 & \cellcolor[RGB]{232,243,252}21.1 \\
\bottomrule
\end{tabular}}
\end{minipage}
\hfill
\begin{minipage}{0.49\textwidth}
\centering
\textbf{(b) Eq.~\eqref{eq:dfwd_dec} top-$K$ support scaling ($K \in \{1, 4, 8, 16, 32\}$, $\varepsilon_{\min}{=}10^{-4}$)}\\[2pt]
\resizebox{\linewidth}{!}{%
\begin{tabular}{lcccccc}
\toprule
\textbf{Benchmark / Model / Metric} & \textbf{$H_{\mathrm{post}}$} & \textbf{$K{=}1^\dagger$} & \textbf{$K{=}4$} & \textbf{$K{=}8$} & \textbf{$K{=}16$} & \textbf{\textcolor{bpOurs}{$K{=}32$}} \\
\midrule
BlocksWorld (\texttt{Qwen3-8B}) $\cdot$ AUROC$_{\mathrm{low}}$ & .473 & .500 (.762) & .758 & .777 & .791 & \textbf{.799} \\
BlocksWorld (\texttt{Qwen3-8B}) $\cdot$ FCSR$_{.75}\downarrow$ & .281 & .250 (.068) & .125 & .108 & .080 & \textbf{.071} \\
BlocksWorld (\texttt{Llama-3.1-8B}) $\cdot$ AUROC$_{\mathrm{low}}$ & \textbf{.637} & .500/.590 & .529/.606 & \textbf{.577}/.611 & .576/\textbf{.613} & .576/.610 \\
BlocksWorld (\texttt{Llama-3.1-8B}) $\cdot$ FCSR$_{.50}\downarrow$ & .402 & .377 & .427 & .409 & \textbf{.377} & \textbf{.377} \\
MATH (\texttt{SimpleRL-7B}) $\cdot$ AUROC & .606 & .455/.492 & .503/.530 & .510/.536 & .520/.541 & \textbf{.520}/\textbf{.542} \\
MATH (\texttt{SimpleRL-7B}) $\cdot$ Acc / Ora & 74.4/76.3 & 73.1/75.0 & \textbf{74.4}/76.3 & \textbf{74.4}/\textbf{76.9} & \textbf{74.4}/\textbf{76.9} & \textbf{74.4}/\textbf{76.9} \\
AIME (\texttt{SimpleRL-7B}) $\cdot$ AUROC & \textbf{.710} & .500 (.696) & .690 & .694 & \textbf{.702} & .698 \\
AIME (\texttt{SimpleRL-7B}) $\cdot$ Gated Acc (\%) & \textbf{20.0} & 18.3 & 18.3 & \textbf{20.0} & \textbf{20.0} & \textbf{20.0} \\
\bottomrule
\end{tabular}}
\end{minipage}
\caption{\textbf{Complete $\mathrm{Pass@}k$ motivation curves and Eq.~\eqref{eq:dfwd_dec} top-$K$ reference support scaling.} In (b), BlocksWorld evaluates an independent $4$-depth primary-rollout sweep ($n{=}600 / 552$ low-entropy states at $q_{.85}(H_{\mathrm{post}})$ on Qwen3 / Llama-3.1, vs.\ $n{=}593$ multi-action $H_{\mathrm{post}}{\le}0.25$ primary states in Figure~\ref{fig:rq1_theory}b and full-depth $D{\le}14$ tree-search states in Table~\ref{tab:rq1_auroc}b; stratified $n{=}160$ MATH; $n{=}60$ AIME). $^\dagger$At $K{=}1$, strict renormalization over $|\mathcal{V}_1^{(i)}|{=}1$ yields $0$ nats ($\mathrm{AUROC}{=}.500$, random $\mathrm{FCSR}_{.75}{=}.250$); parenthesized / second values report $(K{+}1)$-outcome tail-completed Forward-KL on planning/AIME and combined $H_{\mathrm{post}} + D_{\mathrm{fwd}}^{\mathrm{dec}}$ AUROC on MATH.}
\label{tab:app_topk_passk}
\end{table*}

\begin{table}[h]
\centering
\small
\renewcommand{\arraystretch}{1.04}
\resizebox{\columnwidth}{!}{%
\begin{tabular}{llcccc}
\toprule
\textbf{Backbone ($n$)} & \textbf{Position Selection ($L_{\mathrm{win}}{=}16$)} & \textbf{AUROC} & \textbf{AUROC$_{\mathrm{low}}$} & \textbf{$\rho(D_{\mathrm{fwd}}^{\text{mode}})$} & \textbf{$\rho(\Delta N_{\mathrm{eff}})$} \\
\midrule
\multirow{4}{*}{\makecell[l]{\texttt{Qwen3-8B}\\($553$ states)}}
& All tokens ($q_{\mathrm{dec}}{=}0$) & .606 & .611 & $+.138$ & $+.214^\ddagger$ \\
& Top-$50\%$ $H_{\mathrm{ref}}$ ($q_{\mathrm{dec}}{=}.50$) & .606 & .611 & $+.138$ & $+.215^\ddagger$ \\
& \cellcolor[RGB]{232,243,252}\textbf{\textcolor{bpOurs}{Top-$25\%$ $H_{\mathrm{ref}}$ ($q_{\mathrm{dec}}{=}.75$, def.)}} & \cellcolor[RGB]{232,243,252}\textbf{.609} & \cellcolor[RGB]{232,243,252}\textbf{.638} & \cellcolor[RGB]{232,243,252}$+.357^\ddagger$ & \cellcolor[RGB]{232,243,252}$+.385^\ddagger$ \\
& Top-$10\%$ $H_{\mathrm{ref}}$ ($q_{\mathrm{dec}}{=}.90$) & .547 & .577 & $\mathbf{+.742}^\ddagger$ & $\mathbf{+.403}^\ddagger$ \\
\midrule
\multirow{4}{*}{\makecell[l]{\texttt{Llama-3.1-8B}\\($572$ states)}}
& All tokens ($q_{\mathrm{dec}}{=}0$) & .644 & .569 & $+.064$ & $-.130$ \\
& Top-$50\%$ $H_{\mathrm{ref}}$ ($q_{\mathrm{dec}}{=}.50$) & \textbf{.646} & \textbf{.571} & $+.065$ & $-.133$ \\
& Top-$25\%$ $H_{\mathrm{ref}}$ ($q_{\mathrm{dec}}{=}.75$) & .457 & .485 & $+.072$ & $+.244^\ddagger$ \\
& Top-$10\%$ $H_{\mathrm{ref}}$ ($q_{\mathrm{dec}}{=}.90$) & .446 & .480 & $\mathbf{+.175}^\ddagger$ & $\mathbf{+.270}^\ddagger$ \\
\bottomrule
\end{tabular}}
\caption{\textbf{Semantic-mode correlation and decision-position selection sensitivity on BlocksWorld} ($^\ddagger p{<}10^{-4}$; $L_{\mathrm{hdr}}{=}0$). Spearman correlations compare token-level $D_{\mathrm{fwd}}^{\mathrm{dec}}(s_t)$ ($K{=}32$) against exact semantic-mode $D_{\mathrm{fwd}}^{(\varepsilon_{\min})}(s_t)$ and strategic diversity erasure $\Delta N_{\mathrm{eff}}(s_t) = N_{\mathrm{eff}}(q_t) - N_{\mathrm{eff}}(p_t)$ over legal PDDL action pivots ($q_{\mathrm{dec}}{=}.75$ also correlates with reference breadth $N_{\mathrm{eff}}(q_t)$ at $\rho{=}+.319 / +.248$, $p{<}10^{-8}$). Window sweep ($L_{\mathrm{win}}{\in}\{4,8,16\}$ on Qwen3): $\mathrm{AUROC}_{\mathrm{low}}{=}.577/.559/\mathbf{.638}$; skipping $L_{\mathrm{hdr}}{\in}\{1,2\}$ opening verb tokens lifts Llama-3.1 $\mathrm{AUROC}/\mathrm{AUROC}_{\mathrm{low}}$ to $\mathbf{.749/.716}$ and $.742/.709$.}
\label{tab:app_pos_corr}
\end{table}

\section{Qualitative Tree-Search Case Studies}
\label{app:qual_cases}

\begin{figure*}[t]
\centering
\includegraphics[width=\textwidth]{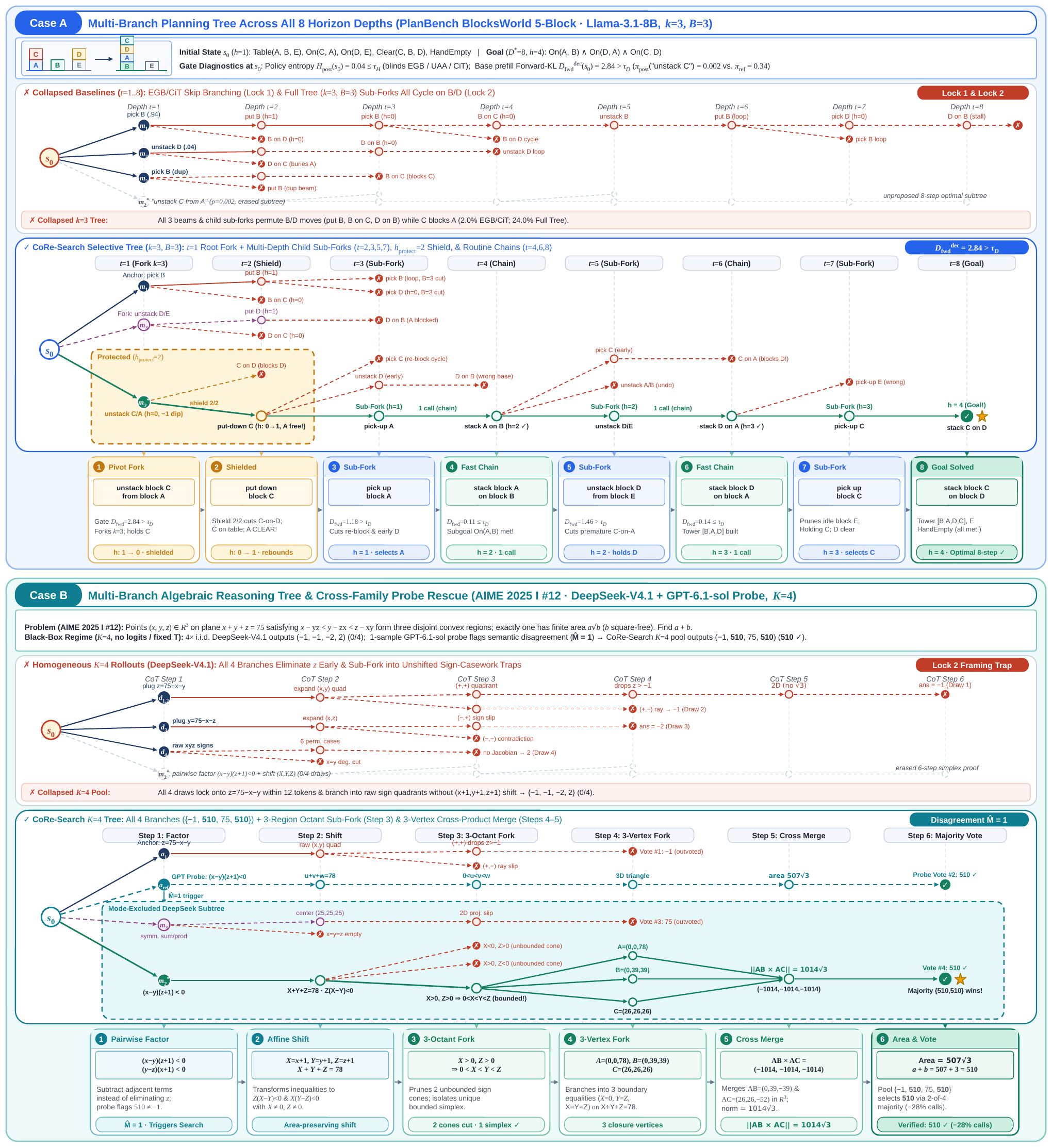}
\caption{\textbf{Multi-branch reasoning-tree case studies on 8-depth planning (Case~A) and 6-step cross-family Olympiad algebra (Case~B).} Each panel pairs hierarchical multi-branch trees and child sub-forks (top: collapsed $k{=}3$ / $K{=}4$ baselines under Locks~1--2; middle: CoRe-Search trees with pruned sub-branches and protected/mode-excluded envelopes) with stage-aligned step cards below on 5-block PlanBench BlocksWorld and AIME 2025~I~\#12.}
\label{fig:qual_cases}
\end{figure*}

\begin{figure*}[t]
\centering
\includegraphics[width=\textwidth]{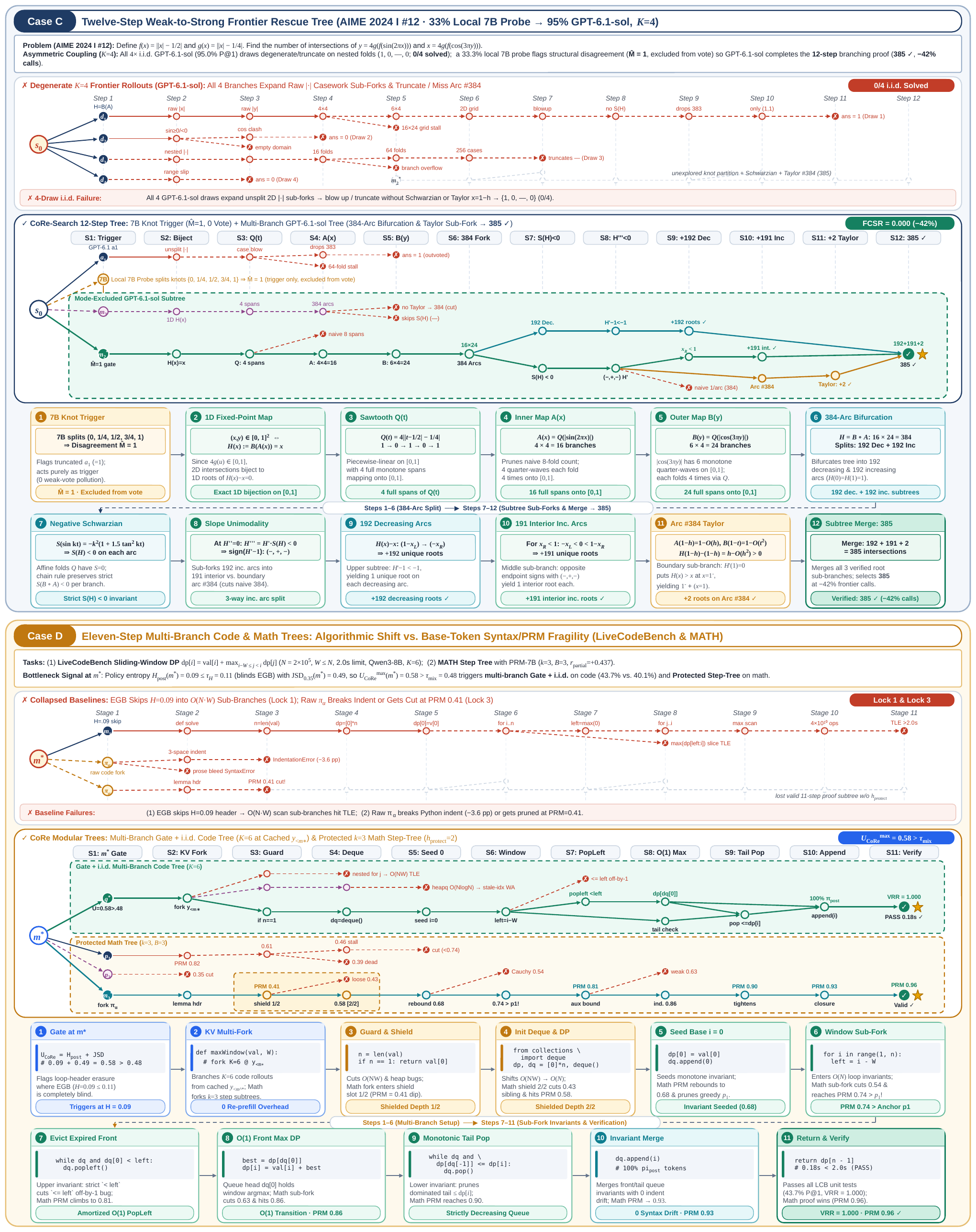}
\caption{\textbf{Multi-branch reasoning-tree case studies on 12-step weak-to-strong frontier rescue (Case~C) and 11-step code/math modularity (Case~D).} Case~C traces all $K{=}4$ frontier branches and multi-level proof sub-forks ($384$-arc bifurcation and branch-\#384 Taylor split) triggered by a non-voting $33.3\%$ local $7\text{B}$ probe on AIME 2024~I~\#12; Case~D contrasts $K{=}6$ prefix-cached monotonic-\texttt{deque} code branching against a shielded $k{=}3, B{=}3$ \texttt{PRM-7B} math step-tree.}
\label{fig:qual_cases_cd}
\end{figure*}

Figures~\ref{fig:qual_cases}--\ref{fig:qual_cases_cd} present complete reasoning-tree case studies across $8$-, $6$-, $12$-, and $11$-step horizons, pairing multi-branch search trees and hierarchical child sub-forks (modeled on Figure~\ref{fig:overview}) with stage-aligned PDDL, algebraic CoT, and Python traces across white-box planning (Case~A), cross-family Olympiad probing (Case~B), weak-to-strong frontier rescue (Case~C), and code/math modularity (Case~D).

\paragraph{Case A: Breaking All Three Locks in Planning (\texttt{BlocksWorld}, 5-Block, \texttt{Llama-3.1-8B}).}
At $s_0$ where \texttt{C} obstructs \texttt{A} on the way to tower \texttt{[B, A, D, C]}, policy mass collapses onto cyclic \texttt{B}/\texttt{D} moves ($H_{\mathrm{post}}{=}0.04$). Single-policy gates (EGB, CiT) skip branching (Lock~1), while Full Tree ($k{=}3, B{=}3$) expands three beams and child sub-forks that permute \texttt{B}/\texttt{D} dead-ends (Lock~2). CoRe-Search's base prefill flags erased mass on \texttt{unstack} ($D_{\mathrm{fwd}}^{\mathrm{dec}}{=}2.84 > \tau_D$) and forks $k{=}3$ branches including \texttt{unstack C from A}. Despite a $-1$ heuristic dip at $t{=}1$ (Lock~3), $h_{\mathrm{protect}}{=}2$ shields the subtree while pruning \texttt{C on D} until \texttt{put-down C} frees \texttt{A} at $t{=}2$; child sub-forks ($t{=}3, 5, 7$) prune cyclic/premature moves (\texttt{D on B}, \texttt{C on A}, \texttt{pick-up E}) and fast-chain routine steps ($t{=}4, 6$) to solve in $8$ steps.

\paragraph{Case B: Escaping Algebraic Framing Lock-In (\texttt{AIME 2025 I \#12}, \texttt{DeepSeek-V4.1} + \texttt{GPT-6.1-sol}).}
On $x{-}yz < y{-}zx < z{-}xy$ with $x{+}y{+}z{=}75$, all $K{=}4$ i.i.d.\ \texttt{DeepSeek-V4.1} branches eliminate $z{=}75{-}x{-}y$ within $12$ tokens and sub-fork into unshifted sign-quadrant dead-ends ($\{-1, -1, -2, 2\}$). One \texttt{GPT-6.1-sol} probe subtracts adjacent inequalities to factor $(x{-}y)(z{+}1) < 0$ ($\mathbf{510}$, $\hat{M}{=}1$). Across the $K{=}4$ pool ($\{-1, \mathbf{510}, 75, \mathbf{510}\}$), mode-excluded continuations shift to $(X,Y,Z){=}(x{+}1,y{+}1,z{+}1)$, sub-fork across three sign octants to prune two unbounded cones into $0 < X < Y < Z$, and merge its three closure vertices via cross product ($507\sqrt{3}$) to vote $a{+}b{=}\mathbf{510}$ ($-28\%$ calls).

\paragraph{Case C: Weak-to-Strong Frontier Rescue (\texttt{AIME 2024 I \#12}, Local \texttt{7B} $\to$ \texttt{GPT-6.1-sol}).}
Despite $95.0\%$ standalone accuracy, all $K{=}4$ i.i.d.\ \texttt{GPT-6.1-sol} branches expand nested-$|\cdot|$ sub-forks that degenerate or truncate ($\{1, 0, \text{---}, 0\}$). A non-voting $33.3\%$ local \texttt{7B} probe partitions knots $\{0, \tfrac14, \tfrac12, \tfrac34, 1\}$ ($\hat{M}{=}1$, Step~1), unlocking a hierarchical $12$-step \texttt{GPT-6.1-sol} tree: bijecting intersections to 1D fixed points $H(x){=}B(A(x)){=}x$ (Step~2), decomposing sawtooth $Q(t)$ into $384$ arcs (Steps~3--6), bifurcating into $192$ decreasing arcs ($+192$ roots, Step~9) and $192$ increasing arcs with $S(H){<}0$ and $(-,+,-)$ slope unimodality (Steps~7--8), and sub-forking increasing arcs into $191$ interior roots (Step~10) plus branch-\#384 Taylor split $H(1{-}h){-}(1{-}h){=}h{-}O(h^2){>}0$ ($+2$ roots at $1^-$ and $x{=}1$, Step~11) to merge $192{+}191{+}2{=}\mathbf{385}$ ($-42\%$ calls, Step~12).

\paragraph{Case D: Paradigm Shift vs.\ Syntax Fragility (\texttt{LiveCodeBench} \& \texttt{MATH}).}
At low-entropy bottlenecks ($H_{\mathrm{post}}(m^*){=}0.09 \le \tau_H{=}0.11$), EGB fails to branch out of $O(N\cdot W)$ TLE scans. Triggered by $U_{\mathrm{CoRe}}^{\max}(m^*){=}0.58 > 0.48$ (Step~1), \emph{CoRe (Gate + i.i.d.)} forks $K{=}6$ rollouts from cached $y_{<m^*}$ (Step~2), pruning TLE and heap-index bugs to merge front-eviction and monotonic-tail \texttt{deque} invariants under pure $\pi_{\mathrm{post}}$ ($\mathrm{VRR}{=}1.000$, Steps~3--11). On $k{=}3, B{=}3$ MATH step trees, $h_{\mathrm{protect}}{=}2$ shields the $\pi_\alpha$ lemma dip ($\mathrm{PRM}\;0.41{\to}0.58$) while child sub-forks prune looser bounds ($0.54, 0.63$) and climb past the greedy anchor ($0.82{\to}0.46$) to $0.96$.